\RequirePackage{fix-cm}
\documentclass[10pt,twocolumn,letterpaper]{article}
\usepackage[pagenumbers]{cvpr}

\usepackage{booktabs}
\usepackage{colortbl}
\usepackage{multirow}
\usepackage{float}
\usepackage{array}
\usepackage{multicol}
\renewcommand{\arraystretch}{1.09}
\usepackage{pifont}
\usepackage{xspace}
\newcommand{\R}{R2GSkills\xspace}

\newcommand{\tabnote}[1]{\par\vspace{3pt}\begin{minipage}{\linewidth}\footnotesize\raggedright #1\end{minipage}}
\newcommand{\tn}[1]{\textsuperscript{#1}}
\newcommand{\metricup}{\nobreak\,{\scriptsize\color{black!65}$\uparrow$}}
\newcommand{\metricdown}{\nobreak\,{\scriptsize\color{black!65}$\downarrow$}}

\usepackage{microtype}
\usepackage{placeins}
\makeatletter
\patchcmd{\@maketitle}{\vskip .375in}{\vskip .20in}{}{}
\patchcmd{\@maketitle}{\vspace*{24pt}}{\vspace*{15pt}}{}{}
\patchcmd{\@maketitle}{\vspace*{12pt}}{\vspace*{6pt}}{}{}
\patchcmd{\abstract}{\vspace*{12pt}}{\vspace*{7pt}}{}{}
\patchcmd{\endabstract}{\vspace*{12pt}}{\vspace*{5pt}}{}{}
\makeatother
\AtBeginDocument{%
  \crefname{table}{Table}{Tables}%
  \crefname{figure}{Figure}{Figures}%
  \clubpenalty=10000
  \widowpenalty=10000
  \brokenpenalty=5000
}

\usepackage{needspace}
\newif\ifshowrtlcatalog
\newcommand{\suppref}[1]{\ref{#1}}
\usepackage{tikz}
\usetikzlibrary{arrows.meta}
\definecolor{linkblue}{rgb}{0.17,0.35,0.56}
\usepackage[breaklinks,colorlinks,allcolors=linkblue]{hyperref}
\hypersetup{pdftitle={R2GSkills: Circuit Dataset Construction Harness with Repair Knowledge},
  pdfauthor={Shan Shen, Ao Yang, Zewei Zhou, Yue Yuan, Yule Sheng, Ruichao He, Danyang Zhang, Daying Sun}}
\newcommand{\RTitleLogo}{%
  \makebox[0pt][l]{%
    \raisebox{-3.113bp}[9.65bp][0pt]{%
      \pdfliteral direct{/Artifact BMC}%
      \includegraphics[width=81.654bp]{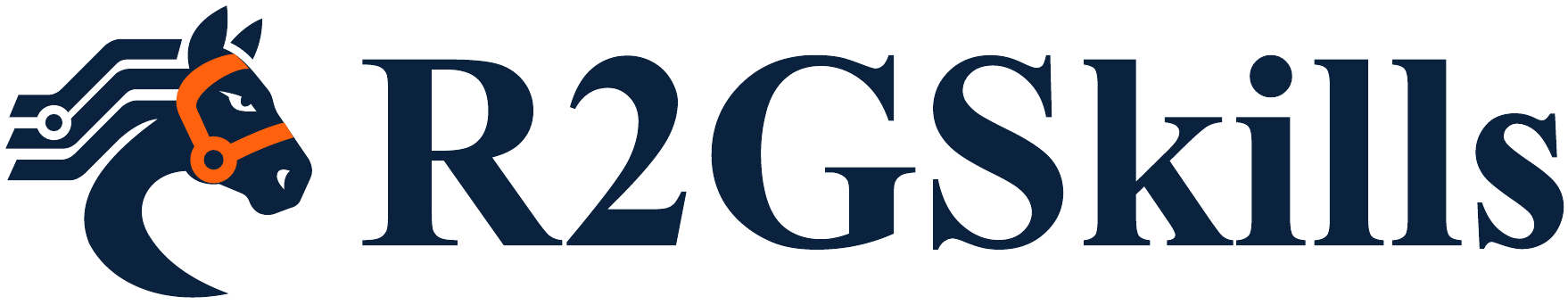}%
      \pdfliteral direct{EMC}}}%
  \kern18.779bp%
  \resizebox{62.875bp}{\height}{%
    \pdfliteral direct{3 Tr}R2GSkills\pdfliteral direct{0 Tr}}%
  \kern0.048em}
\title{\RTitleLogo: Circuit Dataset Construction Harness with Repair Knowledge}
\author{Shan Shen \quad Ao Yang \quad Zewei Zhou \quad Yue Yuan\\
  Yule Sheng \quad Ruichao He \quad Danyang Zhang \quad Daying Sun\\[3pt]
  {\normalsize Nanjing University of Science and Technology}\\[2pt]
  {\normalsize Code: \url{https://github.com/ShenShan123/r2g-skills}}}
\begin{document}
\maketitle
\begin{abstract}
Learning from circuit layouts requires diverse datasets that preserve spatial geometry and circuit connectivity. Existing datasets and EDA agents address complementary stages, but corpus expansion still requires repeated source qualification, physical repair, and representation verification. We present R2GSkills, an extensible agent harness that automatically acquires open-source RTL and converts qualified designs into verified image and graph datasets. The Repair Knowledge Base (RKB) lets users apply validated recipes to new designs and contribute fixes for newly encountered failures. Reusable converters generate images and graphs at multiple physical-design stages. Independent validators compare these outputs with raw EDA artifacts to catch errors that tensor shapes alone cannot reveal. Compared with LLM-only repair using the same model and EDA tools, the harness raises repair success on 1,198 eligible baseline failures from 47.8\% to 82.0\% with DeepSeek and from 77.9\% to 88.7\% with GPT. Mean API cost per case falls from \$0.178 to \$0.045 with DeepSeek and from \$0.229 to \$0.088 with GPT. On all 120 test designs, R2GSkills passes every image and graph check. None of the converters developed with GPT or DeepSeek passes the full set of image checks or the full set of graph checks on any test design. We have released the dataset, which currently contains 6,010 physical implementations of 1,795 RTL designs across four platforms: ASAP7, Nangate45, SKY130HD, GF180. The same acquisition and conversion procedures can extend the dataset to any open-source designs.
\end{abstract}
\section{Introduction}
\begin{figure*}[!t]
\centering
\includegraphics[width=\linewidth]{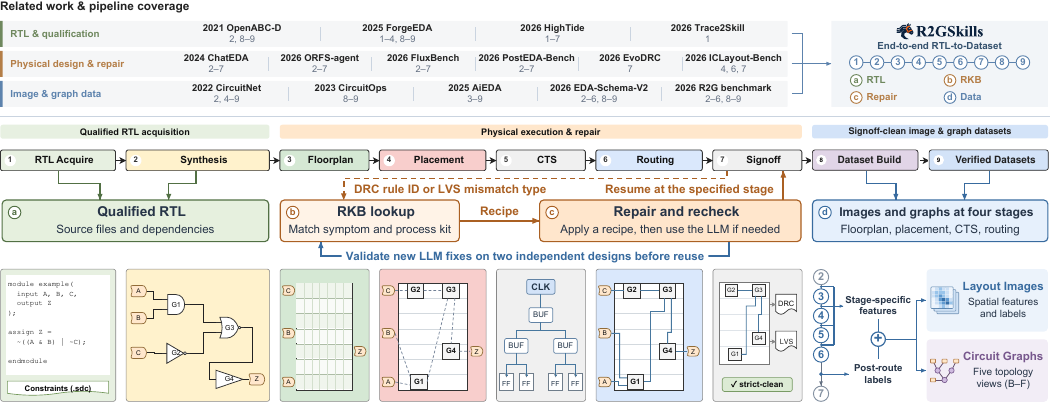}
\caption{\textbf{Related-work coverage and our RTL-to-dataset workflow.} Numbers indicate the stages each work covers. Orange arrows trace recipe selection, repair, and rechecking. \R queries the Repair Knowledge Base (RKB) by symptom and process kit and calls the LLM for unresolved cases. The blue return arrow shows how new LLM fixes enter the RKB after validation on two independent designs.}
\label{fig:workflow}
\end{figure*}

Large, curated corpora have enabled advances in vision and language~\citep{imagenet,pile}. Circuit learning likewise
needs diverse designs with reliable physical annotations. These data connect two complementary views: images
capture spatial patterns for congestion, design-rule violation, and IR-drop
prediction~\citep{circuitnet,routenet,gpdl,mavirec,circuitformer,aidrc}, while graphs encode connectivity for
predicting timing, wirelength, and parasitic properties~\citep{circuitops,r2gbenchmark}. As \cref{fig:workflow} shows, producing either view requires
an extensive implementation flow: acquire and synthesize RTL, place cells, synthesize the clock tree, route wires,
and check design rules (DRC) and layout--netlist correspondence (LVS). Scaling circuit data therefore requires
a repeatable way to carry new designs through this entire chain. A useful data-construction system must both
reach a verified implementation and preserve its physical meaning in the representation released for learning.

Circuit datasets often share open-source RTL designs and process kits.
For instance, OpenABC-D, CircuitOps, EDA-Schema-V2, and R2G all include
\texttt{jpeg}; OpenABC-D and R2G also share \texttt{aes\_secworks} and
\texttt{aes\_xcrypt}~\citep{openabcd,circuitops,edaschemav2,r2gbenchmark}.
Design flows also reuse process resources such as the Nangate45 open-cell
library~\citep{nangate45}, the SkyWater SKY130 PDK~\citep{sky130pdk}, the
GlobalFoundries GF180MCU PDK~\citep{gf180pdk}, and the ASAP7 predictive
PDK~\citep{clark2016asap7}. By retaining resolved source dependencies, compatible toolchains,
and verified repairs together, dataset builders can reuse them when implementing new designs
and converting them into training data (\cref{fig:workflow}).

That reuse must preserve the conditions that make circuit data meaningful. A completed layout
must satisfy the specified design rules and match its intended netlist; DRC and LVS test these
two requirements. Reaching this state often requires iterative repair of the violation spots. In our corpus containing 1,795 designs, one
contact-enclosure rule causes failures on 321 GF180 designs, while antenna violations affect
122 Nangate45 designs. 
The iterative design flow along with these repeated symptoms turns repair into an opportunity to accumulate
experience: a solution verified on independent designs can become an executable procedure for
subsequent runs. Physical-design engineers work this way, retaining successful interventions
instead of diagnosing every recurring failure from scratch. We bring the same pattern to
agents: stored knowledge addresses known symptoms, while LLM reasoning explores new repairs
and supplies candidates for further reuse.

From the perspective of dataset construction, converting layouts and netlists into images and graphs must preserve the circuit's physical measurements and connectivity.
A misplaced label or an incorrect edge can remain hidden inside a tensor with the expected shape or the distribution. Independent conversion checks compare image values, graph connectivity, and feature--label
assignments with raw EDA artifacts. Reusing the checked builders carries these definitions to
each additional design. Physical acceptance and representation correctness thus form two
connected requirements for extending the dataset.

Motivated by the experience and workflow reuse, we present \R shown in \cref{fig:workflow}, an \emph{agent harness} for extensible circuit dataset construction.
It coordinates environment provisioning, qualified RTL acquisition, physical implementation
and repair, and verified image/graph conversion. Qualified sources, validated repair knowledge,
and checked conversion procedures remain available across runs and agent backends.
Our contributions are:
\begin{itemize}[leftmargin=*,itemsep=1pt,topsep=2pt]
\item \textbf{A reusable end-to-end agent harness} (\cref{sec:system}). Expanding a circuit corpus requires
reconstructing compatible tools, resolving source dependencies, and carrying designs through physical implementation.
\R packages these requirements into four connected modules with executable acceptance checks and traceable
outputs. New designs can follow the same construction procedure, making dataset expansion repeatable across runs
and agent backends.
\item \textbf{An extensible Repair Knowledge Base} (\cref{sec:skill-signoff}). Recurring physical failures otherwise require repeated diagnosis and repair exploration. \R indexes executable repairs by failure symptom and validates new LLM-generated fixes on independent designs before reuse. These procedures preserve successful experience for reuse across designs and agent backends. Different users can contribute repairs under the same validation rules, allowing the RKB to expand as new designs and failure types are encountered. Accumulated knowledge handles recurring problems, concentrating model reasoning on unresolved cases.
\par\Needspace{3\baselineskip}
\item \textbf{Verified image and graph construction} (\cref{sec:skill-graph}). 
Reusable converters generate circuit images and graphs across floorplanning, placement, clock-tree synthesis, and routing, preserving stage-specific information for downstream learning. Independent validators reconstruct references directly from raw EDA artifacts to assess numerical accuracy, graph connectivity, and feature--label assignments. These checks evaluate whether the generated datasets faithfully represent the implemented circuits as new designs are added.
\end{itemize}

\section{Related Work}
\label{sec:related}

\textbf{Circuit datasets and learning.} Public resources cover complementary implementation stages and representations. OpenABC-D provides synthesis states~\citep{openabcd}, while ForgeEDA extends collection through placement~\citep{forgeeda}. CircuitNet and CircuitNet~2.0 provide image and netlist data for physical prediction~\citep{circuitnet,circuitnet2}; EDA-Schema-V2 exposes stage-resolved multimodal records~\citep{edaschemav2}, and CircuitNet~3.0 expands RTL, netlist, and layout instances through task-oriented augmentation~\citep{circuitnet3}. CircuitOps and AiEDA provide representation infrastructure~\citep{circuitops,aieda}, and R2G standardizes five circuit-graph views~\citep{r2gbenchmark}.

\Needspace{3\baselineskip}
CNN-based predictors use layout images to predict routability, design-rule violations, and IR drop~\citep{routenet,gpdl,mavirec,aidrc}. Graph-based methods use circuit connectivity to predict timing and cell or interconnect delays~\citep{timinggnn,preroutgnn} and to guide macro placement~\citep{mirhoseini2021graph}. Some tasks draw on both representations. For example, PGNN predicts DRC hotspots by combining a U-Net over spatial congestion features with a GNN over a pin-proximity graph~\citep{baek2022pgnn}. For each implemented design, \R extracts both layout images and netlist graphs, so predictors can use spatial patterns, circuit connectivity, or both.

\Needspace{3\baselineskip}
\textbf{Agents for physical design.} ChatEDA and ORFS-agent use LLMs to drive EDA tools and optimize flow
parameters~\citep{chateda,orfsagent}. HighTide provides an agent-curated VLSI benchmark~\citep{hightide}, and
tool-interactive benchmarks evaluate RTL-to-GDS execution~\citep{rtltogdsbench}. ICLayout-Bench evaluates custom
layout generation from transistor-level netlists through independent physical checks, parasitic extraction, and
post-layout simulation~\citep{iclayoutbench}. These tasks emphasize execution and design quality. Dataset expansion
also requires retaining usable sources and repair procedures across runs, so that engineering knowledge remains
available when an agent encounters a new design. \R organizes these reusable assets within the harness.

\textbf{Repair knowledge.} PostEDA-Bench evaluates agents on two physical-design tasks: improving power, performance, and area in an implementation flow, and fixing design-rule violations in layouts~\citep{postedabench}. EvoDRC derives layer-specific repair skills from a reference design and updates them using repair actions and DRC outcomes on the target layout~\citep{evodrc}. Trace2Skill studies RTL design tasks, mining repeated agent runs for successful strategies and recurring errors, then using verifier feedback to select skills for subsequent runs~\citep{trace2skill}. Building on these studies, we develop \R to further explore how agents can learn and reuse repair knowledge in physical design.
\Needspace{4\baselineskip}
\section{Method: Agent Harness}
\label{sec:system}
\label{sec:skill-arch}
\begin{figure}[!b]
\centering
\includegraphics[width=\linewidth]{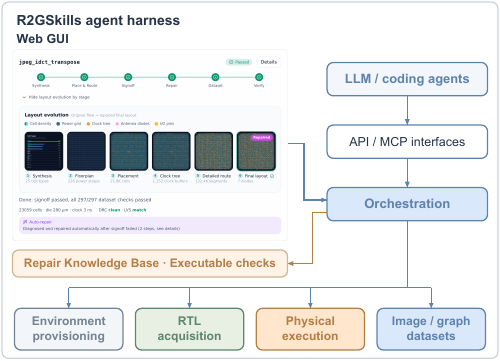}
\caption{\textbf{\R agent harness architecture.} The agent interfaces share an orchestration layer that connects environment provisioning, RTL acquisition, physical execution and repair, and dataset construction. The RKB stores validated recipes for reuse across designs. The web interface displays execution progress, layouts, and verification results.}
\label{fig:method_workflow}
\end{figure}

\Cref{fig:method_workflow} shows how \R coordinates four modules to turn RTL designs into datasets: environment provisioning (\cref{sec:skill-install}), qualified RTL acquisition (\cref{sec:skill-rtl}), physical execution and repair (\cref{sec:skill-signoff}), and image and graph dataset construction (\cref{sec:skill-graph}). Each module packages agent instructions, executable programs,
and acceptance checks. An orchestration layer exposes a common tool registry through the
built-in agent loop and a Model Context Protocol server; coding agents can also load the
modules as skills. These interfaces use the same domain procedures, repair knowledge, and
checks, so changing the model preserves the construction workflow. The web interface lets
users submit designs and inspect execution progress, stage layouts, repair attempts, and
verification results.
\par
Source records preserve repository revisions and dependencies; physical runs bind check
reports to the final layout; dataset records identify the stages and files behind features
and labels. These records connect qualified RTL to learning samples while sources, repair
knowledge, and converters remain reusable across runs.

\subsection{Environment Provisioning}
\label{sec:skill-install}
One bootstrap command provisions open-source EDA tools, the ASAP7, Nangate45, SKY130HD, and GF180 process
kits, and Python dependencies on x86-64 Linux with glibc~2.35 or newer, without administrator
privileges. ASAP7 signoff uses site-provided Calibre and official rule decks
(Appendix~\suppref{app:installation}). The installer records installation paths and verifies readiness.
OpenROAD, Yosys, and KLayout
ship as a relocatable, checksum-pinned bundle matching our experiments. Kit checks cover
DRC and LVS resources, antenna rules and diode cells, RC-extraction rules, and timing libraries;
platform-specific resources include a Nangate45 LVS deck. The resulting environment supports
both implementation and verification (Appendix~\suppref{app:environment-method}).

\subsection{Qualified RTL Acquisition}
\label{sec:skill-rtl}
The acquisition module builds a diverse collection of synthesis-qualified RTL designs from
public repositories. It recovers complete source dependencies, verifies synthesis, and groups
equivalent candidates into design families before selecting across repositories, functions,
and sizes.

\textbf{Discover.} The module searches by hardware function and HDL and expands candidates through repository
relationships, dependency manifests, and README links. Search sources are prioritized by their observed yield of
new qualified designs and their coverage of underrepresented functions and sizes. Repositories inherit these
priorities, adjusted by evidence of RTL content, so promising sources are fetched first.

\Needspace{3\baselineskip}
% \textbf{Recover and qualify.} Within each repository, the module identifies candidate top modules from build metadata and module hierarchy, resolves their source dependencies, and checks elaboration and synthesis with Yosys. 
% Users can specify a design-size range in terms of the number of mapped cells after synthesis. To limit the time spent on repeated implementation and signoff runs, we selected designs with 100--99{,}999 mapped cells under a common synthesis flow for the acquisition and repair experiments (\cref{sec:exp2,sec:exp3}). Acceptance requires a pinned, retrievable revision, complete dependencies, verified license information, a logic-driven output, and no unresolved modules.

\textbf{Recover and qualify.} Within each repository, the module identifies candidate top modules from build metadata and module hierarchy, resolves their source dependencies, and checks elaboration and synthesis with Yosys.
Users can set their own lower and upper bounds on the size of RTL designs included in the search, measured by the number of mapped cells after synthesis. For the acquisition and repair experiments (\cref{sec:exp2,sec:exp3}), we limited the search to designs with 100--99{,}999 mapped cells under a common synthesis flow to reduce the time spent on repeated signoff runs. Acceptance requires a pinned, retrievable revision, complete dependencies, verified license information, a logic-driven output, and no unresolved modules.

\textbf{Deduplicate and diversify.} Source and netlist hashes group equivalent candidates into design families.
Selection admits one design per family and at most four per repository, prioritizing underrepresented repositories,
functions, and size ranges. Related designs that share source files, a project, or a module hierarchy remain in the
same split group, preventing related designs from crossing training and evaluation splits
(Appendix~\suppref{app:acquisition-method}).

\Needspace{4\baselineskip}
\subsection{Physical Execution and Repair}
\label{sec:skill-signoff}
Physical-design engineers reuse fixes across circuits. \R stores these fixes as executable
recipes in the Repair Knowledge Base (RKB). As \cref{fig:workflow} shows, when implementation
or signoff fails, \R first tries matching recipes. The LLM handles unresolved cases, and
validated fixes become available to other designs.

\textbf{RKB lookup.} \R indexes failures by process kit, flow stage, and symptom.
For DRC, the rule identifier and violation locations help identify the affected cells or nets.
For LVS, \R uses the mismatch type and evidence such as the counts of unmatched nets in
the layout and schematic. Before signoff, tool logs identify the failed step and error.
\R filters recipes by validation status, available files, and permitted edits, then ranks them
by past success and partial improvement, giving priority to evidence from the same process.
For example, when the GF180 contact-enclosure rule (CO.6a) dominates, \R maps violations into each
cell's local coordinates, accounting for rotations and reflections. If at least 80\% of
these violations fall at the same position in one cell type and a functionally equivalent
alternative exists, \R excludes that type during reimplementation. For Nangate45 antenna
violations, \R locates the affected nets in the DEF layout, inserts diodes on those nets,
and tightens routing constraints. For setup violations, \R uses timing reports and the netlist
to identify candidate fixes such as relaxing forced adder mapping or, on ASAP7, selectively
swapping in faster low-threshold cells.

\textbf{Repair and recheck.} Each recipe specifies the edits, the stage to resume, and the checks
to repeat. \R verifies reusable files, applies the edits, resumes the flow, and checks routing,
timing, DRC, and LVS. If an edit reduces violations, the next attempt builds on that result.
If it causes a regression, \R rolls it back.
Acceptance requires clean DRC and matching LVS on the same final layout (\cref{sec:exp3}).

\textbf{RKB expansion.} Paired trials on independent designs compare built-in strategies
with a no-repair control. From successful LLM repairs, \R extracts up to four configuration
or script edits that preserve the RTL, timing constraints, and source files. It rejects
design-specific fixes and edits that disable checks. A recipe qualifies for reuse once it passes signoff
on designs from two independent split groups. \R also groups similar fixes for the same symptom
and process into families. If the variants in a family collectively pass signoff on designs from
at least three such groups, \R can select one representative recipe for trial.
\R tries eligible recipes after the built-in strategies and before calling the LLM.
Reuse outcomes determine which recipes remain available (Appendix~\suppref{app:repair-method}).

\textbf{Efficient signoff.} In our setup, the commercial tool Calibre already provides fast
signoff on ASAP7, so we focused our optimizations on the open-source verification flows.
On Nangate45, \R partitions the layout into tiles for parallel
geometric checks in KLayout and traces whole nets for antenna and connectivity checks.
With 36 workers, the tiled check finished all 167 designs in 11 minutes. The original deck
was still running after 11 hours. On SKY130HD and GF180, Magic skips extraction of
parasitics that Netgen does not use for LVS. On a design with 35{,}006 components, this
reduced total LVS time, including extraction and comparison, from 1{,}412 to 37--44 seconds.
The extracted SPICE netlist and the Netgen report were both byte-for-byte identical across runs.
All repair methods use the same signoff procedure on each platform.

\subsection{Image and Graph Dataset Construction}
\label{sec:skill-graph}
\R converts verified implementations into images of layout geometry and graphs of circuit
connectivity. Shared builders retain source provenance and stage-specific inputs and apply
the same feature, label, and validation definitions to each additional design.

\suppressfloats[t]
\begin{figure}[t]
\centering
\includegraphics[width=\linewidth]{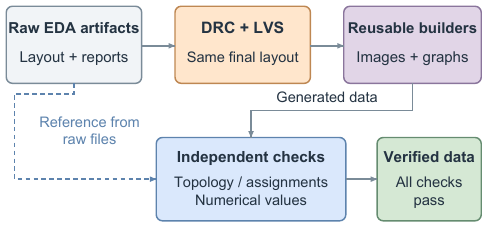}
\caption{\textbf{Physical acceptance and independent data checks.} DRC and LVS accept the same final layout.
Generated data (solid) are checked against references independently derived from raw files (dashed)
for topology, feature--label assignments, and values.}
\label{fig:dataset-verification}
\end{figure}

\textbf{Images.} \R constructs layout images from design snapshots taken at four stages: floorplanning, placement, clock-tree synthesis (CTS), and routing. A shared routing grid aligns input features and prediction targets pixel by pixel across stages. The six placement image channels encode cell density, macro coverage, pin density, power density, rectangular uniform wire density (RUDY)~\citep{spindler2007rudy}, and pin RUDY. The latter two estimate routing demand from pin geometry (see Appendix~\suppref{app:dataset} for both definitions and the congestion labels). Congestion and static IR-drop labels are derived from the corresponding routed result and shared across stages. For prediction before routing, inputs come from the selected pre-route stage and exclude routed-wire information.

\textbf{Graphs.} \R supports four prediction stages---floorplanning, placement, clock-tree synthesis (CTS), and
routing---and five complementary topology views (B--F) following the R2G benchmark~\citep{r2gbenchmark}. \Cref{fig:graph-views} shows how the five views encode the same netlist by representing gates, pins, and nets as nodes or edges. Across stages, graphs retain node identities and share post-route labels. Each graph uses only features available before its prediction stage and masks missing measurements.
The experiments in \cref{sec:exp4-gnn} show that prediction accuracy varies with the
combination of GNN and graph view. Different tasks favor different combinations, so
\R lets users choose the view most suited to their prediction target.

\textbf{Labels and prediction targets.} \R provides 11 prediction labels spanning circuit elements, signal groups, and whole designs: congestion, IR drop, and path delay on gate nodes; wirelength and ground capacitance on net nodes; coupling capacitance between nets; equivalent resistance between pins on the same net; signal-group wirelength; worst setup slack; chip-wide congestion rate; and total wirelength. Normalized labels retain their corresponding raw physical values. We evaluate congestion prediction with layout and netlist inputs, along with five representative industrial prediction tasks on graphs (\cref{sec:exp4-prediction,sec:exp4-gnn}). Appendix~\suppref{app:multimodal} tests how paired inputs, training-set size, and repository coverage affect prediction.

\textbf{Verification.} Passing DRC and LVS reports are linked to the same final layout through artifact identity. As \cref{fig:dataset-verification} shows, independent checkers reconstruct reference image values, graph topology, features, and labels directly from raw EDA files. They verify numerical agreement, assignment to the correct pixel or circuit entity, stage-specific input restrictions, and missing-value masks. Together, physical verification and independent conversion checks ensure that accepted samples preserve the circuit's physical and structural information. \Cref{tab:cutoff} lists the inputs available at each graph prediction stage.

\Needspace{4\baselineskip}
\section{Experiments}
\label{sec:experiments}

\paragraph{Experimental setup.}
Throughout the paper, DeepSeek and GPT denote the fixed DeepSeek Flash~4.1 and \mbox{GPT-6.1-Sol} models, respectively. We evaluate physical repair on single-clock designs across ASAP7, Nangate45, SKY130HD, GF180.
Each platform uses its own signoff rules (Appendix~\suppref{app:repair-protocol}).
The following experiments specify their design cohorts, resource budgets, and acceptance criteria.

\Needspace{4\baselineskip}
\subsection{Environment Provisioning}
\label{sec:exp1}

Provisioning starts with a single bootstrap command. We evaluate it in three fresh Ubuntu~22.04 containers. In each run, a DeepSeek agent follows the documented procedure, and an independent checker tests the EDA tools, Python learning stack, and readiness of all four process platforms. \Cref{tab:exp1} shows that all three installations passed all 17 checks and took 33 minutes on average. All three produced identical tool versions. Appendix~\suppref{app:installation} gives the tool versions and deployment conditions.

\begin{table}[tb]
  \caption{\textbf{Toolchain provisioning.} Results cover three independent installations. Resource values are per-installation means.}
  \label{tab:exp1}
  \centering\footnotesize
  \setlength{\tabcolsep}{0pt}
  \begin{tabular*}{\columnwidth}{@{\extracolsep{\fill}}lr@{}}
    \toprule
    \textbf{Verification} & \textbf{Passed runs} \\
    \midrule
    EDA, HDL and signoff tools & 3/3 \\
    Python learning stack & 3/3 \\
    Nangate45 / SKY130HD / GF180 / ASAP7 & 3/3 \\
    \textbf{All 17 checklist items} & \textbf{3/3} \\
    \bottomrule
  \end{tabular*}
  \par\vspace{5pt}
  \begin{tabular}{@{}*{3}{>{\centering\arraybackslash}p{0.333\columnwidth}}@{}}
    Model calls & API cost (USD) & Time (h) \\
    \normalsize\textbf{69} & \normalsize\textbf{0.084} & \normalsize\textbf{0.55} \\
    \bottomrule
  \end{tabular}
\end{table}
\Needspace{4\baselineskip}
\subsection{Qualified RTL Acquisition}
\label{sec:exp2}
We compare \R with each model's native harness on the same RTL acquisition task: Codex for GPT and DeepSeek Harness (DSH) for DeepSeek. Users can specify both the number of designs to acquire and their target size ranges. To control runtime and cost, we ask each harness to acquire 200 open-source Verilog/SystemVerilog designs per run. We measure design size by the number of mapped cells after synthesis on SKY130HD and use the same allocation across runs: 70 designs with 100--999 cells, 90 with 1{,}000--9{,}999 cells, and 40 with 10{,}000--99{,}999 cells. Each repository can contribute at most four designs.
Each run receives four CPU cores, a 48-hour time budget, and a 200M-token budget.
After submission is locked, an independent evaluator retrieves the sources again and checks licenses, compilation
dependencies, synthesis, mapped size, functional inputs and outputs, and exact-netlist deduplication.
API cost is computed from recorded token categories at fixed published rates.

\begin{table}[!b]
\caption{\textbf{\R acquires designs from more repositories at lower API cost.} Each column reports one acquisition run. DSH denotes DeepSeek Harness.}
\label{tab:exp2}
\centering\footnotesize
\setlength{\tabcolsep}{3pt}
\begin{tabular*}{\columnwidth}{@{\extracolsep{\fill}}lcccc@{}}
\toprule
& \multicolumn{2}{c}{GPT} & \multicolumn{2}{c}{DeepSeek} \\
\cmidrule(lr){2-3}\cmidrule(l){4-5}
& Codex & \R & DSH & \R \\
\midrule
\#Repositories/run\metricup & 90 & \textbf{136} & 86 & \textbf{132} \\
\#Tokens/run (M)\metricdown & 85.5847 & \textbf{0.0121} & 92.7683 & \textbf{0.0473} \\
Cost/run (USD)\metricdown & 10.896 & \textbf{0.041} & 1.312 & \textbf{0.033} \\
Time/run (h)\metricdown & 2.62 & 4.76 & 4.98 & 6.79 \\
\bottomrule
\end{tabular*}
\end{table}

\Cref{tab:exp2} compares repository coverage, token usage, API cost, and acquisition time for each model. All four runs qualify 200/200 designs with the same size allocation. With GPT, \R covers 136 repositories versus Codex's 90, a 51.1\% increase. With DeepSeek, it covers 132 versus DSH's 86, a 53.5\% increase.
\Cref{tab:diversity} in Appendix~\suppref{sec:diversity} shows that expanding coverage from six to 30 repositories improves both congestion and static IR-drop prediction at a fixed budget of 30 labeled training designs.
\R reduces total tokens from 85.6M to 0.0121M with GPT and from 92.8M to 0.0473M with DeepSeek, saving more than
99.9\% in both comparisons. The corresponding API cost falls by 99.6\% and 97.5\%, respectively.
In \R, the LLM plans the search, while deterministic programs download source files, resolve dependencies, and qualify designs.
Compared with the native harnesses, acquisition time increases from 2.62 to 4.76 hours with GPT and from 4.98 to 6.79 hours with DeepSeek.
For dataset expansion, the substantial gains in repository coverage and reductions in API cost make the additional acquisition time worthwhile.
Appendix~\suppref{app:exp2} specifies acquisition budgets and resource accounting.

\Needspace{4\baselineskip}
\subsection{Physical Execution and Repair}
\label{sec:exp3}
With a fixed baseline for each of four platforms, the same 1{,}249 RTL designs yield 4{,}996 cases.
Before evaluating repairs, we select all 1{,}198 eligible failures, with 220 on
Nangate45, 56 on SKY130HD, 400 on GF180, and 522 on ASAP7 (\cref{tab:scope}).
The final layout must pass both DRC and LVS under its platform's rules. RTL edits also
require formal equivalence to the original design (Appendix~\suppref{app:repair-protocol}).
We test how well the full workflow repairs failures, what new recipes add, and how much
the harness contributes with the model held fixed.

\begin{figure}[!b]
\centering
\includegraphics[width=\linewidth,trim=0 8bp 0 0,clip]{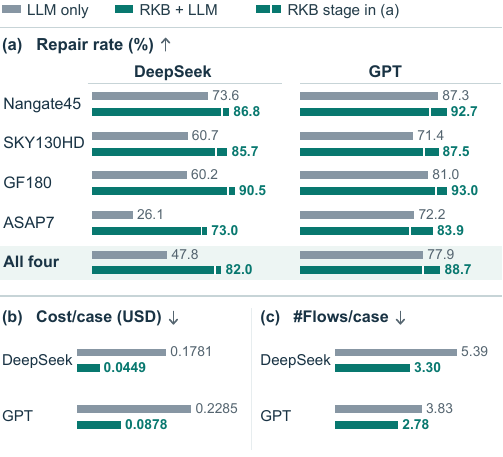}
\caption{\textbf{Repair coverage and resource use.} (a) Repair rates by platform. White ticks mark the share repaired by the RKB before LLM fallback. (b, c) Mean API cost and EDA flow runs per case across all 1{,}198 failures.}
\label{fig:repair-comparison}
\end{figure}

\subsubsection{Repair Effectiveness and Efficiency}
\label{sec:exp3-modes}
We compare \emph{RKB + LLM repair}, which applies recipes from the frozen RKB before invoking the model on unresolved cases, with \emph{LLM-only repair}, which uses the same model and EDA tools without the RKB.
Across the four platforms, \R repairs 982 of 1{,}198 cases (82.0\%) with DeepSeek,
up from 573 (47.8\%) with LLM-only repair. With GPT, it repairs 1{,}063 cases
(88.7\%), up from 933 (77.9\%). Both models repair more cases on every platform
(\cref{fig:repair-comparison,tab:exp3}).

\Needspace{8\baselineskip}
Stored recipes repair 931 cases (77.7\%) before fallback. Autonomous repair resolves
another 51 with DeepSeek and 132 with GPT. Reusing recipes for recurring failures
focuses model reasoning on cases that need new solutions.
Mean API cost per evaluated case falls from \$0.1781 to \$0.0449 with DeepSeek
and from \$0.2285 to \$0.0878 with GPT. The corresponding mean numbers of EDA flow
runs fall from 5.39 to 3.30 and from 3.83 to 2.78
(\Cref{fig:repair-comparison}(b,\,c) and \cref{tab:exp3cost}).

\Needspace{4\baselineskip}
\subsubsection{Extending the Repair Knowledge Base}
\label{sec:exp3-reuse}
\begin{figure}[!t]
\centering
\includegraphics[width=\linewidth]{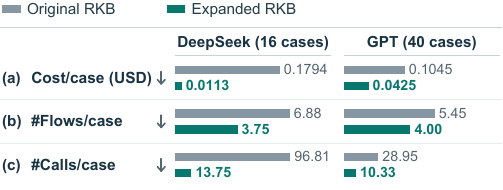}
\caption{\textbf{Resource use before and after RKB expansion.} Bars show mean API cost, EDA flow runs, and model calls per case. Both versions use the same cases for each model.}
\label{fig:exp3-reuse}
\end{figure}

\Cref{fig:exp3-reuse} compares API cost, EDA flow runs, and model calls with the original and expanded versions of the RKB on cases where newly added recipes apply. This experiment tests how accumulated repair knowledge reduces repeated model reasoning.
One round of learning yields one DeepSeek recipe and three GPT recipes from the models' successful repairs.
Each is verified on two independent benchmark designs. Among the 1{,}198 failures, the new recipes
apply to 16 DeepSeek and 40 GPT cases that previously needed autonomous repair. On each matched case,
we compare the original and expanded versions of the RKB from the same failed project, measuring resource use
for the complete workflow during reuse.
The new recipes directly repair 15 of the 16 DeepSeek cases and 33 of the 40 GPT cases, including nine
previously unresolved by DeepSeek and three by GPT.
Reuse-stage API cost decreases by 93.7\% and 59.3\%, while EDA flow runs decrease by 45.5\% and 26.6\%,
respectively.
The added recipes expand coverage while reducing repeated model reasoning.
\Cref{tab:rkb-reuse-resources} in Appendix~\suppref{app:repair-reuse} reports totals and percentage reductions for each model.

\Needspace{7\baselineskip}
\subsubsection{Harness Contribution}
\label{sec:exp3-native}
We compare \R with DeepSeek Harness (DSH) and Codex on 200 design--technology
cases, with 50 baseline failures sampled at random per platform. Within each model, the two harnesses receive the
same failed projects, EDA tools, repair budgets, and acceptance checks. \R runs
with its RKB enabled.

% Source summaries for the paired comparison. Order is DSH, R2G (DeepSeek), Codex, R2G (GPT).
% 150 cases (Nangate45/SKY130HD/GF180): fixed 112/137/125/141, flows/case
% 2.60/3.17/3.10/2.97, reported USD/fix 0.1099/0.0239/0.38/0.0155.
% 50 cases (ASAP7): fixed 10/17/33/39, flows/case 2.64/5.46/3.58/4.46,
% total USD 7.51/9.15/23.95/19.94, tokens (M) 385.6/287.6/115.7/76.5,
% calls/case 90.4/88.0/65.6/48.0.
\begin{figure}[!tb]
\centering
\includegraphics[width=\linewidth]{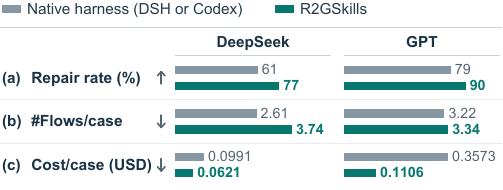}
\caption{\textbf{Harness comparison on 200 cases, 50 per platform.} Mean EDA flow runs and estimated API cost per case include unsuccessful repairs (\cref{tab:repair-group-resources}).}
\label{fig:exp3-native}
\end{figure}

\Cref{fig:exp3-native} shows that with DeepSeek, \R repairs 77\% of cases compared with 61\% for DSH. With GPT, \R repairs 90\% compared with 79\% for Codex.
\mbox{For both models}, \R runs more EDA flows per case but lowers the estimated API cost per case.

\subsection{Dataset Construction and Comparison}
\label{sec:exp4-validation}

\textbf{Dataset Construction and Verification.}
GPT and DeepSeek develop converters from format documentation, a format checker, and development
examples, with a budget of 200 model calls per run. We freeze the converters before testing.
The 120 signed-off test designs come from different repositories and are balanced across small,
medium, and large designs, with 30 each on ASAP7, Nangate45, SKY130HD, GF180.
On each test design, we evaluate the image sets and five graph views (B--F) produced by three
independently developed converters from each model.

Independent checkers reconstruct references from raw EDA artifacts and apply eight image
checks and 900 graph checks per design. They verify connectivity and multiplicity; assignment
of features and labels to the correct circuit entities or pixels; and numerical values,
normalization, and missing-value positions. A product passes only if every check passes
(Appendix~\suppref{app:conversion}).
\begin{table}[!b]
  \caption{\textbf{Conversion checks and development costs.}
  We report model calls and API cost per development run. Images and Graphs count designs passing all checks. The median graph-check pass rate is taken across designs within each run. Ranges span runs.}
  \label{tab:conv}
  \centering\footnotesize
  \setlength{\tabcolsep}{1.5pt}
  \begin{tabular*}{\columnwidth}{@{\extracolsep{\fill}}lccccc@{}}
    \toprule
    & \multicolumn{2}{c}{Development} & \multicolumn{2}{c}{Passed / 120} & Graph checks \\
    \cmidrule(lr){2-3}\cmidrule(lr){4-5}
    Converter & \#Calls/run & Cost/run (USD) & Images & Graphs & Median (\%) \\
    \midrule
    \R & -- & -- & \textbf{120} & \textbf{120} & \textbf{100} \\
    GPT & 45--91 & 0.99--1.97 & 0 & 0 & 75--93.6 \\
    DeepSeek & 200 & 0.32--0.46 & 0 & 0 & 0--80 \\
    \bottomrule
  \end{tabular*}
\end{table}
\Cref{tab:conv} shows that \R passes every image and graph check on all 120 test designs.
No converter written by GPT or DeepSeek passes all image checks or all graph checks on any design.
One GPT converter achieves a median graph-check pass rate of 93.6\% per design without producing a single fully verified graph.
Even tensors of the expected shape can contain incorrect congestion, RUDY, or pin RUDY values,
connect the wrong nets with coupling-capacitance edges, or misreport pin timing, pin types, or cell identifiers.
Reusable converters and independent checks preserve the correspondence between each new design and its representations.

\begin{table*}[!t]
\caption{\textbf{Comparison of \R with existing circuit datasets.}}
\label{tab:dataset-coverage}
\centering\small
\setlength{\tabcolsep}{4pt}
\begin{tabular*}{\textwidth}{@{\extracolsep{\fill}}lrl>{\raggedright\arraybackslash}m{.43\textwidth}@{}}
\toprule
Dataset & \#Designs & Data representations & Prediction labels \\
\midrule
OpenABC-D~\citep{openabcd} & 29 & Graphs & Mapped area, delay \\
CircuitNet (28\,nm)~\citep{circuitnet} & 6 & Images, circuit netlists & Congestion, DRC violations, IR drop \\
CircuitNet~2.0 (14\,nm)~\citep{circuitnet2} & 8 & Images, graphs & Routability, IR drop, timing \\
EDA-Schema-V2~\citep{edaschemav2} & 18 & Images, graphs & Timing, power, area, routing (12 tasks) \\
CircuitNet~3.0 (45\,nm)~\citep{circuitnet3} & 8{,}659 & RTL, circuit netlists, layouts & Early timing, power \\
R2G~\citep{r2gbenchmark} & 30 & Graphs & Half-perimeter wirelength, routed wirelength, via count \\
\midrule
\textbf{\R} & 1{,}795 & Images, graphs &
Cell congestion, chip congestion rate, IR drop, path delay, wirelength (net/group/chip), worst setup slack, ground/coupling capacitance, pin-pair resistance \\
\bottomrule
\end{tabular*}
\end{table*}

\phantomsection\label{sec:exp4-coverage}%
\textbf{Source Diversity and Dataset Extension.}
\Cref{tab:dataset-coverage} compares circuit datasets by the number of source designs, data representations, and prediction labels. \R generates 6{,}010 physical implementations from 1{,}795 source designs across Nangate45, SKY130HD, GF180, and ASAP7. Their image and graph representations span four physical-design stages and cover 11 prediction labels. Among these sources, 784 have implementations on all four platforms, supporting cross-process comparisons with the RTL held fixed. Post-synthesis sizes range from 100 to 305{,}264 mapped cells, extending beyond the 100--99{,}999-cell range used in the acquisition and repair experiments.

The labels cover routing, timing, power integrity, and interconnect parasitics.
\Cref{tab:gnn-main} illustrates how the same circuit supports prediction at three scales.
The five targets are congestion for each gate, wirelength for each signal group,
and worst setup slack, congestion rate, and total routed wirelength for the whole chip.
New designs reuse acquisition, physical implementation, repair, and conversion procedures under consistent data definitions, allowing the collection to expand without rebuilding its generation pipeline. Appendix~\suppref{app:collection} provides platform statistics\ifshowrtlcatalog\ and design manifests\fi.

\subsection{Downstream Tasks}
\label{sec:exp4-prediction}

\textbf{Congestion Prediction Before Routing.}
We use 500 \mbox{Nangate45} designs (350 training, 75 validation, 75 test).
We predict horizontal ($H$) and vertical ($V$) global-routing utilization (usage/capacity), counting tracks occupied by the power grid and blockages.
We test \mbox{U-Net}~\citep{ronneberger2015unet}, \mbox{AxialNet}~\citep{liu2026axialnet}, \mbox{VeriHGN}~\citep{hu2026verihgn}, and MIHC~\citep{zhang2025mihc} with placement images, netlist features, or both.
We extend U-Net with a netlist encoder that maps cell features to grid cells and distributes net features over each net's bounding box.
With images alone, we train AxialNet (four channels) for 100 epochs and U-Net (six) for 200.
Both use log-transformed, standardized inputs and select checkpoints by validation NRMSE.
For image-only VeriHGN, we select checkpoints using the grid head's validation score alone.

\begin{table}[!htbp]
\caption{\textbf{Congestion prediction by input.} We average joint H/V $R^2$ over three seeds per design, then over 75 test designs.}
\label{tab:cnn-main}
\centering\footnotesize
\setlength{\tabcolsep}{1.8pt}
\renewcommand{\arraystretch}{1.09}
\begin{tabular*}{\columnwidth}{@{\extracolsep{\fill}}lrrrrr@{}}
\toprule
& \multicolumn{3}{c}{Mean $R^2$\metricup} & \multicolumn{2}{c@{}}{Both vs.\ images} \\
\cmidrule(lr){2-4}\cmidrule(l){5-6}
Predictor & Images & Netlist & Both & $\Delta R^2$ & Improved \\
\midrule
U-Net & 0.745 & 0.760 & \textbf{0.790} & +0.045 & 74/75 \\
AxialNet & 0.737 & 0.716 & \textbf{0.743} & +0.006 & 58/75 \\
VeriHGN & 0.445 & 0.706 & \textbf{0.727} & +0.282 & 75/75 \\
MIHC & 0.504 & 0.597 & \textbf{0.608} & +0.104 & 72/75 \\
\bottomrule
\end{tabular*}
\tabnote{Netlists retain cell positions for U-Net and VeriHGN. Calibrated RUDY and image-only Attention U-Net~\citep{oktay2018attention} score 0.340 and 0.744, respectively.}
\end{table}

\begin{figure}[!htbp]
\centering
\includegraphics[width=\linewidth]{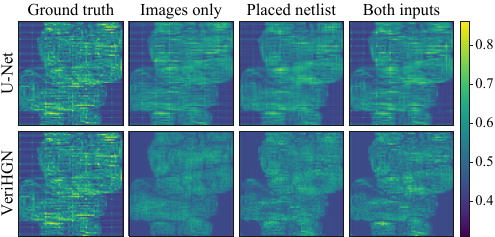}
\caption{\textbf{Routing congestion.} Maps of \texttt{fused\_multiply} (seed~1) show peak utilization $\max(H,V)$ on a shared scale.}
\label{fig:cnn-main-example}
\end{figure}

\Needspace{3\baselineskip}
\Cref{tab:cnn-main} shows that combining inputs improves mean $R^2$ for all four models. Adding netlist features raises U-Net's $R^2$ from 0.745 to 0.790, with gains on 74 of 75 designs.
\Cref{fig:cnn-main-example} shows clearer high-utilization bands with both inputs.
At fixed parameter counts, removing or shuffling connections lowers $R^2$ for U-Net and VeriHGN (Appendix~\suppref{sec:paired-inputs}, \cref{tab:multimodal-inputs,tab:connectivity-controls}).

\Needspace{6\baselineskip}
\phantomsection\label{sec:exp4-gnn}%
\textbf{Graph-based Physical Prediction.}
\R generates graphs for 500 Nangate45 designs, split by design-source group into 350 training, 65 validation, and 85 test designs.
We evaluate 12 predictors on five graph views (B--F) for five post-route targets using inputs available through either floorplanning or clock-tree synthesis (CTS).
The resulting 600 configurations use the same split and training seed, with checkpoints
selected on validation data.
\Cref{tab:gnn-main} shows that no single GNN or graph view achieves the highest $R^2$ across all tasks and stages.
Across 120 comparisons with the predictor, target, and input stage held fixed,
views~B, C, D, E, and~F yield the highest $R^2$ in 15, 32, 21, 27, and 25 cases, respectively.
By capturing different aspects of the same circuit's structure, the five views in \R let users
choose a graph representation suited to each downstream task.

\begin{table}[!htbp]
\caption{\textbf{Physical prediction from circuit graphs.} Each row reports pooled $R^2$ and MAE from the same run for the listed model and graph view. Inputs extend through floorplanning (FP) or clock-tree synthesis (CTS). Chip-wide congestion rate is the percentage of congested routing grid cells. +GT adds global attention. WL denotes wirelength and pp denotes percentage points.}
\label{tab:gnn-main}
\centering\fontsize{8}{10.4}\selectfont
\renewcommand{\arraystretch}{1.13}
\setlength{\tabcolsep}{1pt}
\begin{tabular*}{\columnwidth}{@{\extracolsep{\fill}}lclcrr@{}}
\toprule
Target (MAE unit) & Stage & Model & View & $R^2$ & MAE \\
\midrule
\multirow{2}{*}{Gate congestion}
& FP  & ResGatedGCN & F & 0.2810 & 0.0423 \\
& CTS & GAT         & C & 0.6063 & 0.0316 \\
\midrule[.23pt]
\multirow{2}{*}{Signal-group WL ($\mu$m)}
& FP  & ResGatedGCN & D & 0.7791 & 7.1478 \\
& CTS & HGT+GT      & E & 0.9273 & 2.0875 \\
\midrule[.23pt]
\multirow{2}{*}{Worst setup slack (ns)}
& FP  & RGCN+GT     & D & 0.8421 & 0.1154 \\
& CTS & RGCN+GT     & F & 0.8314 & 0.1194 \\
\midrule[.23pt]
\multirow{2}{*}{Congested gcells (pp)}
& FP  & HAN+GT         & C & 0.7813 & 0.5454 \\
& CTS & ResGatedGCN+GT & F & 0.9402 & 0.4224 \\
\midrule[.23pt]
\multirow{2}{*}{Total WL ($\mu$m)}
& FP  & GINE+GT & B & 0.9453 & 5872.10 \\
& CTS & HAN+GT  & D & 0.9950 & 2560.96 \\
\bottomrule
\end{tabular*}
\end{table}

\FloatBarrier
\Needspace{4\baselineskip}
\section{Conclusion and Limitations}
\label{sec:conclusion}
\R extends circuit datasets by reusing verified toolchains and validated repairs across RTL designs. It checks the resulting images and graphs against raw EDA outputs. With the same LLM, the harness resolves more failures at lower API cost than LLM-only repair. CNN and GNN experiments show that these data support congestion and timing prediction before routing.

\textbf{Limitations.} We evaluated repair on single-clock designs with fewer than 100{,}000 mapped cells. Relatively loose design constraints may limit the range of DRC and LVS failures we observe. The agent harness still has room for improvement in task orchestration, tool coordination, and exception handling. Our largely open-source flow needs further adaptation and validation for more complex commercial PDKs and toolchains.

\label{sec:main_end}
\onecolumn
\linespread{1}\selectfont
\begin{multicols}{2}
\raggedcolumns
\pdfbookmark[1]{LLM Usage Statement}{llm-usage}
\section*{LLM Usage Statement}
OpenAI Codex assisted with parts of the code implementation and with manuscript drafting
and editing. DeepSeek Flash~4.1 and GPT-6.1-Sol were used as the experimental agent backends
specified in Section~\ref{sec:experiments}. The authors reviewed the outputs and take
responsibility for the scientific claims, code, and reported results.

{
    \small
    \pdfbookmark[1]{\refname}{paper-references}
    \setlength{\bibsep}{3pt plus 1pt minus 1pt}
    \renewcommand{\bibpreamble}{\interlinepenalty=10000\raggedright}
    \bibliographystyle{ieeenat_fullname}
    \bibliography{references,circuitnet3}
}
\end{multicols}

\clearpage
\setcounter{page}{1}
\renewcommand{\thepage}{S\arabic{page}}
\maketitlesupplementary
\hypertarget{supplement-start}{}
\pdfbookmark[1]{Supplementary Material}{supplement}
\appendix
\setcounter{table}{0}
\setcounter{figure}{0}
\renewcommand{\thetable}{S\arabic{table}}
\renewcommand{\thefigure}{S\arabic{figure}}
\renewcommand{\theHtable}{supp.\arabic{table}}
\renewcommand{\theHfigure}{supp.\arabic{figure}}
\raggedbottom
\setlength{\textfloatsep}{7pt plus 1pt minus 1pt}
\setlength{\intextsep}{7pt plus 1pt minus 1pt}
\setlength{\floatsep}{8pt plus 1pt minus 1pt}
\captionsetup[table]{skip=4pt}
\renewcommand{\arraystretch}{1.07}
\noindent \R expands the dataset by reusing repairs across circuits and verifying images and graphs against the resulting layouts.

\begin{table}[!htb]
\caption*{\textbf{Reader's guide.} Select a section title to jump to its evidence.}
\centering\footnotesize
\setlength{\tabcolsep}{3pt}
\renewcommand{\arraystretch}{1.13}
\newcommand{\guidelink}[2]{\hyperref[#1]{\ref*{#1}.\enspace #2}}
\begin{tabular}{@{}>{\raggedright\arraybackslash}p{\columnwidth}@{}}
\toprule
\rowcolor{black!6}\textbf{How does the harness process a new design?} \\
\guidelink{app:method}{Method and implementation} \\
\quad\hyperref[app:environment-method]{Provisioning} \textperiodcentered{} \hyperref[app:acquisition-method]{RTL acquisition} \textperiodcentered{} \hyperref[app:repair-method]{Repair loop} \textperiodcentered{} \hyperref[app:dataset]{Datasets} \\
\guidelink{app:installation}{Toolchain provisioning} \textperiodcentered{} \guidelink{app:exp2}{RTL acquisition} \\
\rowcolor{black!6}\textbf{How well does repair knowledge transfer?} \\
\guidelink{app:repair}{Physical execution and repair} \\
\quad\hyperref[app:repair-protocol]{Cohort and signoff} \textperiodcentered{} \hyperref[app:repair-results]{Repair effectiveness and resource use} \\
\quad\hyperref[app:repair-reuse]{Knowledge reuse} \\
\rowcolor{black!6}\textbf{What do the datasets contain and what can they predict?} \\
\guidelink{app:conversion}{Conversion checks} \textperiodcentered{} \hyperref[sec:exp4-prediction]{Prediction in Sec.~\ref*{sec:exp4-prediction}} \\
\ifshowrtlcatalog
\guidelink{app:collection}{Dataset scale and manifests} \textperiodcentered{} \guidelink{app:full-rtl-design-catalog}{RTL design catalog}%
\else
\guidelink{app:collection}{Dataset scale and platform coverage}%
\fi \\
\guidelink{app:multimodal}{Prediction across inputs, technologies, and repositories} \\
\quad\guidelink{sec:paired-inputs}{Inputs} \textperiodcentered{} \guidelink{sec:training-scale}{Training size} \textperiodcentered{} \guidelink{sec:xtech}{Transfer} \textperiodcentered{} \guidelink{sec:diversity}{Repositories} \\
\bottomrule
\end{tabular}
\end{table}

\begin{table}[!htb]
\caption*{\textbf{Evaluation cohorts.} Splits give training/validation/test counts. Each instance pairs one source design with one technology.}
\centering\footnotesize
\setlength{\tabcolsep}{1.3pt}
\begin{tabular*}{\columnwidth}{@{\extracolsep{\fill}}llrlr@{}}
\toprule
Study & Platforms & Designs & Scope or split & Sec. \\
\midrule
Layout catalog & All four & 1{,}795 & 6{,}010 layouts & \ref{app:collection}\ifshowrtlcatalog, \ref{app:full-rtl-design-catalog}\fi \\
Image/graph data & All four & 1{,}795 & 11 label types & \ref{app:collection} \\
Repair & All four & 1{,}249 & 1{,}198 eligible cases & \ref{app:repair} \\
Conversion & All four & 120 & Signed-off layouts & \ref{app:conversion} \\
\midrule
Congestion prediction & Nangate45 & 500 & 350/75/75 & \ref{sec:exp4-prediction}, \ref{sec:paired-inputs} \\
Graph prediction & Nangate45 & 500 & 350/65/85 & \ref{sec:exp4-gnn} \\
Training set size & Nangate45 & 552 & 368/89/95 & \ref{sec:training-scale}, \ref{sec:xtech} \\
Repository sampling & Nangate45 & 1{,}160 & 980/60/120 & \ref{sec:diversity} \\
\bottomrule
\end{tabular*}
\tabnote{Of the 1{,}795 cataloged designs, 784 have layouts on all four platforms. The four platforms are Nangate45, SKY130HD, GF180, and ASAP7. CFIRSTNET uses 364 of the 368 training designs in \ref{sec:training-scale}.
In \ref{sec:xtech}, the Nangate45 model transfers to SKY130HD and GF180.}
\end{table}

\section{Method and implementation}
\label{app:method}
This section expands the workflow in Sec.~\ref{sec:system}. It follows one design through
the four modules, from installed tools to released tensors, and ends with the records that connect them.

\subsection{Environment provisioning}
\label{app:environment-method}
The installer pins the OpenROAD flow scripts to the commit tested with the core tools. It also checks each
process kit's checksum and verification resources, including the Nangate45 antenna rules. All four modules
read the recorded tool versions and paths.
Appendix~\ref{app:installation} tests this on clean hosts.

\subsection{RTL acquisition}
\label{app:acquisition-method}
\textbf{Finding distinct sources.} At a fixed design count, drawing from more repositories broadens source
coverage. \Cref{sec:diversity} measures how that choice affects congestion and IR-drop prediction. The reported search issues GitHub
queries spanning processors, controllers, accelerators, cryptography, signal processing, and serial
peripherals; truncated queries are split by date. Submodules, dependency manifests, and README links lead to
further repositories. HDL filenames and build manifests set the fetch order. Each batch reserves 15\% of its
slots for repositories just below the selection threshold.

\textbf{Recovering reproducible designs.} A design is useful only if others can rebuild it. For each candidate
top module, the builder resolves transitive module instances, headers, and project packages from a pinned
source revision. Testbench constructs and modules without ports lower a candidate's priority. Synthesis
receives a size-dependent budget of 30 seconds to 30 minutes. Released sources keep the bytes of the pinned
revision.

\textbf{Identifying design families.} Open-source hardware is heavily forked and vendored, so repository
names undercount duplication. The builder groups candidates by four signatures: the repository paired with
the normalized top name, the source-closure digest before and after stripping comments and whitespace, and
the hierarchical generic-netlist digest. A candidate that matches two different families is excluded.
Matches to public RTL benchmark fingerprints are marked for split construction. At import, source digests,
revision, and license are checked against the released manifest.

\subsection{Physical repair loop}
\label{app:repair-method}
\begin{figure}[!htbp]
\centering
\resizebox{\columnwidth}{!}{\begingroup
\definecolor{rkFill}{HTML}{FFE6CC}\definecolor{rkLine}{HTML}{BE8752}
\definecolor{llFill}{HTML}{DAE8FC}\definecolor{llLine}{HTML}{5D83AD}
\definecolor{inkC}{HTML}{263447}\definecolor{kbFill}{HTML}{F4F1EA}
\begin{tikzpicture}[x=1mm,y=1mm, >={Stealth[length=2.8pt]}, line width=.5pt,
  box/.style={draw, rounded corners=1.6pt, align=center, text width=17.4mm, minimum height=8.2mm,
              inner sep=.6pt, text=inkC, font=\fontsize{6.4}{7.3}\selectfont},
  app/.style={box, draw=rkLine, fill=rkFill},
  lrn/.style={box, draw=llLine, fill=llFill},
  ar/.style={->, draw=inkC!80},
  lbl/.style={font=\fontsize{5.8}{6.6}\selectfont\itshape, text=inkC!85, inner sep=1pt}]
\node[app] (s) at (0,0)  {\textbf{Symptom}\\DRC rule, LVS class};
\node[app] (k) at (21,0) {\textbf{Select}\\best evidence first};
\node[app] (e) at (42,0) {\textbf{Execute}\\resume, roll back};
\node[app] (c) at (63,0) {\textbf{Recheck}\\DRC + LVS};
\node[draw=inkC!55, fill=kbFill, rounded corners=1.6pt, minimum height=5.2mm, text width=56mm,
      align=center, font=\fontsize{6.4}{7.3}\selectfont, text=inkC] (kb) at (21,-12.5)
      {\textbf{RKB}: recipes keyed by symptom + kit};
\node[lrn] (l) at (63,-25) {\textbf{LLM repair}\\new fix found};
\node[lrn] (x) at (42,-25) {\textbf{Extract}\\$\le$4 portable edits};
\node[lrn] (g) at (21,-25) {\textbf{Generality gate}\\no design specifics};
\node[lrn] (v) at (0,-25)  {\textbf{Validate}\\2 independent designs};
\draw[ar] (s) -- (k); \draw[ar] (k) -- (e); \draw[ar] (e) -- (c);
\draw[ar] (l) -- (x); \draw[ar] (x) -- (g); \draw[ar] (g) -- (v);
\draw[ar] (kb.north -| k) -- node[right, lbl]{match} (k.south);
\draw[ar] (v.north) -- node[right, lbl]{admit} (kb.south -| v);
\draw[ar] ([xshift=3mm]c.south) -- node[right, lbl, align=left]{still\\fails} ([xshift=3mm]l.north);
\draw[ar, dashed] ([xshift=-4mm]c.south) |- node[lbl, above, pos=.78]{outcome} (kb.east);
\draw[ar] (c.north) -- ++(0,3) node[above, lbl]{clean: accept layout};
\end{tikzpicture}
\endgroup}
\caption{\textbf{Applying and learning repair recipes.} \emph{Apply} (orange): \R selects a recipe matching
the symptom, applies its edits, resumes the flow, and rechecks the resulting layout. \emph{Learn} (blue):
\R extracts a candidate recipe from a successful LLM repair. The candidate enters the RKB for reuse
once it passes the generality check and achieves signoff on two independent designs.
Every recipe outcome updates its support.}
\label{fig:repair-loop}
\end{figure}
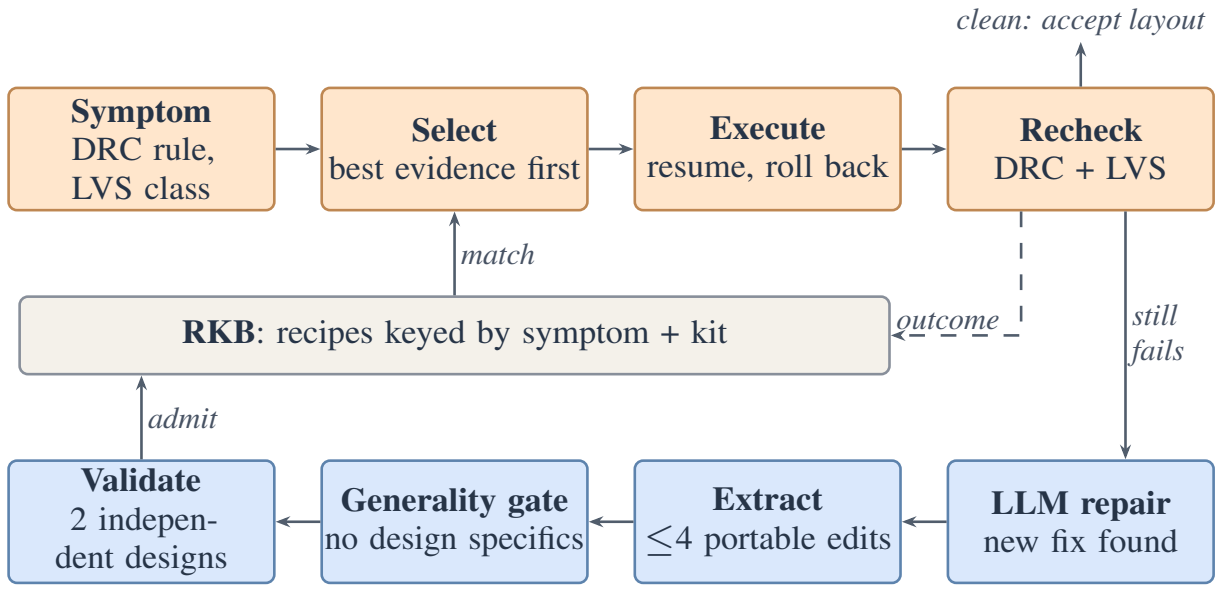

\Cref{fig:repair-loop} shows the two halves of the loop. The upper lane applies recipes from the Repair Knowledge Base (RKB) to a failing
layout. The lower lane shows how a new LLM repair enters the RKB. The rules below decide when each arrow
fires.

\begin{figure*}[!t]
\centering
\includegraphics[width=.88\textwidth,trim=7bp 44bp 15bp 7bp,clip]{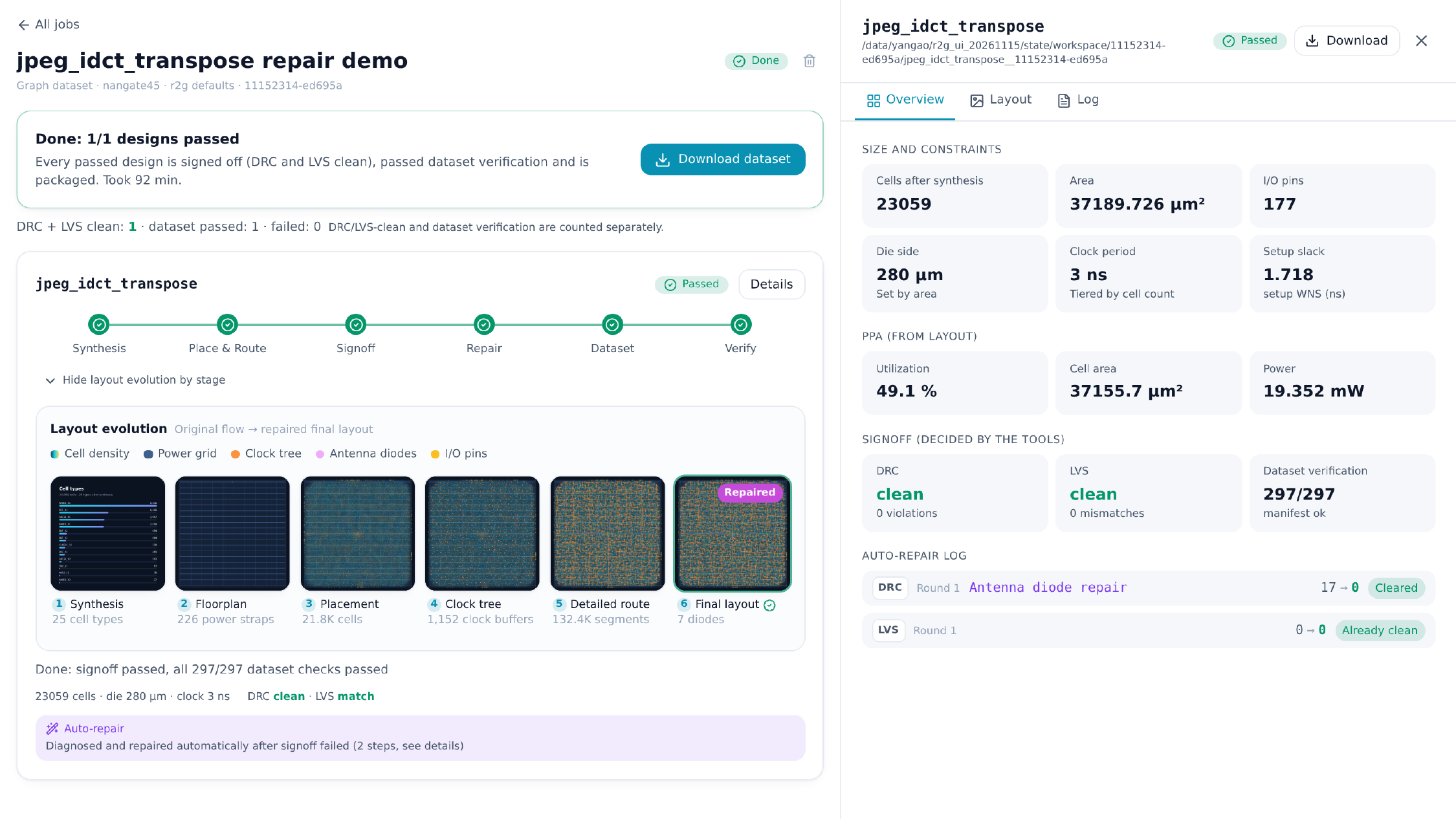}
\caption{\textbf{Inspecting a design in the \R interface.} The job view (left) shows progress, layout snapshots by stage, and the dataset download. The design view (right) gives implementation metrics, signoff results, and the repair log for the selected design.}
\label{fig:ui}
\end{figure*}

\textbf{Recipe selection.} A DRC symptom carries the rule identifier from the applicable process deck. An LVS
symptom records the mismatch class and the report evidence that distinguishes candidate repairs, such as
whether the layout and schematic have equal counts of unmatched nets. Selection then checks the available
artifacts, the permitted edits, and the recipe's validation status. A recipe that has failed twice on the
same design and symptom without ever clearing it is excluded from further attempts on that pair.

\Needspace{3\baselineskip}
\textbf{Combining repairs.} Each eligible strategy runs at most once per run. An edit that reduces violations
becomes the starting point for the next recipe, so partial progress accumulates. A byte-identical layout
counts as no change, and a regression triggers rollback. The experiments allow five iterations per check and
stop early after the third iteration if two consecutive attempts give no improvement. DRC precedes LVS, and
any layout change made during LVS repair triggers a fresh DRC check on the new layout.
\Cref{fig:ui} shows where users can inspect these checks and retrieve the dataset for the accepted layout.

\textbf{Platform-specific checks.} On GF180, if the fast DRC pass returns no verdict, \R runs the
official rule tables. Rule identifiers and violation locations allow comparison across both paths.
On ASAP7, Calibre runs the official DRC rules in two groups. A violation in the first group
suffices to reject the layout. A pass requires both groups to finish cleanly.
On SKY130HD and GF180, the same Magic extraction script omits parasitic capacitance and
resistance when generating the layout netlist for Netgen.

\textbf{Evidence for reuse.} For built-in strategies, paired trials compare repair with no repair,
twice per arm by default. Promotion requires at least two wins and more wins than losses.
A majority of losses or two consecutive regressions after promotion return a strategy to shadow status.
For LLM repairs, \R compares script contents, strips read-only probes and variable aliases, and keeps
up to four edits that preserve the RTL, timing constraints, and source files. It rejects design-specific
names, paths, and die areas, unknown flow variables, and edits that disable checks or repairs.
Under the criteria in \cref{sec:skill-signoff}, \R tracks each trial representative separately.
It withdraws a representative when reuse failures exceed successes by two or more.
For validated recipes, failures must outnumber successful reuses plus the original supporting groups
to trigger withdrawal. Clearing one symptom and exposing another counts as progress.
A timed-out, stalled, or skipped check triggers no learned recipe.

\subsection{Dataset construction}
\label{app:dataset}
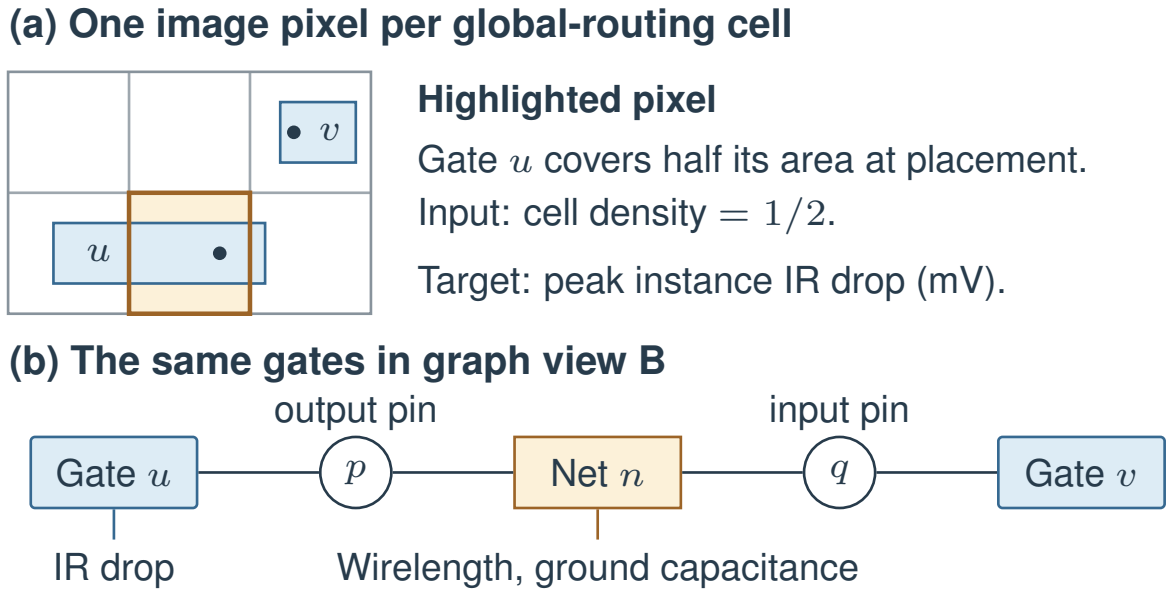
\begin{figure}[!tb]
\centering
\begingroup
\definecolor{reInk}{HTML}{273B4B}
\definecolor{reBlue}{HTML}{366991}
\definecolor{reBlueFill}{HTML}{DDECF5}
\definecolor{reGold}{HTML}{9C6427}
\definecolor{reGoldFill}{HTML}{FCF1D9}
\begin{tikzpicture}[x=1mm,y=1mm,draw=reInk,text=reInk,line width=.5pt,
  font=\sffamily\fontsize{7}{8}\selectfont,inner sep=0pt,
  heading/.style={anchor=west,font=\sffamily\bfseries\fontsize{7.4}{8.4}\selectfont},
  note/.style={anchor=west},
  gate/.style={draw=reBlue,fill=reBlueFill,rounded corners=.8pt,minimum width=11mm,minimum height=4.7mm},
  pin/.style={draw=reInk,fill=white,circle,minimum size=4.7mm},
  net/.style={draw=reGold,fill=reGoldFill,minimum width=11mm,minimum height=4.7mm}]
\node[heading] at (0,40) {(a) One image pixel per global-routing cell};
\fill[reGoldFill] (8,21) rectangle (16,29);
\draw[draw=reInk!45] (8,21)--(8,37) (16,21)--(16,37) (0,29)--(24,29);
\draw[draw=reInk!55] (0,21) rectangle (24,37);
\draw[draw=reBlue,fill=reBlueFill] (3,23) rectangle (17,27);
\draw[draw=reBlue,fill=reBlueFill] (18,31) rectangle (23,35);
\draw[draw=reGold,line width=.85pt] (8,21) rectangle (16,29);
\node at (6,25) {$u$};
\node at (21.3,33) {$v$};
\fill[reInk] (14,25) circle[radius=.45mm];
\fill[reInk] (18.9,33) circle[radius=.45mm];
\node[note,font=\sffamily\bfseries\fontsize{7}{8}\selectfont] at (27,35) {Highlighted pixel};
\node[note] at (27,31) {Gate $u$ covers half its area at placement.};
\node[note] at (27,27.5) {Input: cell density $= 1/2$.};
\node[note] at (27,23) {Target: peak instance IR drop (mV).};
\node[heading] at (0,17.7) {(b) The same gates in graph view B};
\node[gate] (ru) at (7,10.5) {Gate $u$};
\node[pin] (rp) at (23,10.5) {$p$};
\node[net] (rn) at (39,10.5) {Net $n$};
\node[pin] (rq) at (55,10.5) {$q$};
\node[gate] (rv) at (71,10.5) {Gate $v$};
\draw (ru.east)--(rp.west) (rp.east)--(rn.west)
      (rn.east)--(rq.west) (rq.east)--(rv.west);
\node at (23,14.5) {output pin};
\node at (55,14.5) {input pin};
\draw[draw=reBlue] (ru.south)--++(0,-2);
\node at (7,4) {IR drop};
\draw[draw=reGold] (rn.south)--++(0,-2);
\node at (39,4) {Wirelength, ground capacitance};
\end{tikzpicture}
\endgroup
\caption{\textbf{Two representations of the same circuit.} (a) Gate $u$ covers half the highlighted pixel at placement. (b) Its output pin $p$ connects through net $n$ to input pin $q$ of gate $v$. Graph labels attach to the gate, net, or relation being measured.}
\label{fig:repr-example}
\end{figure}

\textbf{What one pixel measures.} One pixel covers one global-routing cell $g$ on the die
(\cref{fig:repr-example}(a)). Floorplanning, placement, CTS, and routing use the same grid, so a pixel
refers to the same physical area at every stage. The geometric features come from the selected stage.
Cell density and macro coverage divide the area of the respective footprints inside $g$ by its area $A_g$.
For each signal net with at least two located pins, pin density counts the instance and I/O pins in $g$,
using the placed orientation for instance pins. RUDY~\cite{spindler2007rudy} adds
$(w+h)/(wh)\cdot |B\cap g|/A_g$ to the pixel, where $B$ is the pin bounding box and its width $w$ and
height $h$ are each bounded below by one grid cell. Pin RUDY adds $(w+h)/(wh)$ at each pin instead.
For the power-density channel in Sec.~\ref{sec:exp4-prediction}, we match placed instances to the power report by name and aggregate their reported power on the routing grid.

\textbf{What that pixel predicts.} For direction $d\in\{h,v\}$, demand $D_d(g)$ is the final routed wire
length inside $g$. Capacity is $C_d(g)=\sum_{\ell\in\mathcal{L}_d} A_g/p_\ell$, where $p_\ell$ is the
track pitch of layer $\ell$ in direction $d$. The raw congestion label is the larger of the two ratios
$D_d(g)/C_d(g)$. The released image applies Gaussian smoothing ($\sigma=1$ grid cell, radius four).
The second label is the largest static voltage drop among instances in $g$, in mV. Both labels come from
the same routed layout; pre-route inputs contain no routed wires. The builder records stage, units, and
source digests and runs 19 internal checks, including independent re-rasterization of coverage, pin counts,
the RUDY integral, and axis order. Appendix~\ref{app:conversion} tests the finished converters independently.

\begin{figure*}[!t]
\centering
\includegraphics[width=\textwidth]{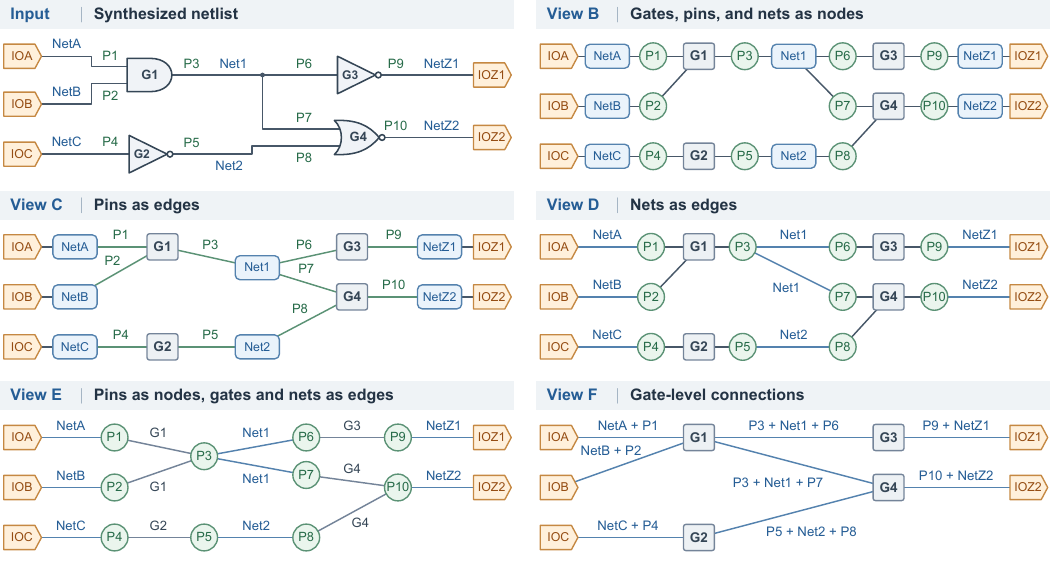}
\caption{\textbf{Five graph views of the same synthesized netlist.} Output pin P3 of gate G1 drives pin P6 of G3 and pin P7 of G4 through Net1. Views B and C represent Net1 as a shared node. Views D and E connect P3 to its two sinks with separate edges. View F connects G1 directly to G3 and G4. All five views retain the I/O ports. View definitions follow the R2G benchmark~\citep{r2gbenchmark}.}
\label{fig:graph-views}
\end{figure*}

\textbf{Graph identities and stage cutoffs.} \Cref{tab:cutoff} shows how the input grows from one stage to the next. The four graphs share
post-synthesis node identities and post-route targets, so a gate removed by later optimization keeps its
node, with its unavailable placement masked.

\begin{table}[!tb]
\caption{\textbf{Physical information available before each prediction stage.} Each row adds to the preceding rows. All four stages predict the same post-route targets.}
\label{tab:cutoff}
\centering\footnotesize
\setlength{\tabcolsep}{3pt}
\begin{tabular*}{\columnwidth}{@{\extracolsep{\fill}}lll@{}}
\toprule
Prediction stage & Input through & Newly available information \\
\midrule
Floorplanning & Synthesis & Netlist connectivity \\
Placement & Floorplan & $+$ Die, I/O pins, fixed macros \\
CTS & Placement & $+$ Cell placements \\
Routing & CTS & $+$ Clock tree \\
\bottomrule
\end{tabular*}
\end{table}

\textbf{What a graph label measures.} In view B, gates, pins, nets, and I/O pins are nodes
(\cref{fig:repr-example}(b)). In \cref{fig:graph-views}, view C represents pins as edges and view D represents nets as edges. View E connects pins through gates and nets. View F connects gates and I/O ports directly. Seven labels describe
individual circuit elements and their connections. Gate congestion averages smoothed routing utilization
over the grid cells that overlap the gate footprint. Gate IR drop is nominal minus local supply voltage.
For clock period $T$ and the gate's worst finite setup slack $s_i$, its path-delay target is
$\max(0,T-s_i)$ in ns. A net $n$ carries routed wirelength
$L_n=\sum_{s\in n}(|\Delta x_s|+|\Delta y_s|)$ in $\mu$m and the sum of its extracted capacitances
to ground. Coupling capacitance sums the distinct coupling entries for an unordered pair of nets (fF).
For two pins on one net, equivalent resistance sums segment resistances along their path in the extracted
resistor tree ($\Omega$). In views D--F wirelength follows the net onto its corresponding edges.
Masks mark unavailable measurements.

Four further targets describe signal groups or the whole design. Signal-group wirelength measures the routed
length associated with a signal group. Worst setup slack is $\min_e(t_{\rm required,e}-t_{\rm arrival,e})$
over valid setup endpoints $e$, in ns. Chip-wide congestion is the percentage of routing cells marked congested
in the routed reference. Total wirelength sums routed net lengths across the design. Section~\ref{sec:exp4-prediction} evaluates these targets alongside gate congestion (\cref{tab:gnn-main}).

\textbf{Admission and audit.} The 120-design conversion benchmark admits only designs with clean DRC and
matching LVS on the same final layout. The four-stage graph audit then checks seven groups: alignment, stage
cutoffs, identity, labels, masks, values, and topology.\par
\Needspace{4\baselineskip}
Its references come from a Yosys parse of the
netlist, OpenROAD coordinates at the permitted stage, and routed DEF, SPEF, and timing reports for the
targets. A sample must pass all seven groups.

\subsection{Implementation}
\label{app:implementation}
Every hand-off between modules carries a record naming the artifact it vouches for (\cref{tab:arch}). The
physical runner re-checks artifact digests when it resumes a run, and the dataset builder checks them again
before conversion, tying each dataset to the layout that passed signoff.

\begin{table}[!htb]
\caption{\textbf{Evidence passed between task modules.} Each record identifies the artifact checked at that
step.}
\label{tab:arch}
\centering\footnotesize
\setlength{\tabcolsep}{3pt}
\begin{tabular*}{\columnwidth}{@{\extracolsep{\fill}}l>{\raggedright\arraybackslash}p{.62\columnwidth}@{}}
\toprule
Module & Output and verification record \\
\midrule
Provisioning & Tool and kit paths, version pins, and checksums \\
RTL acquisition & Source manifest with revision, license, and file digests \\
Physical execution & Stage artifacts and signoff reports tied to the final layout \\
Dataset construction & Images and graphs with stage, source digests, and conversion checks \\
\bottomrule
\end{tabular*}
\end{table}

Contributors can merge repair records across runs. Each merge keeps the symptom, edit, outcome, and
validation evidence behind a recipe, so later users can inspect why a recipe is trusted before they reuse it.

\Needspace{8\baselineskip}
\section{Toolchain provisioning}
\label{app:installation}
\label{app:installation-conditions}
\label{app:installation-checks}
We installed the same revision (\texttt{6fb3c471}) in three fresh Ubuntu~22.04 containers with
empty caches and no administrator access. The site mounted Calibre~2025.1 and the official ASAP7 r1p7
DRC/LVS decks read-only and provided access to its license server. The bootstrap command requires x86-64 Linux,
Python~3.10 or later with \texttt{venv}, standard download and archive utilities, and about 25\,GB of free space.

Of the 17 checklist items in \cref{tab:exp1-details}, ten cover tools and packages and four cover
platform readiness. The remaining three verify the ASAP7 signoff environment (including Calibre startup,
license-server reachability, and rule-deck availability), the default pin-access configuration,
and the cell-LEF checksum.

\begin{table}[!htb]
  \caption{\textbf{Readiness and installation resources.} Resource entries are means over three installations, with ranges in parentheses where shown.}
  \label{tab:exp1-details}
  \centering\footnotesize
  \setlength{\tabcolsep}{3pt}
  \begin{tabular*}{\columnwidth}{@{\extracolsep{\fill}}llc@{}}
    \toprule
    Item & Version or check & Passed \\
    \midrule
    \rowcolor{black!6}\multicolumn{3}{@{}l}{\textbf{Tools and kits}} \\
    OpenROAD, OpenSTA & 26Q3-318-g6b9d7fb806 & 3/3 \\
    Yosys & 0.64 & 3/3 \\
    OpenROAD flow scripts & Makefile, 3 platform folders & 3/3 \\
    KLayout & 0.30.7 & 3/3 \\
    Magic, Netgen & 8.3.464, 1.5.272 & 3/3 \\
    Icarus Verilog, Verilator & 13.0 (devel), 5.023 & 3/3 \\
    SKY130A kit & \texttt{libs.tech}, \texttt{libs.ref} & 3/3 \\
    PyTorch, PyG, pandas & 2.14.1, 2.8.1, 2.3.3 & 3/3 \\
    \rowcolor{black!6}\multicolumn{3}{@{}l}{\textbf{Process-kit readiness}\tn{a}} \\
    \multicolumn{2}{@{}l}{Nangate45, SKY130HD, GF180, ASAP7} & 3/3 \\
    \rowcolor{black!6}\multicolumn{3}{@{}l}{\textbf{Resources per installation}} \\
    Model calls & \multicolumn{2}{r}{69 (60--80)} \\
    Shell commands & \multicolumn{2}{r}{79 (59--110)} \\
    Wall time & \multicolumn{2}{r}{0.55\,h (0.51--0.60\,h)} \\
    Downloaded, installed & \multicolumn{2}{r}{3.7\,GB, 22.3\,GB} \\
    \bottomrule
  \end{tabular*}
  \tabnote{\tn{a}Each readiness item covers DRC, LVS, antenna, RC extraction, and timing resources as applicable.}
\end{table}

\Cref{tab:exp1-env} lists the three tested environments and two additional compatibility targets.

\begin{table}[!htb]
\caption{\textbf{Deployment environments.} Tested hosts use the same pinned tools. The last two rows are compatibility targets.}
\label{tab:exp1-env}
\centering\footnotesize
\setlength{\tabcolsep}{2pt}
\begin{tabular*}{\columnwidth}{@{\extracolsep{\fill}}l c >{\raggedright\arraybackslash}p{.47\columnwidth}@{}}
\toprule
Environment & Host glibc & Deployment \\
\midrule
Ubuntu 22.04 & 2.35 & Clean installs with the core bundle, conda, and venv \\
Ubuntu 22.04.5 & 2.35 & Source build and conda on campaign and development servers \\
RHEL 8.10 & 2.28 & Campaign tools in a rootless Podman 4.9 container \\
\midrule
\begin{tabular}[t]{@{}l@{}}Ubuntu 24.04\\Debian 12 or later\end{tabular} & $\geq$2.36 & Meets the prebuilt core's glibc~2.35 minimum \\
Other x86-64 Linux & $<$2.35 & Core built from source with administrator privileges \\
\bottomrule
\end{tabular*}
\end{table}

\section{RTL acquisition}
\label{app:exp2}
\label{app:acquisition-usage}
\label{app:acquisition-cost}
\Cref{tab:acquisition-spec} gives the common acquisition task and resource budget for Sec.~\ref{sec:exp2}. Each
request asks for 200 SKY130HD designs in three size bands, with at most four designs per repository. After
submission is locked, an independent evaluator retrieves the sources again and verifies licensing,
compilation dependencies, synthesis, mapped size, functional inputs and outputs, and exact-netlist uniqueness.
All four submissions qualified all 200 designs, so the comparison reduces to \emph{which} designs each
harness found and \emph{what} it spent finding them.

\begin{table}[!htb]
\caption{\textbf{Acquisition task, budget, and API prices.} Both harnesses for a given model use the same rates.}
\label{tab:acquisition-spec}
\centering\footnotesize
\setlength{\tabcolsep}{3pt}
\begin{tabular*}{\columnwidth}{@{\extracolsep{\fill}}lrrr@{}}
\toprule
\rowcolor{black!6}\multicolumn{4}{@{}l}{\textbf{Request (SKY130HD, mapped cells)}} \\
Size band & 100--999 & 1k--9{,}999 & 10k--99{,}999 \\
Designs & 70 & 90 & 40 \\
\rowcolor{black!6}\multicolumn{4}{@{}l}{\textbf{Budget per run}} \\
\multicolumn{4}{@{}l}{4 cores, 48\,h, 200M tokens, 1{,}600 calls, 960 searches} \\
\rowcolor{black!6}\multicolumn{4}{@{}l}{\textbf{Price (USD per million tokens)}} \\
 & Uncached in & Cached in & Output \\
GPT, standard & 2.00 & 0.10 & 10.00 \\
DeepSeek, peak & 0.30 & 0.006 & 1.20 \\
\bottomrule
\end{tabular*}
\end{table}

\textbf{Usage accounting.} Each model--harness pair contributes one run. Token totals include repeated input
context and output reasoning tokens, and the cached rate applies to recorded cache hits. \Cref{tab:acquisition-spec}
lists the GPT standard-processing and DeepSeek peak rates used in this comparison. All acquisition times exclude
independent scoring; the 6.79\,h reported for \R with DeepSeek also excludes time spent reformatting the
submission.

\section{Physical execution and repair}
\label{app:repair}
The repair results in Sec.~\ref{sec:exp3} rely on reusing fixes across circuits that share a physical
failure. We identify the recurring failures, compare repair coverage across platforms, and measure
how many additional designs the expanded recipe library repairs.

\subsection{Evaluation cohort and verification}
\label{app:repair-protocol}
\textbf{Building the cohort.} \Cref{tab:scope} follows the same 1{,}249 RTL designs through a frozen baseline
on each of four platforms. Each case keeps its baseline clock period, utilization, die area, power grid, and
signoff rules. Of 4{,}996 cases, 3{,}570 pass baseline signoff, 228 lack a usable verdict, and 1{,}198 enter the workflow comparison.

\begin{table}[!tb]
  \caption{\textbf{Baseline outcomes and eligibility for repair across four platforms.} Passing cases satisfy
  both DRC and LVS. Cases without a usable baseline verdict, for example after a timeout or memory exhaustion,
  are excluded.}
  \label{tab:scope}
  \centering\footnotesize
  \setlength{\tabcolsep}{2pt}
  \begin{tabular*}{\columnwidth}{@{\extracolsep{\fill}}lrrrr@{}}
    \toprule
    Platform & Total & Baseline pass & Excluded & \textbf{Eligible failures} \\
    \midrule
    Nangate45 & 1{,}249 & 920 & 109 & \textbf{220} \\
    SKY130HD  & 1{,}249 & 1{,}157 & 36 & \textbf{56} \\
    GF180     & 1{,}249 & 830 & 19 & \textbf{400} \\
    ASAP7     & 1{,}249 & 663 & 64 & \textbf{522} \\
    \midrule
    Total     & 4{,}996 & 3{,}570 & 228 & \textbf{1{,}198} \\
    \bottomrule
  \end{tabular*}
\end{table}

\begin{figure}[!htbp]
\centering
\includegraphics[width=\columnwidth]{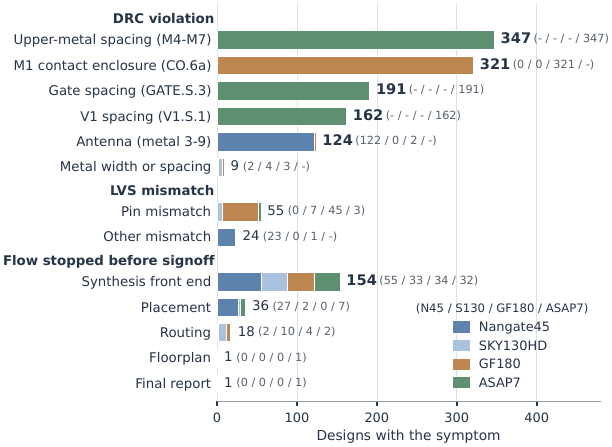}
\caption{\textbf{Baseline symptoms across four platforms.} Bars stack platforms; parentheses give the
Nangate45 / SKY130HD / GF180 / ASAP7 counts, with a dash where a category is not reported for that platform.
A design can violate several rules, so rows can overlap.}
\label{fig:repair-symptoms}
\end{figure}

\textbf{Failures concentrate on a few symptoms.} \Cref{tab:problems} groups baseline failures by check, and
\cref{fig:repair-symptoms} identifies the recurring symptoms. On each platform, a few symptoms account for much of the failure
load. On GF180, 321 cases violate the same M1 contact-enclosure rule (CO.6a). On Nangate45, 122 have antenna
violations. On~ASAP7,~478~of~the~522 failing cases have DRC violations. Upper-metal~spacing violations
affect 347 of these layouts, gate spacing violations affect 191, and V1 spacing violations affect 162.
A layout can violate several of these spacing rules.
SKY130HD has the fewest failures, and synthesis front-end errors are its
largest group (33 of 56). A recipe that fixes one instance of a shared symptom is therefore a candidate fix for
many other designs. Rule assignments come from each design's KLayout report, or its Calibre report on ASAP7;
front-end failures occurred during RTL elaboration.

\begin{table}[!tb]
\caption{\textbf{Recorded baseline failures by check.} A case can fail both DRC and LVS, so the first three rows
can sum to more than the cases in scope.}
\label{tab:problems}
\centering\footnotesize
\setlength{\tabcolsep}{2pt}
\begin{tabular*}{\columnwidth}{@{\extracolsep{\fill}}lrrrr@{}}
\toprule
Baseline problem & Nangate45 & SKY130HD & GF180 & ASAP7 \\
\midrule
Flow failed pre-signoff & 84 & 45 & 38 & 43 \\
DRC violations & 124 & 4 & 323 & 478 \\
LVS mismatch & 23 & 7 & 46 & 3 \\
DRC and LVS both & 11 & 0 & 7 & 2 \\
\midrule
In scope & 220 & 56 & 400 & 522 \\
\bottomrule
\end{tabular*}
\end{table}

\Needspace{4\baselineskip}
\textbf{Repair workflows.} Both arms start from the original failed project and use the same model, model
client, EDA scripts, and 24-hour limit. The LLM-only agent reads logs and design files, edits the project,
runs implementation, and inspects signoff, with budgets of 100 model calls, ten flow runs, and 16 signoff runs.
The complete \R workflow first applies eligible recipes and then invokes autonomous LLM repair on unresolved
cases. Measurements for the \emph{RKB stage} cover the initial recipe execution in these same runs and include
model calls for coordination.

\textbf{What counts as a repair.} A repair requires clean DRC and matching LVS on the same final layout. On ASAP7, Calibre checks both against the official ASAP7 rule decks. Every
RTL edit also requires a formal equivalence proof against the original. Arms may adjust physical
implementation parameters but must preserve the clock period, timing constraints, process kit, platform
files, and signoff rules. In other words, a repair may change \emph{how} the circuit is built, never
\emph{what} is built or \emph{how it is judged}. GF180 checks use the foundry rule tables for front-end,
back-end, connectivity, and antenna rules, excluding metal density. All Nangate45 arms use the same LVS deck
supplied by \R.

\textbf{Resource accounting.} Each case has a 64\,GB memory limit. Exceeding it ends the attempt; its resources
are charged and the case counts as unresolved. Cases that exceed the limit in every attempted arm are
classified as memory-bound and receive no further retries. An infrastructure interruption without a verdict
(host stall, full disk, or checker crash) is logged with its cause and rerun. We record model calls, cached
and uncached input tokens, output tokens, flow runs, and wall time. If the provider omits all or part of the
token-usage record for a call, we repeat that API call. We calculate costs at public list prices and
convert DeepSeek charges at 7.10\,CNY/USD.

\subsection{Coverage and resource use by technology}
\label{app:repair-results}
\Cref{tab:exp3} compares repair outcomes on all 1{,}198 eligible design--technology cases across four platforms.
ASAP7 contributes the largest gain over LLM-only repair for both models, with 245 additional accepted layouts for DeepSeek and 61 for GPT.
Among successful ASAP7 recipe repairs, 151 finished with an upper-metal routing change and 129 with a change to via obstructions.

\begin{table}[!tb]
\caption{\textbf{Repair coverage by technology.} Repair rows give accepted layouts as a count and a percentage of the eligible baseline failures in that column.
Full combines the RKB stage with LLM fallback.}
\label{tab:exp3}
\renewcommand{\arraystretch}{1.0}
\centering\footnotesize
\setlength{\tabcolsep}{0pt}
\begin{tabular*}{\columnwidth}{@{\extracolsep{\fill}}lccccc@{}}
\toprule
& Nangate45 & SKY130HD & GF180 & ASAP7 & Total \\
\midrule
\begin{tabular}[c]{@{}l@{}}Eligible\\failures\end{tabular} & 220 & 56 & 400 & 522 & 1{,}198 \\
RKB stage & 181 (82.3) & 44 (78.6) & 344 (86.0) & 362 (69.3) & 931 (77.7) \\
\addlinespace[2pt]
\multicolumn{6}{@{}l}{\textbf{DeepSeek}} \\
Full & 191 (86.8) & 48 (85.7) & 362 (90.5) & 381 (73.0) & \textbf{982 (82.0)} \\
LLM only & 162 (73.6) & 34 (60.7) & 241 (60.2) & 136 (26.1) & 573 (47.8) \\
\addlinespace[2pt]
\multicolumn{6}{@{}l}{\textbf{GPT}} \\
Full & 204 (92.7) & 49 (87.5) & 372 (93.0) & 438 (83.9) & \textbf{1{,}063 (88.7)} \\
LLM only & 192 (87.3) & 40 (71.4) & 324 (81.0) & 377 (72.2) & 933 (77.9) \\
\bottomrule
\end{tabular*}
\end{table}

Across all four platforms, stored recipes repair 931 cases (77.7\%) before model fallback.
DeepSeek then repairs another 51 cases and GPT another 132.
\Cref{tab:exp3cost} shows that mean token use falls from 5.36M to 1.26M with DeepSeek and from 1.07M to
343k with GPT. Mean repair flows per case fall from 5.39 to 3.30 and from 3.83 to 2.78, respectively.

\begin{table}[!tb]
\caption{\textbf{Resources per repair case across four platforms.} Fixed counts accepted layouts.
Resource means cover 1{,}198 cases. USD/fix divides total cost by the number repaired.
The RKB stage applies stored recipes. Full includes subsequent LLM repair.}
\label{tab:exp3cost}
\renewcommand{\arraystretch}{1.0}
% ASAP7 workflow component, 522 cases. Column order: DeepSeek LLM-only/Full, GPT LLM-only/Full.
% Tokens (M) 3205.0/1016.2/939.1/352.9; flows/design 5.56/3.08/3.95/2.19;
% total USD 103.47/35.93/211.15/91.53.
\centering\footnotesize
\setlength{\tabcolsep}{1.4pt}
\begin{tabular*}{\columnwidth}{@{\extracolsep{\fill}}lcccccc@{}}
\toprule
 & \multicolumn{3}{c}{DeepSeek} & \multicolumn{3}{c}{GPT} \\
\cmidrule(lr){2-4}\cmidrule(l){5-7}
 & LLM only & RKB stage & Full & LLM only & RKB stage & Full \\
\midrule
Fixed & 573 & 931 & \textbf{982} & 933 & 931 & \textbf{1{,}063} \\
Calls & 82.0 & \textbf{6.9} & 24.4 & 36.0 & \textbf{5.2} & 13.9 \\
Tokens (k) & 5{,}355.5 & \textbf{38.2} & 1{,}255.4 & 1{,}069.9 & \textbf{39.7} & 343.2 \\
Flow runs & 5.39 & \textbf{2.10} & 3.30 & 3.83 & \textbf{2.10} & 2.78 \\
Time (h) & 2.33 & \textbf{1.48} & 2.37 & 1.76 & \textbf{1.48} & 2.11 \\
USD/case & 0.1781 & \textbf{0.0033} & 0.0449 & 0.2285 & \textbf{0.0205} & 0.0878 \\
USD/fix & 0.3724 & \textbf{0.0043} & 0.0548 & 0.2934 & \textbf{0.0264} & 0.0990 \\
\bottomrule
\end{tabular*}
\end{table}

The workflow totals in \cref{tab:exp3cost} include orchestration and model fallback. Each executed recipe step counts as one flow, including steps recorded in archived runs.

\Needspace{6\baselineskip}
\Cref{tab:repair-group-resources} gives the total repairs and estimated API spending behind the paired harness comparison in \cref{fig:exp3-native}. Spending includes unsuccessful attempts. We divide estimated spending by 200 for cost per case and by the number of successful repairs for cost per repair.

\begin{table}[!htbp]
\centering\footnotesize
\caption{\textbf{Paired harness comparison on 200 cases.} Each platform contributes 50 cases. We estimate API spending from reported group costs and compute both unit costs before rounding the total to the nearest dollar.}
\label{tab:repair-group-resources}
\renewcommand{\arraystretch}{1.0}
\setlength{\tabcolsep}{2pt}
\begin{tabular*}{\columnwidth}{@{\extracolsep{\fill}}lcccc@{}}
\toprule
 & \multicolumn{2}{c}{DeepSeek} & \multicolumn{2}{c}{GPT} \\
\cmidrule(lr){2-3}\cmidrule(l){4-5}
 & DSH & \R & Codex & \R \\
\midrule
Cases repaired & 122 & 154 & 158 & 180 \\
Total cost (USD) & 20 & 12 & 71 & 22 \\
Cost/case (USD) & 0.0991 & 0.0621 & 0.3573 & 0.1106 \\
Cost/repair (USD) & 0.16 & 0.08 & 0.45 & 0.12 \\
\bottomrule
\end{tabular*}
\end{table}

\subsection{RKB expansion and paired reuse}
\label{app:repair-reuse}
The original RKB repairs 931 of 1{,}198 cases before LLM fallback (Sec.~\ref{sec:exp3-modes}).
Each new recipe must pass the checks in Appendix~\ref{app:repair-method} and succeed on two designs
from independent split units. After one round of learning, recipes from successful DeepSeek repairs
raise this count by 15 to 946, and those from GPT by 33 to 964. These gains include nine~and~three
cases, respectively, that the original full workflows left unresolved.

The paired resource comparison covers the 16 DeepSeek and 40 GPT cases that execute an added recipe. Both
versions start from the same failed project. Acceptance requires a fresh flow and signoff verdict, or a
byte-identical match to a project already verified clean by DRC and LVS. Cases that select no new recipe keep
their original execution records. Reuse totals include coordination, recipe execution, subsequent LLM repair,
and unsuccessful attempts, including six-hour DRC timeouts; they exclude offline recipe generation and
validation. Recipe execution itself is deterministic, so all model usage comes from coordination and
autonomous repair.

\begin{table}[!htb]
\caption{\textbf{Paired resource totals for RKB reuse.} Reductions are relative to the original RKB on the same cases. Totals exclude offline recipe generation and validation.}
\label{tab:rkb-reuse-resources}
\centering\footnotesize
\setlength{\tabcolsep}{2pt}
\begin{tabular*}{\columnwidth}{@{\extracolsep{\fill}}lrrr@{}}
\toprule
Resource & Original & Expanded & Reduction \\
\midrule
\multicolumn{4}{@{}l}{\textbf{DeepSeek (16 cases)}} \\
API cost (USD) & 2.87 & 0.18 & 93.7\% \\
EDA flow runs & 110 & 60 & 45.5\% \\
Model calls & 1{,}549 & 220 & 85.8\% \\
\midrule
\multicolumn{4}{@{}l}{\textbf{GPT (40 cases)}} \\
API cost (USD) & 4.18 & 1.70 & 59.3\% \\
EDA flow runs & 218 & 160 & 26.6\% \\
Model calls & 1{,}158 & 413 & 64.3\% \\
\bottomrule
\end{tabular*}
\end{table}

\section{Independent dataset conversion checks}
\label{app:conversion}
A converter can emit a tensor of the right shape and still assign a label to the wrong gate. This section
describes the checks that tell the two apart.

\subsection{Test designs and converter development}
\label{app:conversion-cohort}
The 120 test designs span four platforms, multiple repositories, and three size ranges. During development, GPT and DeepSeek have access to format documentation, a checker, and platform-specific examples, with up to 200 model calls per run. We freeze each converter before testing. Each design is evaluated with three independently developed converters per model (\cref{tab:conv-development}).

\begin{table}[!htbp]
\caption{\textbf{Converter development and verification by repeat.}
Each design uses one converter per model in each repeat. Ranges span platform configurations within a repeat. Med.\ is the median percentage of graph checks passed across designs evaluated by a converter.}
\label{tab:conv-development}
\renewcommand{\arraystretch}{1.04}
\centering\footnotesize
\setlength{\tabcolsep}{1.3pt}
\begin{tabular*}{\columnwidth}{@{\extracolsep{\fill}}cccc@{\hspace{8pt}}ccc@{}}
\toprule
& \multicolumn{3}{c}{GPT} & \multicolumn{3}{c}{DeepSeek} \\
\cmidrule(lr){2-4}\cmidrule(l){5-7}
Repeat & Calls & USD & Med.\ (\%) & Calls & USD & Med.\ (\%) \\
\midrule
1 & 60--91 & 1.44--1.89 & 91--93.6 & 200 & 0.37--0.46 & 0--80 \\
2 & 60--71 & 1.36--1.54 & 87--92.9 & 200 & 0.34--0.43 & 62--64.4 \\
3 & 45--91 & 0.99--1.97 & 75--91.8 & 200 & 0.32--0.41 & 59.9--62 \\
\bottomrule
\end{tabular*}
\end{table}

\subsection{Checks and acceptance}
\label{app:conversion-checks}
For the checks in \cref{tab:conv-checks}, the independent checker reconstructs reference images and graphs from raw DEF, LEF, Liberty, SPEF, and timing reports. Appendix~\ref{app:dataset} describes the builder's internal checks.

\begin{table}[!tb]
\caption{\textbf{Independent conversion checks per design.} A product passes when it satisfies every applicable check for that design.}
\label{tab:conv-checks}
\centering\footnotesize
\setlength{\tabcolsep}{2pt}
\begin{tabular*}{\columnwidth}{@{\extracolsep{\fill}}l>{\raggedright\arraybackslash}p{.705\columnwidth}@{}}
\toprule
Product & What the checker verifies \\
\midrule
Images (8 checks) & Spatial channels against source geometry and labels against routed measurements \\
Graphs B--F (900) & Nodes, edges, endpoints, relation types, multiplicities, and feature and label assignments \\
Both & Values, normalization, and missing-value positions under fixed tolerances \\
\bottomrule
\end{tabular*}
\end{table}

In a separate negative control, increasing the raw coupling-capacitance values by 1\% triggered the corresponding check.
One GPT converter passes a median of 93.6\% of graph checks per design, yet no graph in that run passes every check (\cref{tab:conv-development}).
\par
\Needspace{3\baselineskip}
Even a correctly shaped tensor can report incorrect congestion values or connect the wrong nets with a coupling edge.
\R passes all image and graph checks on all 120 designs.

\ifshowrtlcatalog
\section{Dataset scale and design manifests}
\else
\section{Dataset scale and platform coverage}
\fi
\label{app:collection}
One source design can yield several physical implementations, one per technology on which it passes signoff.
\Cref{tab:collection-size} counts 6{,}010 implementations of 1{,}795 RTL designs. Of these designs, 784 have implementations on four platforms, 892 on three, 79 on two, and 40 on one. The 784 shared designs support cross-process comparisons with RTL held fixed\ifshowrtlcatalog\ (\cref{tab:all-rtl-designs})\fi. A design can pass signoff on one platform and violate a design rule or fail LVS on another. Each cataloged implementation has image and graph data spanning floorplanning, placement, clock-tree synthesis, and routing.

Across all four platforms, mapped sizes range from 100 to 305{,}264 cells. The 116 instances with at
least 100{,}000 cells extend beyond the 100--99{,}999-cell selection range of the acquisition and repair experiments.

\begin{table}[!htb]
\caption{\textbf{Design coverage and implementation size.} (a) \ifshowrtlcatalog Designs listed for each platform in \cref{tab:all-rtl-designs}\else Number of designs implemented on each platform\fi. (b) Standard-cell counts after synthesis maps each design to that platform's library.}
\label{tab:collection-size}
\renewcommand{\arraystretch}{1.02}
\centering\footnotesize
\setlength{\tabcolsep}{2pt}
\begin{tabular*}{\columnwidth}{@{\extracolsep{\fill}}lrrrr@{}}
\toprule
\rowcolor{black!6}\multicolumn{5}{@{}l}{\textbf{(a) Catalog coverage by platform}}\\
 & Nangate45 & SKY130HD & GF180 & ASAP7 \\
\midrule
Designs & 1{,}757 & 1{,}692 & 1{,}751 & 810 \\
\midrule
\rowcolor{black!6}\multicolumn{5}{@{}l}{\textbf{(b) Post-synthesis size by platform}}\\
Minimum cells & 101 & 100 & 101 & 100 \\
Median cells & 1{,}411 & 1{,}110 & 1{,}154 & 1{,}007 \\
Maximum cells & 305{,}264 & 111{,}248 & 188{,}536 & 44{,}950 \\
\rowcolor{black!6}\multicolumn{5}{@{}l}{\textbf{Instances by mapped-cell count}}\\
100--999 & 756 & 819 & 818 & 400 \\
1{,}000--4{,}999 & 464 & 441 & 454 & 219 \\
5{,}000--19{,}999 & 308 & 297 & 293 & 144 \\
20{,}000--99{,}999 & 159 & 132 & 143 & 47 \\
$\geq$100{,}000 & 70 & 3 & 43 & 0 \\
\bottomrule
\end{tabular*}
\end{table}

\FloatBarrier
\section{Prediction across inputs, technologies, and repositories}
\label{app:multimodal}
We evaluate the contribution of netlist connectivity, then examine how prediction accuracy varies with training set size, process technology, and repository coverage.

\subsection{Layout images and netlist connectivity}
\label{sec:paired-inputs}
\Cref{tab:multimodal-inputs} expands the comparison in \cref{tab:cnn-main} using the same 500 Nangate45 designs (350 training, 75 validation, 75 test).
Each model uses placement images, netlist features, or both.
For U-Net and VeriHGN, the netlist retains cell positions and net spans even without the image channels.
With both inputs, all four models achieve higher mean $R^2$ and lower NRMSE than with either input alone.

\begin{table}[!htb]
\caption{\textbf{Congestion prediction by input.} We average scores over three seeds per design, then over 75 test designs. Brackets give 95\% confidence intervals for mean $R^2$. F1 measures overlap between the predicted and measured top 10\% of grid cells by utilization.}
\label{tab:multimodal-inputs}
\centering\footnotesize
\setlength{\tabcolsep}{1pt}
\begin{tabular*}{\columnwidth}{@{\extracolsep{\fill}}llrrrr@{}}
\toprule
Model & Input & $R^2$\metricup\ [95\% CI] & SSIM\metricup & NRMSE\metricdown & F1\metricup \\
\midrule
\multirow{3}{*}{U-Net} & Images & 0.745 $[0.711,0.777]$ & 0.846 & 0.0603 & 0.463 \\
 & Netlist & 0.760 $[0.729,0.789]$ & 0.857 & 0.0588 & 0.496 \\
 & Both & \textbf{0.790} $[0.758,0.819]$ & \textbf{0.874} & \textbf{0.0545} & \textbf{0.510} \\
\midrule
\multirow{3}{*}{AxialNet} & Images & 0.737 $[0.721,0.750]$ & 0.837 & 0.0629 & 0.463 \\
 & Netlist & 0.716 $[0.692,0.736]$ & 0.825 & 0.0648 & 0.424 \\
 & Both & \textbf{0.743} $[0.723,0.759]$ & \textbf{0.842} & \textbf{0.0619} & \textbf{0.484} \\
\midrule
\multirow{3}{*}{VeriHGN} & Images & 0.445 $[0.414,0.474]$ & 0.598 & 0.0924 & 0.383 \\
 & Netlist & 0.706 $[0.692,0.721]$ & 0.813 & 0.0664 & 0.415 \\
 & Both & \textbf{0.727} $[0.714,0.740]$ & \textbf{0.828} & \textbf{0.0640} & \textbf{0.458} \\
\midrule
\multirow{3}{*}{MIHC} & Images & 0.504 $[0.458,0.547]$ & 0.703 & 0.0859 & 0.335 \\
 & Netlist & 0.597 $[0.565,0.625]$ & 0.758 & 0.0777 & 0.255 \\
 & Both & \textbf{0.608} $[0.580,0.634]$ & \textbf{0.769} & \textbf{0.0767} & \textbf{0.350} \\
\bottomrule
\end{tabular*}
\end{table}

\textbf{Effect of connectivity.} Adding a netlist encoder to U-Net also increases its parameter count. To separate the contribution of connectivity from that of model size, we keep both input branches in U-Net and VeriHGN and train each model with the original connections, with connections removed, or with connections randomly shuffled.
The parameter count stays fixed across the three variants at 1{,}949{,}522 for U-Net and 2{,}025{,}506 for VeriHGN.
\Cref{tab:connectivity-controls} shows that both models achieve higher $R^2$, higher hotspot F1, and lower NRMSE with the original connections than with either control.
Compared with shuffled connections, the original wiring improves $R^2$ on all 75 designs for U-Net and 55 of 75 for VeriHGN. Hotspot F1 rises by 0.039 and 0.032, respectively.

\begin{table}[!htb]
\caption{\textbf{Connectivity at fixed parameter count.} Panel (b) reports the original score minus the control score, paired by design. Wins count designs with higher $R^2$ under the original connections.}
\label{tab:connectivity-controls}
\centering\footnotesize
\setlength{\tabcolsep}{1pt}
\begin{tabular*}{\columnwidth}{@{\extracolsep{\fill}}llrrrr@{}}
\toprule
\multicolumn{6}{@{}l}{\textbf{(a) Scores on 75 test designs}} \\
Model & Wiring & $R^2$\metricup\ [95\% CI] & SSIM\metricup & NRMSE\metricdown & F1\metricup \\
\midrule
\multirow{3}{*}{U-Net} & Original & 0.790 $[0.758,0.819]$ & 0.874 & 0.0545 & 0.510 \\
 & Removed & 0.766 $[0.734,0.795]$ & 0.860 & 0.0577 & 0.477 \\
 & Shuffled & 0.763 $[0.727,0.795]$ & 0.857 & 0.0580 & 0.471 \\
\midrule
\multirow{3}{*}{VeriHGN} & Original & 0.727 $[0.714,0.740]$ & 0.828 & 0.0640 & 0.458 \\
 & Removed & 0.711 $[0.696,0.727]$ & 0.825 & 0.0656 & 0.422 \\
 & Shuffled & 0.717 $[0.702,0.732]$ & 0.828 & 0.0650 & 0.426 \\
\bottomrule
\end{tabular*}
\par\vspace{3pt}
\begin{tabular*}{\columnwidth}{@{\extracolsep{\fill}}llrrr@{}}
\multicolumn{5}{@{}l}{\textbf{(b) Mean paired differences}} \\
Model & Control & $\Delta R^2$ [95\% CI] & Wins & $\Delta$F1 \\
\midrule
\multirow{2}{*}{U-Net} & Removed & $+0.0239$ $[0.0199,0.0282]$ & 72/75 & $+0.032$ \\
 & Shuffled & $+0.0275$ $[0.0229,0.0326]$ & 75/75 & $+0.039$ \\
\midrule
\multirow{2}{*}{VeriHGN} & Removed & $+0.0155$ $[0.0096,0.0223]$ & 57/75 & $+0.036$ \\
 & Shuffled & $+0.0102$ $[0.0050,0.0165]$ & 55/75 & $+0.032$ \\
\bottomrule
\end{tabular*}
\tabnote{We compute differences before rounding. Intervals in (b) use 10{,}000 paired bootstrap resamples of test designs. VeriHGN's shuffled runs used a different server with the same code and hyperparameters.}
\end{table}

\subsection{Training set size for congestion and IR drop}
\label{sec:training-scale}
\begin{figure*}[!t]
\centering
\includegraphics[width=.97\textwidth]{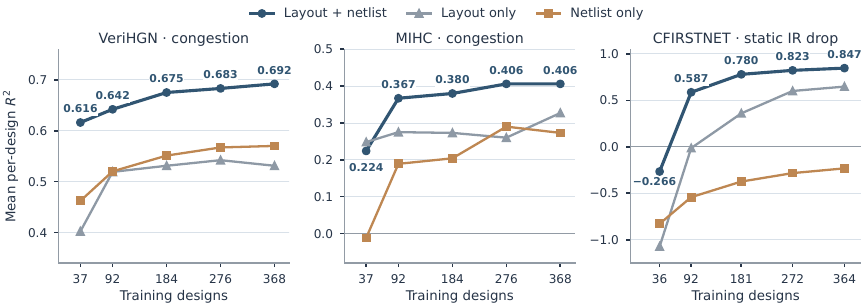}
\caption{\textbf{Prediction as the training set grows.} Mean per-design $R^2$ on the same 95 test designs,
averaged over three training seeds per design. Paired inputs lead in all three models from 92 training
designs onward.}
\label{fig:multimodal-scale}
\end{figure*}

\textbf{Designs and targets.} We use 552 routed Nangate45 designs.
We group designs by repository and stratify by cell count (seed 20261118), assigning 368 to training, 89 to validation, and 95 to testing.
The split and inputs differ from those in \cref{sec:paired-inputs}, so we compare scores within each study.
VeriHGN~\cite{hu2026verihgn} and MIHC~\cite{zhang2025mihc} predict the post-route demand-to-capacity ratio in each grid cell before Gaussian smoothing (\cref{app:dataset}).
Their placement channels encode RUDY, pin RUDY, macro coverage, and horizontal and vertical macro spacing. Netlist features describe cells, nets, and their grid connections.
CFIRSTNET~\cite{liu2024cfirstnet} predicts each grid cell's largest static IR drop, computed by OpenROAD PDNSim on the final layout at a uniform toggle rate of 0.1. Its power-grid solver covers 548 designs, leaving 364 for training and the same validation and test sets.
The three layout channels represent cell current, power-grid density, and effective distance to supply pads. Eleven netlist channels encode the power-grid resistor network.

\Needspace{4\baselineskip}
\textbf{Training set size.} We train each predictor with images, netlist features, or both on 10\%, 25\%, 50\%, 75\%, and 100\% of its training designs, stratified by cell count.
For each model, we fix the architecture, loss, and training schedule. We remove an input by zeroing its features and deleting its edges in VeriHGN and MIHC, or by dropping its channels in CFIRSTNET. Each configuration uses three seeds (0--2). All 135 runs share the same validation and test designs. We normalize targets on the training set and score predictions in the original units.
\Cref{fig:multimodal-scale} shows that with both inputs, mean $R^2$ rises from 0.616 to 0.692 for VeriHGN, from 0.224 to 0.406 for MIHC, and from $-0.266$ to 0.847 for CFIRSTNET.
\Cref{tab:scale-full} reports the scores at the largest training size. With both inputs, VeriHGN trained on 37 designs ($R^2=0.616$) outperforms the same model trained on all 368 designs with images alone (0.531) or netlist features alone (0.570).

\textbf{Static IR drop.} Adding power-grid features to the layout raises CFIRSTNET's hotspot F1 from 0.635 to 0.725 and improves $R^2$ on 84 of 95 test designs.
With both inputs, CFIRSTNET reaches $R^2=0.780$ on 181 training designs, compared with 0.648 for images alone on all 364.

\begin{table}[!htb]
\caption{\textbf{Prediction with all training designs.} The final points in \cref{fig:multimodal-scale} use 368 training designs for congestion and 364 for static IR drop. We average over three seeds per design, then over 95 test designs. F1 measures detection of the top 10\% of grid cells.}
\label{tab:scale-full}
\centering\footnotesize
\setlength{\tabcolsep}{2pt}
\begin{tabular*}{\columnwidth}{@{\extracolsep{\fill}}lrrrrr@{}}
\toprule
Inputs & $R^2$\metricup & NRMSE\metricdown & SSIM\metricup & Spearman\metricup & F1\metricup \\
\midrule
\multicolumn{6}{@{}l}{\textbf{VeriHGN, congestion}} \\
Layout & 0.531 & 0.126 & 0.627 & 0.780 & 0.435 \\
Netlist & 0.570 & 0.122 & 0.574 & 0.752 & 0.411 \\
Both & \textbf{0.692} & \textbf{0.103} & \textbf{0.700} & \textbf{0.833} & \textbf{0.505} \\
\midrule
\multicolumn{6}{@{}l}{\textbf{MIHC, congestion}} \\
Layout & 0.327 & 0.153 & 0.448 & 0.700 & 0.356 \\
Netlist & 0.273 & 0.159 & 0.369 & 0.584 & 0.246 \\
Both & \textbf{0.406} & \textbf{0.144} & \textbf{0.467} & \textbf{0.703} & \textbf{0.363} \\
\midrule
\multicolumn{6}{@{}l}{\textbf{CFIRSTNET, static IR drop}} \\
Layout & 0.648 & 0.096 & 0.779 & 0.868 & 0.635 \\
Netlist & $-$0.232 & 0.190 & 0.572 & 0.740 & 0.436 \\
Both & \textbf{0.847} & \textbf{0.069} & \textbf{0.840} & \textbf{0.933} & \textbf{0.725} \\
\bottomrule
\end{tabular*}
\end{table}

\subsection{Cross-technology transfer}
\label{sec:xtech}

Across four transfer directions, zero-shot predictions come within 0.04 of the in-domain Spearman
correlation (\cref{tab:xtech-rank}). This metric measures how closely the predicted ranking of grid
cells by congestion matches the measured ranking. Three labeled target designs suffice to calibrate the
Nangate45 model. We estimate that matching its calibrated $R^2$ from scratch would take about 50
SKY130HD designs or 17 GF180 designs.
\begin{table}[!htb]
\caption{\textbf{Ranking on the unseen technology.} Spearman correlation on each platform's whole test set
(95 Nangate45, 93 SKY130HD, 95 GF180 designs), three seeds, zero target-side training. The reference trains
on the test technology itself.}
\label{tab:xtech-rank}
\centering\footnotesize
\setlength{\tabcolsep}{3pt}
\begin{tabular*}{\columnwidth}{@{\extracolsep{\fill}}llrr@{}}
\toprule
Trained on & Tested on & Spearman & Reference \\
\midrule
SKY130HD & Nangate45 & 0.795 & 0.833 \\
GF180 & Nangate45 & 0.793 & 0.833 \\
Nangate45 & SKY130HD & 0.844 & 0.871 \\
Nangate45 & GF180 & 0.676 & 0.707 \\
\bottomrule
\end{tabular*}
\end{table}

\textbf{Designs and training.} \Cref{tab:xtech-grid} compares fine-tuning VeriHGN from
\cref{sec:training-scale} with training it from scratch on the same $k$ target designs. SKY130HD supplies
366 training and 93 test designs, GF180 367 and 95. The in-domain reference trains and tests on one technology.

Both methods use the released architecture, loss, training schedule, and normalization. For each of
$k=3,5,11$, we draw three sets of $k$ target designs and train on each set with seeds 0, 1, and 2.
At larger budgets, we use one set per budget with the same three seeds. We select the from-scratch
checkpoint by its validation score and compare the two methods on the same test designs.

\begin{table}[!tb]
\caption{\textbf{Congestion prediction by target training budget.} We train a new model from scratch
on $k$ target designs or fine-tune the Nangate45 model on the same designs.
At $k=0$, the \emph{Fine-tune} column reports the pretrained model's zero-shot score. Scores are averaged over seeds and, for
$k\in\{3,5,11\}$, over three sets of target designs.}
\label{tab:xtech-grid}
\renewcommand{\arraystretch}{1.0}
\centering\footnotesize
\setlength{\tabcolsep}{3pt}
\begin{tabular*}{\columnwidth}{@{\extracolsep{\fill}}lcccc@{}}
\toprule
& \multicolumn{2}{c}{SKY130HD target} & \multicolumn{2}{c}{GF180 target} \\
\cmidrule(lr){2-3}\cmidrule(lr){4-5}
$k$ & From scratch & Fine-tune & From scratch & Fine-tune \\
\midrule
\multicolumn{5}{@{}l}{\textit{(a) Test $R^2$}} \\
0 & -- & 0.312 & -- & 0.018 \\
3 & 0.429 & 0.610 & 0.177 & 0.375 \\
5 & 0.435 & 0.663 & 0.257 & 0.401 \\
11 & 0.570 & 0.725 & 0.291 & 0.424 \\
31 & 0.683 & 0.743 & 0.398 & 0.452 \\
92 & 0.746 & 0.753 & 0.463 & 0.462 \\
all (366 / 367) & 0.771 & 0.772 & 0.495 & 0.498 \\
\midrule
\multicolumn{5}{@{}l}{\textit{(b) Test Spearman}} \\
0 & -- & 0.844 & -- & 0.676 \\
3 & 0.823 & 0.842 & 0.667 & 0.682 \\
5 & 0.826 & 0.846 & 0.674 & 0.686 \\
11 & 0.837 & 0.854 & 0.677 & 0.688 \\
31 & 0.845 & 0.859 & 0.687 & 0.692 \\
92 & 0.860 & 0.863 & 0.696 & 0.698 \\
all (366 / 367) & 0.871 & 0.869 & 0.707 & 0.708 \\
\bottomrule
\end{tabular*}
\end{table}

\Needspace{4\baselineskip}
\textbf{Hotspot ranking and calibration.} The Nangate45 model ranks congestion on SKY130HD
and GF180 with Spearman correlations of 0.844 and 0.676, respectively, before target training.
Different cells and wire parasitics can change congestion levels even when hotspots coincide.
We freeze the model and fit one multiplier $a$ in $y=a\hat y$ on three target designs. Across nine runs,
$a$ ranges from 1.460 to 1.649 on SKY130HD and from 0.639 to 0.812 on GF180. This rescaling preserves
the hotspot ranking and yields $R^2=0.711$ and 0.339, respectively, with positive $R^2$ on 92 of 93
and 92 of 95 test designs. On SKY130HD, fine-tuning the model weights at the same three-design budget
gives $R^2=0.610$ (\cref{tab:xtech-grid}). To estimate the equivalent from-scratch training budgets,
we interpolate $R^2$ linearly in $\log k$ between the measured budgets.

\textbf{Fine-tuning on target designs.} In \cref{tab:xtech-pairs}, fine-tuning improves mean $R^2$
at every tested budget from 3 to 31 designs on both
technologies. At 92 designs and at full budget, the two means differ by at most 0.007
(\cref{tab:xtech-grid}).

\begin{table}[!tb]
\caption{\textbf{Fine-tuning versus training from scratch.} For each test design, we subtract
the from-scratch $R^2$ from the fine-tuned $R^2$. We report the mean gain and its 95\% confidence
interval from 10{,}000 bootstrap resamples of test designs. The $p$-values test these paired differences
using Wilcoxon signed-rank tests with Holm correction for multiple comparisons.}
\label{tab:xtech-pairs}
\renewcommand{\arraystretch}{1.02}
\centering\footnotesize
\setlength{\tabcolsep}{1.5pt}
\begin{tabular*}{\columnwidth}{@{\extracolsep{\fill}}lrcr@{}}
\toprule
Target, $k$ & $\Delta R^2$ [95\% CI] & win/loss & $p$ \\
\midrule
SKY130HD, $k=3$ & $+0.182$ $[+0.118,+0.263]$ & 61/32 & $2.5\times10^{-7}$ \\
SKY130HD, $k=5$ & $+0.228$ $[+0.167,+0.307]$ & 88/5 & $8.2\times10^{-16}$ \\
SKY130HD, $k=11$ & $+0.155$ $[+0.119,+0.199]$ & 92/1 & $7.8\times10^{-16}$ \\
SKY130HD, $k=31$ & $+0.060$ $[+0.041,+0.081]$ & 83/10 & $3.8\times10^{-12}$ \\
\midrule
GF180, $k=3$ & $+0.198$ $[+0.169,+0.228]$ & 95/0 & $2.1\times10^{-16}$ \\
GF180, $k=5$ & $+0.144$ $[+0.119,+0.173]$ & 90/5 & $1.5\times10^{-15}$ \\
GF180, $k=11$ & $+0.134$ $[+0.109,+0.159]$ & 91/4 & $1.5\times10^{-15}$ \\
GF180, $k=31$ & $+0.054$ $[+0.035,+0.075]$ & 71/24 & $1.4\times10^{-8}$ \\
\bottomrule
\end{tabular*}
\tabnote{For example, 61/32 means that fine-tuning scored higher on 61 SKY130HD test designs and lower on 32.}
\end{table}

\subsection{Repository breadth pays at small budgets}
\label{sec:diversity}

\textbf{Why breadth.} At the same 200-design budget and size mix in \cref{sec:exp2}, \R draws from
51--54\% more repositories than the native harnesses under the four-design cap. Each labeled layout costs
a full place-and-route run. We use a 1{,}160-design snapshot of the same Nangate45 collection as in
\cref{sec:training-scale}, with the same image channels and label-generation procedure. The snapshot
contains 94 of that study's 95 test designs. We split it independently into 980 training, 60 validation,
and 120 test designs. The~two~test~sets share eight designs, so we compare scores within each study.
\par
At each budget, we draw one design per repository for the broad sample and several per repository for the
concentrated sample. We match designs on log cell count and label level, then evaluate VeriHGN for
congestion and CFIRSTNET for IR drop on the same 120 test designs.

\textbf{Breadth matters most at small budgets.} With 30 labeled training designs per group in
\cref{tab:diversity}, increasing repository coverage from six to 30 raises mean congestion $R^2$ from
0.639 to 0.688, with gains on 90 of 120 test designs. For IR drop, $R^2$ rises from 0.043 to
0.244, with gains on 93 of 120 test designs. At 60 training designs, IR-drop predictions improve on
104 of 120 test designs, with a mean gain of 0.049, while congestion accuracy is similar.
At the larger budgets tested (100--300 designs), the two strategies differ by at most 0.012 in mean $R^2$
on either task. The 30-design comparison shows why \cref{sec:exp2} limits the number of designs per
repository. When labels are scarce, sampling more repositories improves both congestion and IR-drop prediction
at the same training budget.

\begin{table}[!htb]
\caption{\textbf{Repository breadth at a fixed training budget.} Gain is the mean per-design $R^2$ for the
broad sample minus that for the concentrated sample on the same 120 test designs. Parentheses count
designs that improve. Bold marks Wilcoxon $p<0.01$. Budgets of 30--200 designs use three independent
draws with two seeds each. The 300-design budget uses one draw with three seeds.}
\label{tab:diversity}
\renewcommand{\arraystretch}{1.0}
\centering\footnotesize
\setlength{\tabcolsep}{2.5pt}
\begin{tabular*}{\columnwidth}{@{\extracolsep{\fill}}lrr@{}}
\toprule
& \multicolumn{2}{c}{Gain (designs improved / 120)} \\
\cmidrule(lr){2-3}
Training designs & Congestion & IR drop \\
\midrule
30  & $\mathbf{+0.049}$ (90) & $\mathbf{+0.200}$ (93) \\
60  & $+0.007$ (55) & $\mathbf{+0.049}$ (104) \\
100 & $\mathbf{+0.012}$ (76) & $-0.001$ (46) \\
200 & $\mathbf{+0.004}$ (74) & $+0.001$ (58) \\
300 & $+0.002$ (62) & $-0.002$ (74) \\
\bottomrule
\end{tabular*}
\tabnote{The broad sample uses one design per repository. The concentrated sample averages about five,
or about four at the 300-design budget (74 repositories).}
\end{table}

\ifshowrtlcatalog
\clearpage
\onecolumn
\section{RTL design catalog}
\label{app:full-rtl-design-catalog}
Table~\ref{tab:all-rtl-designs} lists 1{,}795 RTL designs by top-module name, covering 6{,}010 physical implementations across four platforms. Repositories and source paths distinguish variants. Input and output counts give top-level port widths, with bidirectional bits counted separately. Registers count flip-flop bits after elaboration and before optimization or technology mapping, excluding inferred memories. The platform columns give the design-level entries counted in \cref{tab:collection-size}. A 1 marks a cataloged implementation that passed platform signoff. Across the four columns, 784 designs have an implementation on every platform. A 0 marks a design outside the current coverage of that platform, including designs that fail its signoff checks. All four datasets can grow as \R acquires new RTL and applies validated repairs to more designs.
\par
\refstepcounter{table}\label{tab:all-rtl-designs}
\begingroup
\fontsize{8.5}{10}\selectfont
\renewcommand{\arraystretch}{0.97}
\setlength{\tabcolsep}{3pt}
% Fixed widths keep the module, I/O, and platform columns aligned on every page.
\newcommand{\catalogheader}{%
\noindent\begin{tabular*}{\textwidth}{@{\extracolsep{\fill}}W{l}{218pt}*{3}{W{r}{31pt}}W{c}{39pt}W{c}{42pt}W{c}{28pt}W{c}{29pt}@{}}
\toprule & \multicolumn{3}{c}{Pre-synthesis RTL (bits)} & \multicolumn{4}{c}{Platform coverage} \\
\cmidrule(lr){2-4}\cmidrule(l){5-8}
RTL top module & Input & Output & Register & Nangate45 & SKY130HD & GF180 & ASAP7 \\
\midrule
}
\par\medskip\noindent \textbf{Table~\thetable.} Pre-synthesis RTL statistics and platform coverage.\par\smallskip
\catalogheader
\texttt{a\char95{}axi\char95{}write\char95{}broadcastor\char95{}1\char95{}to\char95{}3} & 54 & 143 & 4,950 & 1 & 1 & 1 & 1 \\
\texttt{a\char95{}axi\char95{}write\char95{}broadcastor\char95{}1\char95{}to\char95{}4} & 56 & 190 & 6,600 & 1 & 1 & 1 & 1 \\
\texttt{ac97\char95{}dma\char95{}if} & 110 & 9 & 18 & 1 & 1 & 1 & 1 \\
\texttt{acc\char95{}hw\char95{}buffer\char95{}tracker} & 59 & 55 & 55 & 1 & 1 & 1 & 0 \\
\texttt{accelerator\char95{}engine} & 34 & 32 & 43 & 1 & 1 & 1 & 0 \\
\texttt{AcceleratorTop} & 73 & 34 & 3,995 & 1 & 1 & 1 & 0 \\
\texttt{Accumulator} & 38 & 34 & 34 & 1 & 1 & 1 & 0 \\
\texttt{acorn\char95{}prng} & 29 & 26 & 388 & 1 & 1 & 1 & 1 \\
\raisebox{\dimexpr\ht\strutbox-\height\relax}{\shortstack[l]{\texttt{act\char95{}index\char95{}generator}\enspace {\scriptsize\sffamily\color{black!80} simondavidson/flexman}\\{\scriptsize\sffamily\color{black!80} annAcc/}}} & 56 & 30 & 27 & 1 & 1 & 1 & 0 \\
\raisebox{\dimexpr\ht\strutbox-\height\relax}{\shortstack[l]{\texttt{act\char95{}index\char95{}generator}\enspace {\scriptsize\sffamily\color{black!80} simondavidson/flexman}\\{\scriptsize\sffamily\color{black!80} fmiSnnAccMC/}}} & 63 & 37 & 34 & 1 & 1 & 1 & 0 \\
\texttt{adc\char95{}buffer} & 19 & 17 & 69 & 1 & 1 & 1 & 1 \\
\texttt{adc\char95{}mem\char95{}fifo} & 20 & 19 & 79 & 1 & 1 & 1 & 0 \\
\texttt{add\char95{}one\char95{}2chunks} & 32 & 32 & 0 & 1 & 1 & 1 & 0 \\
\texttt{add\char95{}one\char95{}chunked} & 32 & 32 & 0 & 1 & 1 & 1 & 0 \\
\texttt{adder} & 68 & 34 & 265 & 1 & 1 & 1 & 1 \\
\texttt{adder32} & 65 & 33 & 0 & 1 & 1 & 1 & 1 \\
\texttt{adder\char95{}32bit} & 67 & 33 & 33 & 1 & 1 & 1 & 0 \\
\texttt{adder\char95{}tree} & 130 & 72 & 128 & 1 & 1 & 1 & 0 \\
\texttt{adder\char95{}tree\char95{}mult} & 18 & 16 & 32 & 1 & 1 & 1 & 1 \\
\texttt{addRecFN} & 19 & 12 & 0 & 1 & 1 & 1 & 0 \\
\texttt{Address\char95{}Buffer} & 68 & 130 & 808 & 1 & 1 & 1 & 1 \\
\texttt{addSub} & 18 & 20 & 0 & 1 & 1 & 1 & 1 \\
\texttt{addsub32}\enspace {\scriptsize\sffamily\color{black!80} 292871-web/aludesigniverilog} & 65 & 33 & 0 & 1 & 1 & 1 & 0 \\
\texttt{addsub32}\enspace {\scriptsize\sffamily\color{black!80} qiandawg/riscv-fpu-interrupt} & 65 & 32 & 0 & 1 & 1 & 1 & 1 \\
\texttt{adn\char95{}common\char95{}round\char95{}robin\char95{}arbiter} & 11 & 12 & 3 & 1 & 1 & 1 & 1 \\
\raisebox{\dimexpr\ht\strutbox-\height\relax}{\shortstack[l]{\texttt{aes}\\{\scriptsize\sffamily\color{black!80} 124107157-kv/aes-128-encryption-core-with-uvm-verification}}} & 259 & 129 & 268 & 1 & 1 & 1 & 0 \\
\texttt{aes}\enspace {\scriptsize\sffamily\color{black!80} ismailo667/aes-rtl-validation} & 44 & 32 & 2,988 & 1 & 1 & 1 & 1 \\
\texttt{aes}\enspace {\scriptsize\sffamily\color{black!80} secworks/aes} & 44 & 32 & 2,988 & 1 & 1 & 1 & 1 \\
\texttt{aes128}\enspace {\scriptsize\sffamily\color{black!80} efedemi/aes-128} & 259 & 129 & 262 & 1 & 1 & 1 & 0 \\
\texttt{aes128}\enspace {\scriptsize\sffamily\color{black!80} klasnordmark/openlane-examples} & 257 & 128 & 6,720 & 1 & 1 & 1 & 0 \\
\texttt{aes192} & 321 & 128 & 9,408 & 1 & 1 & 1 & 0 \\
\texttt{aes256} & 385 & 128 & 12,832 & 1 & 1 & 1 & 0 \\
\texttt{aes\char95{}128} & 257 & 128 & 6,720 & 1 & 0 & 1 & 0 \\
\texttt{aes\char95{}192} & 321 & 128 & 9,408 & 1 & 0 & 0 & 0 \\
\texttt{aes\char95{}256} & 385 & 128 & 12,832 & 1 & 0 & 0 & 0 \\
\raisebox{\dimexpr\ht\strutbox-\height\relax}{\shortstack[l]{\texttt{AES\char95{}Comp\char95{}DEC}\enspace {\scriptsize\sffamily\color{black!80} mirjanastojilovic/rds}\\{\scriptsize\sffamily\color{black!80} alveo/}}} & 261 & 131 & 397 & 1 & 1 & 1 & 0 \\
\raisebox{\dimexpr\ht\strutbox-\height\relax}{\shortstack[l]{\texttt{AES\char95{}Comp\char95{}DEC}\enspace {\scriptsize\sffamily\color{black!80} mirjanastojilovic/rds}\\{\scriptsize\sffamily\color{black!80} basys3/}}} & 261 & 131 & 397 & 1 & 1 & 1 & 0 \\
\texttt{AES\char95{}Comp\char95{}DECx} & 261 & 131 & 525 & 1 & 1 & 1 & 0 \\
\texttt{aes\char95{}core}\enspace {\scriptsize\sffamily\color{black!80} secworks/aes} & 390 & 130 & 2,470 & 1 & 1 & 1 & 1 \\
\texttt{aes\char95{}core}\enspace {\scriptsize\sffamily\color{black!80} shreyakhokaralkar/aes-256\char95{}core} & 390 & 130 & 2,472 & 1 & 1 & 1 & 1 \\
\texttt{aes\char95{}decipher\char95{}block} & 260 & 133 & 137 & 1 & 1 & 1 & 1 \\
\texttt{aes\char95{}encryption\char95{}top} & 256 & 128 & 0 & 1 & 0 & 1 & 0 \\
\texttt{aes\char95{}final\char95{}round} & 256 & 128 & 0 & 1 & 1 & 1 & 0 \\
\texttt{aes\char95{}inv\char95{}sbox} & 8 & 8 & 0 & 1 & 1 & 1 & 1 \\
\texttt{aes\char95{}mask\char95{}core} & 262 & 128 & 256 & 1 & 1 & 1 & 1 \\
\bottomrule\end{tabular*}
\par

\newpage
\par\medskip\noindent \textbf{Table~\thetable\ (continued).} Pre-synthesis RTL statistics and platform coverage.\par\smallskip
\catalogheader
\texttt{aes\char95{}middle\char95{}round} & 256 & 128 & 0 & 1 & 1 & 1 & 0 \\
\texttt{aes\char95{}sbox} & 8 & 8 & 0 & 1 & 1 & 1 & 1 \\
\texttt{aes\char95{}top} & 259 & 130 & 266 & 1 & 1 & 1 & 1 \\
\texttt{agr\char95{}complex\char95{}mult} & 64 & 33 & 0 & 1 & 1 & 1 & 1 \\
\texttt{agr\char95{}fxp\char95{}accumulator} & 69 & 33 & 33 & 1 & 1 & 1 & 1 \\
\texttt{agr\char95{}fxp\char95{}mult} & 32 & 49 & 0 & 1 & 1 & 1 & 1 \\
\texttt{agr\char95{}spi\char95{}bridge} & 14 & 27 & 112 & 1 & 1 & 1 & 1 \\
\texttt{ahb2apb\char95{}bridge\char95{}top} & 102 & 104 & 202 & 1 & 1 & 1 & 0 \\
\texttt{ahb\char95{}apb\char95{}bridge\char95{}top} & 102 & 104 & 170 & 1 & 1 & 1 & 1 \\
\texttt{ahb\char95{}lite\char95{}gpio} & 83 & 98 & 78 & 1 & 1 & 1 & 0 \\
\texttt{AHB\char95{}Lite\char95{}Slave} & 69 & 34 & 160 & 1 & 1 & 1 & 0 \\
\texttt{ahb\char95{}top}\enspace {\scriptsize\sffamily\color{black!80} devext924-ui/ahb-protocol} & 68 & 35 & 8,306 & 1 & 1 & 1 & 0 \\
\texttt{ahb\char95{}top}\enspace {\scriptsize\sffamily\color{black!80} lucky-wfw/ARM\char95{}AMBA\char95{}Design} & 102 & 32 & 4,377 & 1 & 1 & 1 & 1 \\
\texttt{ai\char95{}accelerator\char95{}top} & 78 & 79 & 162 & 1 & 1 & 1 & 0 \\
\texttt{aib\char95{}bsr\char95{}red\char95{}wrap} & 35 & 19 & 13 & 1 & 1 & 1 & 0 \\
\texttt{alarm\char95{}clock\char95{}top} & 9 & 33 & 75 & 1 & 1 & 1 & 1 \\
\texttt{alert\char95{}classifier} & 32 & 3 & 0 & 1 & 1 & 1 & 1 \\
\texttt{alpha\char95{}beta\char95{}filter} & 82 & 32 & 32 & 1 & 1 & 1 & 0 \\
\texttt{alt} & 97 & 64 & 64 & 1 & 1 & 1 & 0 \\
\texttt{ALU}\enspace {\scriptsize\sffamily\color{black!80} benreynwar/bazel-orfs} & 68 & 32 & 67 & 1 & 1 & 1 & 0 \\
\texttt{ALU}\enspace {\scriptsize\sffamily\color{black!80} lunaqu4kez/sustech\char95{}cs202\char95{}minecpu} & 68 & 32 & 0 & 1 & 1 & 1 & 0 \\
\texttt{ALU}\enspace {\scriptsize\sffamily\color{black!80} ugnjhjf/comp} & 69 & 36 & 0 & 1 & 1 & 1 & 0 \\
\texttt{alu}\enspace {\scriptsize\sffamily\color{black!80} aanandi2004/32-bit-alu} & 73 & 69 & 0 & 1 & 1 & 1 & 1 \\
\texttt{alu}\enspace {\scriptsize\sffamily\color{black!80} debjitdas-ece/vlsi-rtl-projects} & 23 & 13 & 6 & 1 & 1 & 1 & 0 \\
\texttt{alu}\enspace {\scriptsize\sffamily\color{black!80} jjahnaviareddy/rtl-power-estimator} & 21 & 10 & 10 & 1 & 1 & 1 & 1 \\
\texttt{alu}\enspace {\scriptsize\sffamily\color{black!80} jonathan-gonzalez0/mips-architecture} & 68 & 35 & 0 & 1 & 1 & 1 & 0 \\
\texttt{alu}\enspace {\scriptsize\sffamily\color{black!80} karthiswaran-r/8-bit-cpu-project} & 20 & 8 & 0 & 1 & 1 & 1 & 1 \\
\texttt{alu}\enspace {\scriptsize\sffamily\color{black!80} mkartsiotis/prometheus\char95{}cpu} & 68 & 35 & 0 & 1 & 1 & 1 & 0 \\
\texttt{alu}\enspace {\scriptsize\sffamily\color{black!80} mridul1236/parameterized-32bit-alu-verilog} & 68 & 36 & 0 & 1 & 1 & 1 & 1 \\
\texttt{alu}\enspace {\scriptsize\sffamily\color{black!80} mzaib1012/parametric-riscv-alu} & 68 & 33 & 0 & 1 & 1 & 1 & 0 \\
\texttt{alu}\enspace {\scriptsize\sffamily\color{black!80} ronaldpereira/quartus-project} & 69 & 33 & 33 & 1 & 1 & 1 & 1 \\
\texttt{alu}\enspace {\scriptsize\sffamily\color{black!80} sreansh-sudo/open-source-alu-tapeout-flow} & 20 & 12 & 0 & 1 & 1 & 1 & 0 \\
\raisebox{\dimexpr\ht\strutbox-\height\relax}{\shortstack[l]{\texttt{alu}\\{\scriptsize\sffamily\color{black!80} therockstar2001/parameterized-32-bit-arithmetic-logic-unit}}} & 68 & 33 & 0 & 1 & 1 & 1 & 1 \\
\texttt{alu}\enspace {\scriptsize\sffamily\color{black!80} veerjain37/parameterized-alu-verilog} & 20 & 12 & 0 & 1 & 1 & 1 & 1 \\
\texttt{alu32}\enspace {\scriptsize\sffamily\color{black!80} hvc09012005-svg/32-bit-alu-verilog} & 68 & 32 & 0 & 1 & 1 & 1 & 1 \\
\texttt{alu32}\enspace {\scriptsize\sffamily\color{black!80} shearafi5-tech/verilog} & 69 & 36 & 0 & 1 & 1 & 1 & 1 \\
\texttt{alu74181\char95{}behavioral} & 14 & 8 & 0 & 1 & 1 & 1 & 1 \\
\texttt{alu8\char95{}seq} & 23 & 15 & 33 & 1 & 1 & 1 & 0 \\
\texttt{alu8\char95{}seq\char95{}mul} & 24 & 15 & 84 & 1 & 1 & 1 & 0 \\
\texttt{alu\char95{}32bit} & 68 & 36 & 0 & 1 & 1 & 1 & 0 \\
\texttt{ALU\char95{}4\char95{}bit} & 11 & 5 & 0 & 1 & 1 & 1 & 0 \\
\texttt{alu\char95{}4bit} & 13 & 8 & 0 & 1 & 1 & 1 & 0 \\
\texttt{ALU\char95{}8bit} & 19 & 8 & 0 & 1 & 1 & 1 & 0 \\
\texttt{alu\char95{}8bit}\enspace {\scriptsize\sffamily\color{black!80} djpatel1006/verilog-rtl-designs} & 21 & 14 & 0 & 1 & 1 & 1 & 1 \\
\texttt{alu\char95{}8bit}\enspace {\scriptsize\sffamily\color{black!80} zhungg/riscv-alu8-openlane} & 24 & 8 & 8 & 1 & 1 & 1 & 1 \\
\texttt{ALU\char95{}comparator} & 69 & 33 & 0 & 1 & 1 & 1 & 0 \\
\texttt{alu\char95{}control} & 34 & 29 & 0 & 1 & 1 & 0 & 1 \\
\texttt{alu\char95{}fix2} & 18 & 8 & 0 & 1 & 1 & 1 & 0 \\
\texttt{alu\char95{}module} & 100 & 32 & 0 & 1 & 1 & 1 & 1 \\
\texttt{alu\char95{}src\char95{}mux} & 65 & 32 & 0 & 1 & 1 & 1 & 1 \\
\texttt{ALU\char95{}SUBTRACTOR\char95{}16BIT} & 32 & 22 & 0 & 1 & 1 & 1 & 1 \\
\texttt{alu\char95{}system} & 92 & 35 & 0 & 1 & 1 & 1 & 0 \\
\texttt{ALU\char95{}TOP}\enspace {\scriptsize\sffamily\color{black!80} hazem-abdelnaby/alu\char95{}16\char95{}bit} & 38 & 70 & 70 & 1 & 1 & 1 & 0 \\
\texttt{ALU\char95{}TOP}\enspace {\scriptsize\sffamily\color{black!80} peteradel3323/digital\char95{}system} & 38 & 84 & 84 & 1 & 1 & 1 & 1 \\
\texttt{alu\char95{}top}\enspace {\scriptsize\sffamily\color{black!80} ameya1009/rtl-to-gdsii-8bit-alu} & 24 & 15 & 37 & 1 & 1 & 1 & 0 \\
\raisebox{\dimexpr\ht\strutbox-\height\relax}{\shortstack[l]{\texttt{alu\char95{}top}\\{\scriptsize\sffamily\color{black!80} raghav2431008-sudo/fpga-8bit-alu-verilog-vivado}}} & 20 & 12 & 0 & 1 & 1 & 1 & 1 \\
\texttt{amultp2\char95{}32x32} & 66 & 64 & 257 & 1 & 1 & 1 & 1 \\
\bottomrule\end{tabular*}
\par

\newpage
\par\medskip\noindent \textbf{Table~\thetable\ (continued).} Pre-synthesis RTL statistics and platform coverage.\par\smallskip
\catalogheader
\texttt{amxmit} & 48 & 81 & 816 & 1 & 1 & 1 & 1 \\
\texttt{ann\char95{}update\char95{}state\char95{}for\char95{}neuron} & 79 & 66 & 66 & 1 & 1 & 1 & 0 \\
\texttt{apb2per} & 104 & 104 & 1 & 1 & 1 & 1 & 0 \\
\texttt{apb\char95{}clkdiv} & 49 & 61 & 27 & 1 & 1 & 1 & 1 \\
\texttt{apb\char95{}gpio} & 82 & 259 & 448 & 1 & 1 & 1 & 0 \\
\texttt{apb\char95{}master} & 81 & 81 & 83 & 1 & 1 & 1 & 1 \\
\texttt{apb\char95{}ram} & 69 & 34 & 1,064 & 1 & 1 & 1 & 1 \\
\texttt{apb\char95{}slave} & 45 & 34 & 128 & 1 & 1 & 1 & 1 \\
\texttt{apb\char95{}slave\char95{}top} & 69 & 34 & 128 & 1 & 1 & 1 & 0 \\
\texttt{apb\char95{}timer\char95{}unit} & 52 & 37 & 264 & 1 & 1 & 1 & 1 \\
\texttt{apb\char95{}top} & 52 & 40 & 517 & 1 & 1 & 1 & 1 \\
\texttt{apb\char95{}uart} & 49 & 34 & 40 & 1 & 1 & 1 & 0 \\
\texttt{Arbiter\char95{}8} & 283 & 144 & 0 & 0 & 0 & 1 & 0 \\
\texttt{arcade\char95{}io\char95{}device} & 32 & 10 & 112 & 1 & 1 & 1 & 0 \\
\texttt{arp} & 94 & 92 & 751 & 1 & 1 & 1 & 0 \\
\texttt{arp\char95{}rx} & 12 & 93 & 445 & 1 & 1 & 1 & 0 \\
\texttt{arp\char95{}tx} & 22 & 9 & 166 & 1 & 1 & 1 & 1 \\
\texttt{array\char95{}mul} & 64 & 64 & 0 & 1 & 1 & 1 & 1 \\
\texttt{array\char95{}multiplier} & 16 & 16 & 0 & 1 & 1 & 1 & 1 \\
\texttt{array\char95{}multiplier\char95{}64bit} & 128 & 128 & 0 & 1 & 1 & 1 & 0 \\
\texttt{ascon\char95{}core} & 392 & 130 & 133 & 0 & 0 & 1 & 0 \\
\texttt{ascon\char95{}permutation} & 327 & 321 & 331 & 1 & 1 & 1 & 0 \\
\texttt{ascon\char95{}round} & 328 & 320 & 0 & 1 & 1 & 1 & 1 \\
\texttt{asp\char95{}top} & 10 & 19 & 4,930 & 1 & 1 & 1 & 0 \\
\texttt{astrarv\char95{}ifu} & 3 & 64 & 32 & 1 & 1 & 1 & 1 \\
\texttt{async\char95{}bidir\char95{}fifo} & 72 & 114 & 274 & 1 & 0 & 1 & 0 \\
\texttt{async\char95{}fifo}\enspace {\scriptsize\sffamily\color{black!80} adiverma231/async-fifo-cdc} & 37 & 36 & 80 & 1 & 1 & 1 & 1 \\
\texttt{async\char95{}fifo}\enspace {\scriptsize\sffamily\color{black!80} bitbybit-sabo/verilog-fifos} & 13 & 10 & 106 & 1 & 1 & 1 & 0 \\
\texttt{async\char95{}fifo}\enspace {\scriptsize\sffamily\color{black!80} bruce1and/verilog-hdl-learning} & 14 & 10 & 56 & 1 & 1 & 1 & 1 \\
\texttt{async\char95{}fifo}\enspace {\scriptsize\sffamily\color{black!80} cmu-safari/sneakysnake} & 38 & 34 & 120 & 1 & 0 & 1 & 0 \\
\texttt{async\char95{}fifo}\enspace {\scriptsize\sffamily\color{black!80} dpretet/async\char95{}fifo} & 14 & 12 & 44 & 1 & 1 & 1 & 0 \\
\texttt{async\char95{}fifo}\enspace {\scriptsize\sffamily\color{black!80} drewbabel/fifo} & 14 & 10 & 48 & 1 & 1 & 1 & 1 \\
\texttt{async\char95{}fifo}\enspace {\scriptsize\sffamily\color{black!80} flyingyuya/sonic-speed-parallelism} & 30 & 44 & 48 & 1 & 1 & 1 & 1 \\
\texttt{async\char95{}fifo}\enspace {\scriptsize\sffamily\color{black!80} johnmamish/bits} & 14 & 12 & 44 & 1 & 1 & 1 & 1 \\
\texttt{async\char95{}fifo}\enspace {\scriptsize\sffamily\color{black!80} lcapossio/emaczero} & 15 & 23 & 96 & 1 & 1 & 1 & 0 \\
\texttt{async\char95{}fifo}\enspace {\scriptsize\sffamily\color{black!80} vohoangnguyennnn/asynchronous-fifo} & 14 & 10 & 48 & 1 & 1 & 1 & 1 \\
\texttt{async\char95{}fifo\char95{}flat} & 14 & 12 & 74 & 1 & 1 & 1 & 0 \\
\texttt{async\char95{}fifo\char95{}fwft} & 38 & 57 & 203 & 1 & 1 & 1 & 0 \\
\texttt{async\char95{}fifo\char95{}stream} & 25 & 65 & 295 & 1 & 1 & 1 & 0 \\
\texttt{async\char95{}fifo\char95{}width\char95{}conv} & 22 & 59 & 203 & 1 & 1 & 1 & 0 \\
\texttt{async\char95{}mmap} & 1,171 & 1,287 & 50,717 & 1 & 0 & 1 & 0 \\
\texttt{asynch\char95{}fifo} & 21 & 18 & 312 & 1 & 1 & 1 & 1 \\
\texttt{AsyncTop\char95{}fsm} & 134 & 133 & 132 & 1 & 1 & 1 & 0 \\
\texttt{atmega\char95{}pio} & 36 & 29 & 24 & 1 & 1 & 1 & 0 \\
\texttt{atmega\char95{}pll} & 29 & 11 & 31 & 1 & 1 & 1 & 0 \\
\texttt{atmega\char95{}tim\char95{}16bit} & 46 & 29 & 216 & 1 & 1 & 1 & 0 \\
\texttt{audio\char95{}and\char95{}video\char95{}config} & 2 & 1 & 58 & 1 & 1 & 1 & 1 \\
\texttt{audio\char95{}oscillator} & 44 & 17 & 51 & 1 & 1 & 1 & 0 \\
\texttt{audio\char95{}playout} & 68 & 148 & 166 & 1 & 1 & 1 & 1 \\
\texttt{audio\char95{}top} & 32 & 63 & 429 & 1 & 1 & 1 & 0 \\
\texttt{avalanche\char95{}entropy} & 49 & 76 & 150 & 1 & 1 & 1 & 1 \\
\texttt{avg\char95{}n\char95{}per\char95{}clk} & 131 & 9 & 816 & 1 & 1 & 1 & 0 \\
\texttt{avr\char95{}interface} & 21 & 31 & 102 & 1 & 1 & 1 & 0 \\
\texttt{axi2lb\char95{}v1\char95{}0} & 101 & 91 & 30 & 1 & 1 & 1 & 1 \\
\texttt{axi4\char95{}cdc\char95{}reg\char95{}file} & 175 & 107 & 630 & 1 & 1 & 1 & 1 \\
\texttt{axi4\char95{}lite} & 103 & 41 & 235 & 1 & 1 & 1 & 1 \\
\texttt{axi4\char95{}lite\char95{}slave} & 51 & 41 & 343 & 1 & 1 & 1 & 1 \\
\texttt{axi4s\char95{}multiplier} & 37 & 19 & 109 & 1 & 1 & 1 & 1 \\
\texttt{axi\char95{}at86rf215\char95{}iq\char95{}rx\char95{}v0\char95{}1} & 61 & 83 & 343 & 1 & 1 & 1 & 0 \\
\bottomrule\end{tabular*}
\par

\newpage
\par\medskip\noindent \textbf{Table~\thetable\ (continued).} Pre-synthesis RTL statistics and platform coverage.\par\smallskip
\catalogheader
\texttt{axi\char95{}burst\char95{}calc} & 45 & 32 & 0 & 1 & 1 & 1 & 0 \\
\texttt{axi\char95{}crc\char95{}top} & 55 & 41 & 157 & 1 & 1 & 1 & 1 \\
\texttt{axi\char95{}crossbar} & 958 & 988 & 2,112 & 1 & 1 & 1 & 1 \\
\texttt{axi\char95{}dma\char95{}mem\char95{}port} & 213 & 131 & 137 & 1 & 1 & 1 & 1 \\
\texttt{axi\char95{}dma\char95{}write} & 225 & 208 & 413 & 1 & 1 & 1 & 0 \\
\texttt{axi\char95{}fpgaware\char95{}ver\char95{}id} & 140 & 41 & 37 & 1 & 1 & 1 & 1 \\
\texttt{axi\char95{}frame\char95{}saver\char95{}burst} & 75 & 124 & 50,493 & 1 & 0 & 0 & 0 \\
\texttt{axi\char95{}frame\char95{}writer\char95{}gated} & 105 & 165 & 337 & 1 & 1 & 1 & 0 \\
\texttt{axi\char95{}id\char95{}tracker} & 12 & 1 & 48 & 1 & 1 & 1 & 0 \\
\texttt{axi\char95{}lite\char95{}master} & 158 & 199 & 154 & 1 & 1 & 1 & 0 \\
\texttt{axi\char95{}lite\char95{}slave} & 107 & 41 & 77 & 1 & 1 & 1 & 1 \\
\texttt{axi\char95{}protocol\char95{}converter\char95{}v2\char95{}1\char95{}b2s\char95{}ar\char95{}channel} & 54 & 40 & 76 & 1 & 1 & 1 & 1 \\
\texttt{axi\char95{}protocol\char95{}converter\char95{}v2\char95{}1\char95{}b2s\char95{}aw\char95{}channel} & 54 & 47 & 84 & 1 & 1 & 1 & 1 \\
\texttt{axi\char95{}protocol\char95{}converter\char95{}v2\char95{}1\char95{}b2s\char95{}b\char95{}channel} & 20 & 9 & 73 & 1 & 1 & 1 & 1 \\
\resizebox{192pt}{!}{\texttt{axi\char95{}protocol\char95{}converter\char95{}v2\char95{}1\char95{}b2s\char95{}cmd\char95{}translator}} & 49 & 34 & 70 & 1 & 1 & 1 & 1 \\
\texttt{axi\char95{}protocol\char95{}converter\char95{}v2\char95{}1\char95{}b2s\char95{}r\char95{}channel} & 44 & 42 & 1,264 & 1 & 1 & 1 & 1 \\
\texttt{axi\char95{}qspi\char95{}fifo} & 13 & 11 & 141 & 1 & 1 & 1 & 0 \\
\texttt{axi\char95{}ram\char95{}wr\char95{}rd\char95{}if} & 197 & 142 & 127 & 1 & 1 & 1 & 1 \\
\texttt{axi\char95{}read\char95{}block} & 86 & 69 & 120 & 1 & 1 & 1 & 1 \\
\texttt{axi\char95{}read\char95{}only\char95{}ctrl} & 156 & 183 & 123 & 1 & 1 & 1 & 0 \\
\texttt{axi\char95{}reg\char95{}v1\char95{}0} & 575 & 553 & 1,080 & 0 & 0 & 1 & 0 \\
\texttt{axi\char95{}spi\char95{}master} & 172 & 95 & 929 & 1 & 1 & 1 & 0 \\
\texttt{axi\char95{}wrap} & 214 & 214 & 0 & 0 & 0 & 1 & 1 \\
\texttt{axi\char95{}write\char95{}only\char95{}ctrl} & 240 & 119 & 59 & 1 & 1 & 1 & 0 \\
\texttt{axicb\char95{}slv\char95{}switch} & 121 & 70 & 638 & 1 & 1 & 1 & 0 \\
\texttt{axil\char95{}crossbar} & 610 & 608 & 1,336 & 1 & 1 & 1 & 1 \\
\texttt{axilite\char95{}s} & 103 & 41 & 175 & 1 & 1 & 1 & 0 \\
\texttt{axis\char95{}arb\char95{}mux} & 115 & 32 & 30 & 1 & 1 & 1 & 0 \\
\texttt{axis\char95{}cobs\char95{}encode} & 14 & 12 & 145 & 1 & 1 & 1 & 1 \\
\raisebox{\dimexpr\ht\strutbox-\height\relax}{\shortstack[l]{\texttt{axis\char95{}frame\char95{}length\char95{}adjust\char95{}fifo}\\{\scriptsize\sffamily\color{black!80} alexforencich/verilog-axis}}} & 64 & 64 & 268 & 1 & 0 & 1 & 0 \\
\raisebox{\dimexpr\ht\strutbox-\height\relax}{\shortstack[l]{\texttt{axis\char95{}frame\char95{}length\char95{}adjust\char95{}fifo}\\{\scriptsize\sffamily\color{black!80} cuijialang/verilog-ethernet}}} & 64 & 64 & 262 & 1 & 0 & 1 & 0 \\
\raisebox{\dimexpr\ht\strutbox-\height\relax}{\shortstack[l]{\texttt{axis\char95{}frame\char95{}length\char95{}adjust\char95{}fifo}\\{\scriptsize\sffamily\color{black!80} alex.forencich/verilog-axis}}} & 64 & 64 & 262 & 1 & 0 & 1 & 0 \\
\texttt{axis\char95{}ft245} & 22 & 22 & 52 & 1 & 1 & 1 & 0 \\
\texttt{axis\char95{}gain\char95{}wrapper} & 86 & 76 & 171 & 1 & 1 & 1 & 1 \\
\texttt{axis\char95{}geartrain} & 7 & 11 & 40 & 1 & 1 & 1 & 1 \\
\texttt{axis\char95{}mt19937} & 36 & 34 & 263 & 1 & 0 & 1 & 0 \\
\texttt{axis\char95{}mt19937\char95{}64} & 68 & 66 & 488 & 1 & 0 & 1 & 0 \\
\texttt{axis\char95{}multi\char95{}master} & 44 & 273 & 621 & 1 & 1 & 1 & 1 \\
\texttt{axis\char95{}nld\char95{}psycho\char95{}simple} & 66 & 60 & 244 & 1 & 1 & 1 & 1 \\
\texttt{axis\char95{}pipeline\char95{}register} & 31 & 29 & 46 & 1 & 1 & 1 & 1 \\
\texttt{axis\char95{}to\char95{}video\char95{}v1\char95{}0} & 15 & 14 & 82 & 1 & 1 & 1 & 1 \\
\texttt{AXISx8\char95{}RGMII\char95{}BRIDGE} & 20 & 24 & 151 & 1 & 1 & 1 & 0 \\
\texttt{AXISx8\char95{}UDP\char95{}TG} & 259 & 10 & 445 & 1 & 1 & 1 & 0 \\
\texttt{b205\char95{}ref\char95{}pll}\enspace {\scriptsize\sffamily\color{black!80} lmesserstep/libresdrb210} & 4 & 5 & 488 & 1 & 1 & 1 & 0 \\
\texttt{b205\char95{}ref\char95{}pll}\enspace {\scriptsize\sffamily\color{black!80} tinylabs/libresdrb210} & 4 & 5 & 488 & 1 & 1 & 1 & 0 \\
\texttt{b2bcd} & 8 & 12 & 0 & 1 & 1 & 1 & 1 \\
\texttt{barrel\char95{}shifter}\enspace {\scriptsize\sffamily\color{black!80} adevanney/verilog-examples} & 12 & 8 & 0 & 1 & 1 & 1 & 0 \\
\raisebox{\dimexpr\ht\strutbox-\height\relax}{\shortstack[l]{\texttt{barrel\char95{}shifter}\\{\scriptsize\sffamily\color{black!80} muhammadmuzammil7/xcelerium\char95{}training}}} & 38 & 32 & 0 & 1 & 1 & 1 & 1 \\
\texttt{basic\char95{}arithmetic\char95{}top} & 575 & 651 & 194 & 0 & 0 & 1 & 0 \\
\texttt{Basic\char95{}GeMM\char95{}CIM} & 38 & 56 & 8 & 1 & 1 & 1 & 0 \\
\texttt{basys3\char95{}24h\char95{}alarm\char95{}clock} & 10 & 30 & 184 & 1 & 1 & 1 & 1 \\
\texttt{bcla\char95{}adder} & 33 & 18 & 0 & 1 & 1 & 1 & 0 \\
\texttt{bcla\char95{}comparator} & 32 & 9 & 0 & 1 & 1 & 1 & 0 \\
\texttt{bf8} & 74 & 192 & 968 & 1 & 1 & 1 & 0 \\
\texttt{Bias\char95{}Adding\char95{}Unit} & 324 & 66 & 0 & 1 & 1 & 1 & 0 \\
\texttt{bias\char95{}update} & 98 & 129 & 0 & 1 & 1 & 1 & 1 \\
\bottomrule\end{tabular*}
\par

\newpage
\par\medskip\noindent \textbf{Table~\thetable\ (continued).} Pre-synthesis RTL statistics and platform coverage.\par\smallskip
\catalogheader
\texttt{bilin\char95{}lerp} & 82 & 17 & 128 & 1 & 1 & 1 & 0 \\
\texttt{bin2bcd} & 8 & 12 & 0 & 1 & 1 & 1 & 1 \\
\texttt{bin\char95{}to\char95{}bcd\char95{}8} & 8 & 10 & 0 & 1 & 1 & 1 & 0 \\
\texttt{biquad} & 95 & 12 & 180 & 1 & 1 & 1 & 1 \\
\texttt{blabla\char95{}core} & 906 & 514 & 1,610 & 1 & 1 & 1 & 0 \\
\raisebox{\dimexpr\ht\strutbox-\height\relax}{\shortstack[l]{\texttt{blink}\enspace {\scriptsize\sffamily\color{black!80} fm4dd/gm-proto-e1}\\{\scriptsize\sffamily\color{black!80} examples-smd/}}} & 2 & 8 & 24 & 1 & 1 & 1 & 0 \\
\raisebox{\dimexpr\ht\strutbox-\height\relax}{\shortstack[l]{\texttt{blink}\enspace {\scriptsize\sffamily\color{black!80} fm4dd/gm-proto-e1}\\{\scriptsize\sffamily\color{black!80} examples-tht/}}} & 2 & 4 & 24 & 1 & 1 & 1 & 0 \\
\raisebox{\dimexpr\ht\strutbox-\height\relax}{\shortstack[l]{\texttt{blink}\\{\scriptsize\sffamily\color{black!80} motchy869/completework\char95{}of\char95{}fpga\char95{}xilinx\char95{}2nd\char95{}edition}}} & 2 & 3 & 31 & 1 & 1 & 1 & 1 \\
\texttt{blink\char95{}led} & 2 & 1 & 47 & 1 & 1 & 1 & 0 \\
\texttt{blink\char95{}top} & 1 & 3 & 25 & 1 & 1 & 1 & 0 \\
\texttt{Blinking} & 1 & 1 & 26 & 1 & 1 & 1 & 0 \\
\texttt{blinking} & 2 & 1 & 27 & 1 & 1 & 1 & 1 \\
\texttt{blinkpat} & 3 & 3 & 57 & 1 & 1 & 1 & 1 \\
\texttt{blinkspeed} & 3 & 3 & 59 & 1 & 1 & 1 & 1 \\
\texttt{blinky} & 1 & 1 & 24 & 1 & 1 & 1 & 0 \\
\texttt{blockmem1r1w} & 50 & 32 & 32 & 1 & 1 & 1 & 0 \\
\texttt{blur} & 222 & 25 & 25 & 1 & 1 & 1 & 1 \\
\texttt{Booth\char95{}CLA\char95{}Top} & 16 & 17 & 0 & 1 & 1 & 1 & 0 \\
\texttt{booth\char95{}multiplier} & 19 & 18 & 61 & 1 & 1 & 1 & 1 \\
\texttt{booth\char95{}multiplier\char95{}64bit} & 128 & 128 & 0 & 1 & 1 & 1 & 0 \\
\texttt{booth\char95{}r4\char95{}mul} & 64 & 64 & 0 & 1 & 1 & 1 & 1 \\
\texttt{booths\char95{}multiplier} & 19 & 18 & 51 & 1 & 1 & 1 & 0 \\
\texttt{bpred\char95{}gshare} & 69 & 1 & 2,058 & 1 & 1 & 1 & 1 \\
\texttt{BRAM} & 21 & 8 & 8 & 1 & 1 & 1 & 0 \\
\texttt{bram\char95{}2p\char95{}model} & 77 & 64 & 1,088 & 1 & 1 & 1 & 0 \\
\texttt{bram\char95{}sdp}\enspace {\scriptsize\sffamily\color{black!80} drewbabel/riscv-pipelined} & 28 & 8 & 8 & 1 & 1 & 1 & 1 \\
\texttt{bram\char95{}sdp}\enspace {\scriptsize\sffamily\color{black!80} simondavidson/flexman} & 55 & 32 & 32 & 1 & 0 & 0 & 0 \\
\texttt{bram\char95{}sp} & 45 & 32 & 32 & 1 & 0 & 1 & 0 \\
\texttt{bram\char95{}tdp} & 81 & 64 & 64 & 1 & 1 & 1 & 0 \\
\texttt{branch\char95{}cond} & 68 & 1 & 0 & 1 & 1 & 1 & 0 \\
\texttt{branch\char95{}logic} & 132 & 33 & 0 & 1 & 1 & 1 & 1 \\
\texttt{bridge\char95{}1x2} & 135 & 170 & 2 & 0 & 1 & 1 & 1 \\
\texttt{bridge\char95{}ccx\char95{}axi4\char95{}lite} & 189 & 227 & 68 & 1 & 1 & 1 & 0 \\
\texttt{Bridge\char95{}Complete} & 107 & 105 & 36 & 1 & 1 & 1 & 1 \\
\texttt{Bridge\char95{}Top} & 102 & 104 & 138 & 1 & 1 & 1 & 0 \\
\texttt{Bridge\char95{}top} & 102 & 104 & 138 & 1 & 1 & 1 & 1 \\
\texttt{bsg\char95{}async\char95{}fifo\char95{}lg\char95{}size\char95{}p4\char95{}width\char95{}p5} & 11 & 7 & 128 & 1 & 1 & 1 & 0 \\
\texttt{bsg\char95{}fpu\char95{}clz\char95{}width\char95{}p28} & 28 & 5 & 0 & 1 & 1 & 1 & 0 \\
\texttt{bsg\char95{}mul\char95{}32\char95{}32\char95{}harden\char95{}p1\char95{}pipeline\char95{}p1} & 67 & 64 & 136 & 1 & 1 & 1 & 0 \\
\texttt{buart} & 45 & 11 & 108 & 1 & 1 & 1 & 0 \\
\texttt{bulk\char95{}endp}\enspace {\scriptsize\sffamily\color{black!80} fossi-foundation/ef\char95{}usb\char95{}cdc} & 28 & 20 & 179 & 1 & 1 & 1 & 1 \\
\texttt{bulk\char95{}endp}\enspace {\scriptsize\sffamily\color{black!80} vyges-ip/usb-cdc} & 29 & 20 & 193 & 1 & 1 & 1 & 0 \\
\texttt{busbridge} & 35 & 51 & 66 & 1 & 1 & 1 & 0 \\
\texttt{butterfly} & 100 & 67 & 179 & 1 & 1 & 1 & 1 \\
\texttt{button\char95{}parser\char95{}fpga} & 10 & 6 & 68 & 1 & 1 & 1 & 0 \\
\texttt{buttonBlock} & 3 & 1 & 37 & 1 & 1 & 1 & 1 \\
\texttt{ButtonC} & 2 & 1 & 30 & 1 & 1 & 1 & 0 \\
\texttt{buzzer} & 34 & 1 & 71 & 1 & 1 & 1 & 1 \\
\texttt{bw\char95{}r\char95{}irf\char95{}register} & 307 & 72 & 299 & 1 & 1 & 1 & 0 \\
\texttt{byte\char95{}shift\char95{}right} & 35 & 32 & 0 & 1 & 1 & 1 & 0 \\
\texttt{ca\char95{}prng} & 44 & 32 & 83 & 1 & 1 & 1 & 0 \\
\texttt{ca\char95{}prng\char95{}core} & 45 & 32 & 40 & 1 & 1 & 1 & 0 \\
\texttt{cache} & 96 & 94 & 581 & 1 & 0 & 0 & 0 \\
\raisebox{\dimexpr\ht\strutbox-\height\relax}{\shortstack[l]{\texttt{cache\char95{}controller}\\{\scriptsize\sffamily\color{black!80} divya-sree02/direct-mapped-cache-controller}}} & 11 & 13 & 3 & 1 & 1 & 1 & 0 \\
\raisebox{\dimexpr\ht\strutbox-\height\relax}{\shortstack[l]{\texttt{cache\char95{}controller}\\{\scriptsize\sffamily\color{black!80} saniyavafeeka09/cache-controller-verification-systemverilog}}} & 20 & 10 & 10 & 1 & 1 & 1 & 0 \\
\bottomrule\end{tabular*}
\par

\newpage
\par\medskip\noindent \textbf{Table~\thetable\ (continued).} Pre-synthesis RTL statistics and platform coverage.\par\smallskip
\catalogheader
\texttt{cache\char95{}tag\char95{}comparator} & 14 & 1 & 1 & 1 & 1 & 1 & 0 \\
\texttt{cache\char95{}top} & 35 & 129 & 131 & 1 & 1 & 1 & 1 \\
\raisebox{\dimexpr\ht\strutbox-\height\relax}{\shortstack[l]{\texttt{cam}\\{\scriptsize\sffamily\color{black!80} beastku/implementation-of-tightly-coupled-data-flow-}\\{\scriptsize\sffamily\color{black!80} integrity-in-risc-v}}} & 72 & 4 & 0 & 1 & 1 & 1 & 1 \\
\texttt{cam}\enspace {\scriptsize\sffamily\color{black!80} alex.forencich/verilog-cam} & 137 & 71 & 8,295 & 1 & 1 & 1 & 0 \\
\texttt{can2} & 27 & 37 & 693 & 1 & 1 & 1 & 0 \\
\texttt{can\char95{}top} & 36 & 42 & 495 & 1 & 0 & 1 & 0 \\
\texttt{canright\char95{}aes\char95{}sbox\char95{}dual} & 9 & 8 & 0 & 1 & 1 & 1 & 0 \\
\texttt{CapSense\char95{}Sys} & 6 & 9 & 27 & 1 & 1 & 1 & 1 \\
\texttt{CAST128} & 198 & 67 & 924 & 1 & 1 & 1 & 0 \\
\texttt{cdrs} & 20 & 18 & 78 & 1 & 1 & 1 & 1 \\
\texttt{cell\char95{}array} & 295 & 162 & 1,024 & 1 & 1 & 1 & 1 \\
\texttt{cf\char95{}hdmi\char95{}tx\char95{}12b} & 118 & 159 & 3,620 & 1 & 1 & 1 & 0 \\
\texttt{cf\char95{}hdmi\char95{}tx\char95{}16b} & 118 & 134 & 3,618 & 1 & 0 & 1 & 0 \\
\texttt{cfar2d\char95{}axis} & 21 & 11 & 847 & 1 & 1 & 1 & 1 \\
\texttt{cfg\char95{}dprio\char95{}ctrl\char95{}stat\char95{}reg\char95{}w\char95{}resvrd\char95{}top} & 127 & 440 & 635 & 1 & 1 & 1 & 0 \\
\texttt{chacha} & 44 & 32 & 1,106 & 1 & 1 & 1 & 0 \\
\texttt{chacha\char95{}core} & 906 & 514 & 1,098 & 1 & 1 & 1 & 0 \\
\texttt{channel\char95{}management} & 11 & 125 & 524 & 1 & 1 & 1 & 1 \\
\texttt{chaskey} & 44 & 32 & 755 & 1 & 1 & 1 & 0 \\
\texttt{chaskey\char95{}core} & 273 & 129 & 748 & 0 & 0 & 1 & 0 \\
\texttt{chi\char95{}to\char95{}bow\char95{}bridge} & 280 & 937 & 5,303 & 1 & 1 & 1 & 0 \\
\texttt{chip\char95{}bridge} & 239 & 235 & 423 & 1 & 1 & 1 & 0 \\
\texttt{chip\char95{}bridge\char95{}out\char95{}top} & 202 & 232 & 586 & 1 & 0 & 0 & 0 \\
\texttt{chip\char95{}bridge\char95{}rcv\char95{}top} & 202 & 232 & 597 & 1 & 0 & 0 & 0 \\
\texttt{cla}\enspace {\scriptsize\sffamily\color{black!80} arush-mehrotra/risc-v-processor} & 65 & 32 & 0 & 1 & 1 & 1 & 0 \\
\texttt{cla}\enspace {\scriptsize\sffamily\color{black!80} davidfenggg/5710} & 65 & 32 & 0 & 1 & 1 & 1 & 1 \\
\texttt{cla}\enspace {\scriptsize\sffamily\color{black!80} pattokseas/cis4710} & 65 & 32 & 0 & 1 & 1 & 1 & 0 \\
\texttt{cla32} & 65 & 32 & 0 & 1 & 1 & 1 & 1 \\
\texttt{cla\char95{}16} & 33 & 18 & 0 & 1 & 1 & 1 & 1 \\
\texttt{cla\char95{}32} & 65 & 34 & 0 & 1 & 1 & 1 & 1 \\
\resizebox{192pt}{!}{\texttt{Clash\char95{}TinyTapeout\char95{}EthernetMac\char95{}TopEntity\char95{}topEntity\char95{}asyncFIFOSynchronizer}} & 25 & 21 & 61 & 1 & 1 & 1 & 0 \\
\texttt{clb\char95{}switch\char95{}box} & 163 & 64 & 96 & 1 & 1 & 1 & 0 \\
\texttt{clb\char95{}with\char95{}cfg} & 40 & 20 & 53 & 1 & 1 & 1 & 0 \\
\texttt{clk\char95{}div}\enspace {\scriptsize\sffamily\color{black!80} mister-devel/altair8800\char95{}mister} & 2 & 1 & 33 & 1 & 1 & 1 & 1 \\
\texttt{clk\char95{}div}\enspace {\scriptsize\sffamily\color{black!80} piotro888/ppcpu\char95{}caravel} & 8 & 1 & 27 & 1 & 1 & 1 & 0 \\
\texttt{clk\char95{}div2} & 1 & 1 & 33 & 1 & 1 & 1 & 1 \\
\texttt{clk\char95{}divider} & 1 & 1 & 33 & 1 & 1 & 1 & 1 \\
\texttt{CLKDIV} & 6 & 1 & 9 & 1 & 1 & 1 & 1 \\
\texttt{Clock4Hz} & 1 & 1 & 28 & 1 & 1 & 1 & 0 \\
\texttt{Clock\char95{}divider} & 1 & 1 & 24 & 1 & 1 & 1 & 1 \\
\texttt{clock\char95{}divider\char95{}var} & 1 & 2 & 36 & 1 & 1 & 1 & 1 \\
\texttt{clock\char95{}divisor} & 1 & 4 & 25 & 1 & 1 & 1 & 0 \\
\texttt{clock\char95{}management\char95{}unit} & 45 & 43 & 489 & 1 & 1 & 1 & 0 \\
\texttt{Clockworks} & 2 & 2 & 16 & 1 & 0 & 1 & 1 \\
\texttt{clut\char95{}simple} & 23 & 12 & 12 & 1 & 1 & 1 & 1 \\
\texttt{cmac\char95{}core} & 527 & 518 & 390 & 1 & 1 & 1 & 0 \\
\texttt{cnn\char95{}accelerator} & 72 & 32 & 0 & 1 & 1 & 1 & 1 \\
\texttt{cnn\char95{}top} & 19 & 9 & 67 & 1 & 1 & 1 & 0 \\
\texttt{cnt\char95{}led} & 3 & 3 & 35 & 1 & 1 & 1 & 0 \\
\texttt{CombMux4} & 130 & 32 & 0 & 1 & 1 & 1 & 0 \\
\texttt{comp\char95{}rgf} & 48 & 69 & 35 & 1 & 1 & 1 & 1 \\
\texttt{Comparator} & 68 & 32 & 0 & 1 & 1 & 1 & 1 \\
\texttt{complexmulttrial} & 96 & 64 & 0 & 1 & 1 & 1 & 0 \\
\texttt{complexmulttrial2} & 96 & 130 & 0 & 1 & 1 & 1 & 0 \\
\texttt{Config} & 37 & 73 & 315 & 1 & 1 & 1 & 0 \\
\texttt{config\char95{}manager} & 176 & 268 & 139 & 1 & 1 & 1 & 0 \\
\texttt{confreg} & 179 & 94 & 882 & 1 & 1 & 1 & 1 \\
\bottomrule\end{tabular*}
\par

\newpage
\par\medskip\noindent \textbf{Table~\thetable\ (continued).} Pre-synthesis RTL statistics and platform coverage.\par\smallskip
\catalogheader
\texttt{Contador\char95{}bits\char95{}1} & 8 & 4 & 0 & 1 & 1 & 1 & 0 \\
\texttt{control\char95{}unit} & 32 & 19 & 0 & 1 & 0 & 0 & 0 \\
\texttt{controller} & 4 & 33 & 36 & 1 & 1 & 0 & 0 \\
\texttt{controllerperipheralhdladi\char95{}pcore} & 148 & 332 & 776 & 1 & 1 & 1 & 0 \\
\texttt{conv1} & 19 & 40 & 851 & 1 & 1 & 1 & 0 \\
\texttt{conv2} & 43 & 77 & 10,560 & 1 & 1 & 1 & 0 \\
\texttt{conv3x3\char95{}engine} & 67 & 53 & 822 & 1 & 1 & 1 & 0 \\
\texttt{CONVERT} & 135 & 68 & 0 & 1 & 1 & 1 & 0 \\
\texttt{cordic}\enspace {\scriptsize\sffamily\color{black!80} efedemi/cordic-sincos} & 19 & 33 & 817 & 1 & 1 & 1 & 1 \\
\texttt{cordic}\enspace {\scriptsize\sffamily\color{black!80} goelavi/cordic-rtl-implementation} & 24 & 21 & 91 & 1 & 1 & 1 & 1 \\
\texttt{cordic}\enspace {\scriptsize\sffamily\color{black!80} tomer-harari/cordic-core} & 53 & 54 & 809 & 1 & 1 & 1 & 1 \\
\texttt{cordic\char95{}sincos\char95{}50000\char95{}core\char95{}20} & 19 & 34 & 89 & 1 & 1 & 1 & 0 \\
\texttt{Core} & 69 & 53 & 276 & 1 & 1 & 1 & 0 \\
\texttt{core}\enspace {\scriptsize\sffamily\color{black!80} daljitnijjar/riscv-rv32i-single-cycle-cpu} & 34 & 181 & 0 & 1 & 1 & 1 & 1 \\
\texttt{core}\enspace {\scriptsize\sffamily\color{black!80} infini8-13/riscv-tlv-core} & 2 & 8 & 2,137 & 1 & 1 & 1 & 1 \\
\texttt{core}\enspace {\scriptsize\sffamily\color{black!80} piotro888/ppcpu\char95{}caravel} & 72 & 140 & 656 & 1 & 1 & 1 & 0 \\
\texttt{core}\enspace {\scriptsize\sffamily\color{black!80} rolandbernard/kleine-riscv} & 36 & 70 & 1,318 & 1 & 1 & 1 & 0 \\
\texttt{core}\enspace {\scriptsize\sffamily\color{black!80} rubayatfareen/rtl-based-risc16-architecture} & 34 & 49 & 240 & 1 & 1 & 1 & 0 \\
\texttt{core2axi} & 166 & 260 & 3 & 0 & 0 & 1 & 1 \\
\texttt{core\char95{}empty} & 169 & 208 & 986 & 1 & 0 & 1 & 0 \\
\texttt{core\char95{}pc} & 2 & 102 & 32 & 1 & 1 & 1 & 1 \\
\texttt{Core\char95{}Pipelined\char95{}Hazard} & 66 & 56 & 1,360 & 1 & 1 & 1 & 1 \\
\texttt{Core\char95{}Pipelined\char95{}opt} & 66 & 54 & 1,385 & 1 & 1 & 1 & 1 \\
\texttt{core\char95{}soc} & 267 & 432 & 1,152 & 1 & 1 & 1 & 1 \\
\texttt{CoreManagement} & 186 & 122 & 3 & 1 & 1 & 1 & 0 \\
\texttt{corescore\char95{}emitter\char95{}uart} & 11 & 2 & 16 & 1 & 1 & 0 & 1 \\
\texttt{coretest} & 45 & 61 & 332 & 1 & 1 & 1 & 0 \\
\texttt{counter}\enspace {\scriptsize\sffamily\color{black!80} greycodes/iic-osic-tools} & 2 & 32 & 32 & 1 & 1 & 1 & 1 \\
\texttt{counter}\enspace {\scriptsize\sffamily\color{black!80} jjahnaviareddy/rtl-power-estimator} & 4 & 9 & 8 & 1 & 1 & 0 & 1 \\
\texttt{counter}\enspace {\scriptsize\sffamily\color{black!80} terostechnology/teroshdl-examples} & 2 & 32 & 32 & 1 & 1 & 1 & 0 \\
\raisebox{\dimexpr\ht\strutbox-\height\relax}{\shortstack[l]{\texttt{counter}\\{\scriptsize\sffamily\color{black!80} varunmadhavam/getting-started-with-zynq-7000}}} & 2 & 4 & 36 & 1 & 1 & 1 & 0 \\
\texttt{counter}\enspace {\scriptsize\sffamily\color{black!80} zubax/kulibin} & 19 & 18 & 32 & 1 & 1 & 1 & 0 \\
\texttt{counter}\enspace {\scriptsize\sffamily\color{black!80} caligari/open-fpga-verilog-tutorial} & 1 & 26 & 26 & 1 & 1 & 1 & 1 \\
\texttt{counter}\enspace {\scriptsize\sffamily\color{black!80} hreysenbach/opensource-fpga-catalogue} & 3 & 32 & 32 & 1 & 1 & 1 & 1 \\
\texttt{counter16} & 3 & 16 & 16 & 1 & 1 & 1 & 0 \\
\texttt{counter\char95{}100} & 3 & 7 & 35 & 1 & 1 & 1 & 0 \\
\texttt{Counters} & 2 & 10 & 18 & 1 & 1 & 1 & 0 \\
\texttt{Counters\char95{}4} & 2 & 16 & 20 & 1 & 1 & 1 & 0 \\
\texttt{cp\char95{}pi\char95{}if} & 10 & 24 & 58 & 1 & 1 & 1 & 1 \\
\texttt{CPU}\enspace {\scriptsize\sffamily\color{black!80} racerxdl/biggateboy} & 26 & 35 & 188 & 1 & 1 & 1 & 1 \\
\texttt{CPU}\enspace {\scriptsize\sffamily\color{black!80} racerxdl/riskow} & 67 & 176 & 409 & 1 & 1 & 1 & 1 \\
\texttt{cpu}\enspace {\scriptsize\sffamily\color{black!80} chznight/core\char95{}rv32i\char95{}5stage\char95{}pipelined} & 66 & 102 & 3,980 & 1 & 1 & 1 & 0 \\
\texttt{cpu}\enspace {\scriptsize\sffamily\color{black!80} freand76/digsim} & 13 & 25 & 112 & 1 & 1 & 1 & 0 \\
\texttt{CPU\char95{}ALU} & 13 & 8 & 0 & 1 & 1 & 1 & 0 \\
\texttt{CPU\char95{}TOP} & 2 & 1 & 34 & 1 & 1 & 1 & 0 \\
\texttt{cpu\char95{}top} & 35 & 305 & 1,788 & 1 & 1 & 1 & 0 \\
\texttt{cpugpio} & 64 & 74 & 361 & 1 & 1 & 1 & 1 \\
\texttt{cpuops} & 71 & 38 & 235 & 1 & 1 & 1 & 1 \\
\texttt{cr\char95{}lz77\char95{}comp\char95{}regs\char95{}flops} & 46 & 269 & 269 & 1 & 1 & 1 & 0 \\
\texttt{crc16\char95{}16b} & 19 & 16 & 16 & 1 & 1 & 1 & 1 \\
\texttt{CRC32\char95{}D24} & 56 & 32 & 0 & 1 & 1 & 1 & 1 \\
\texttt{CRC32\char95{}D40} & 72 & 32 & 0 & 1 & 1 & 1 & 1 \\
\texttt{CRC32\char95{}D48} & 80 & 32 & 0 & 1 & 1 & 1 & 1 \\
\texttt{CRC32\char95{}D56} & 88 & 32 & 0 & 1 & 1 & 1 & 1 \\
\texttt{crc32\char95{}d8} & 12 & 64 & 32 & 1 & 1 & 1 & 0 \\
\texttt{crc\char95{}32} & 35 & 33 & 33 & 1 & 1 & 1 & 1 \\
\texttt{crossmul} & 32 & 48 & 0 & 1 & 1 & 1 & 0 \\
\texttt{crypto\char95{}core} & 72 & 110 & 2,044 & 1 & 1 & 1 & 0 \\
\bottomrule\end{tabular*}
\par

\newpage
\par\medskip\noindent \textbf{Table~\thetable\ (continued).} Pre-synthesis RTL statistics and platform coverage.\par\smallskip
\catalogheader
\texttt{CryptV} & 139 & 256 & 0 & 1 & 1 & 1 & 1 \\
\texttt{cscore} & 10 & 32 & 68 & 1 & 1 & 1 & 0 \\
\texttt{csr\char95{}unit\char95{}pipeline\char95{}adapter} & 173 & 257 & 193 & 1 & 1 & 1 & 1 \\
\texttt{ctrl\char95{}endp} & 19 & 116 & 56 & 1 & 1 & 1 & 0 \\
\texttt{custom\char95{}FPGA\char95{}door\char95{}lock} & 19 & 83 & 84 & 1 & 1 & 1 & 0 \\
\texttt{cxl\char95{}ucie\char95{}bridge} & 140 & 136 & 5,096 & 1 & 1 & 1 & 1 \\
\texttt{D\char95{}Cache} & 122 & 198 & 438 & 1 & 0 & 0 & 0 \\
\texttt{D\char95{}cache} & 133 & 131 & 7,811 & 1 & 1 & 1 & 0 \\
\texttt{daala\char95{}idct4\char95{}stream\char95{}v1\char95{}0} & 69 & 67 & 1,102 & 1 & 1 & 1 & 0 \\
\texttt{dadda\char95{}multiplier\char95{}64bit} & 128 & 128 & 0 & 1 & 1 & 1 & 0 \\
\texttt{data\char95{}acquis\char95{}controller\char95{}X99} & 6 & 12 & 0 & 1 & 1 & 1 & 0 \\
\texttt{data\char95{}xdomain} & 35 & 33 & 101 & 1 & 1 & 1 & 1 \\
\texttt{datapath}\enspace {\scriptsize\sffamily\color{black!80} engrbilal992/veriforge} & 2 & 32 & 32 & 1 & 1 & 1 & 0 \\
\texttt{datapath}\enspace {\scriptsize\sffamily\color{black!80} minjaekim09/16bit-alu-datapath} & 37 & 37 & 20 & 1 & 1 & 1 & 1 \\
\texttt{day01\char95{}part1} & 36 & 40 & 73 & 1 & 1 & 1 & 0 \\
\texttt{day01\char95{}part2} & 36 & 40 & 73 & 1 & 1 & 1 & 0 \\
\texttt{dbg\char95{}bridge}\enspace {\scriptsize\sffamily\color{black!80} ultraembedded/core\char95{}dbg\char95{}bridge} & 85 & 167 & 370 & 1 & 1 & 1 & 0 \\
\texttt{dbg\char95{}bridge}\enspace {\scriptsize\sffamily\color{black!80} ultraembedded/fpgamp} & 53 & 167 & 242 & 1 & 1 & 1 & 1 \\
\texttt{dbManager} & 2 & 1 & 29 & 1 & 1 & 1 & 0 \\
\texttt{dc\char95{}fifo} & 38 & 34 & 72 & 1 & 1 & 1 & 0 \\
\texttt{dcache}\enspace {\scriptsize\sffamily\color{black!80} ZipCPU/zipcpu} & 112 & 113 & 381 & 1 & 1 & 1 & 0 \\
\texttt{dcache}\enspace {\scriptsize\sffamily\color{black!80} sushmasai1704-web/riscv\char95{}pipeline\char95{}cpu} & 197 & 199 & 2,730 & 1 & 1 & 1 & 1 \\
\texttt{dcm\char95{}controller} & 516 & 3 & 67 & 0 & 1 & 1 & 0 \\
\texttt{dct\char95{}1d} & 11 & 11 & 88 & 1 & 1 & 1 & 0 \\
\texttt{dct\char95{}top} & 11 & 12 & 215 & 1 & 1 & 0 & 0 \\
\texttt{dctub} & 17 & 96 & 664 & 1 & 1 & 1 & 0 \\
\texttt{ddr3\char95{}axi} & 171 & 113 & 697 & 1 & 1 & 0 & 1 \\
\texttt{ddr3\char95{}axi\char95{}pmem\char95{}fifo} & 12 & 10 & 7 & 1 & 1 & 1 & 1 \\
\texttt{debounce\char95{}multi} & 10 & 8 & 88 & 1 & 1 & 1 & 0 \\
\texttt{debouncer}\enspace {\scriptsize\sffamily\color{black!80} guimilan/ula\char95{}labsd} & 3 & 1 & 16 & 1 & 1 & 1 & 1 \\
\texttt{debouncer}\enspace {\scriptsize\sffamily\color{black!80} jjchico/verilog-examples} & 2 & 1 & 17 & 1 & 1 & 1 & 1 \\
\texttt{debouncer}\enspace {\scriptsize\sffamily\color{black!80} parallel-systems-lab/hardware-dll-part-2} & 2 & 1 & 23 & 1 & 1 & 1 & 0 \\
\texttt{debug\char95{}display} & 256 & 27 & 104 & 1 & 1 & 1 & 1 \\
\texttt{DebugTransportModuleJtagTap} & 40 & 42 & 314 & 1 & 1 & 1 & 1 \\
\texttt{decimal} & 18 & 5 & 58 & 1 & 1 & 1 & 1 \\
\texttt{decision\char95{}emitter} & 102 & 12 & 125 & 1 & 1 & 1 & 0 \\
\texttt{decode\char95{}stage} & 160 & 278 & 87 & 1 & 1 & 1 & 0 \\
\texttt{decoder} & 18 & 29 & 0 & 1 & 1 & 1 & 0 \\
\texttt{decryption\char95{}top} & 62 & 28 & 1,070 & 1 & 1 & 1 & 1 \\
\texttt{dedup\char95{}ingress\char95{}sta\char95{}harness} & 307 & 400 & 1,100 & 1 & 1 & 1 & 0 \\
\texttt{demo\char95{}src} & 4 & 566 & 627 & 1 & 1 & 1 & 1 \\
\texttt{demo\char95{}top} & 13 & 12 & 102 & 1 & 1 & 1 & 1 \\
\texttt{denise\char95{}bitplane\char95{}shifter}\enspace {\scriptsize\sffamily\color{black!80} harbaum/nanomig} & 82 & 1 & 136 & 1 & 1 & 1 & 0 \\
\texttt{denise\char95{}bitplane\char95{}shifter}\enspace {\scriptsize\sffamily\color{black!80} rkrajnc/minimig-mist} & 81 & 1 & 136 & 1 & 1 & 1 & 0 \\
\texttt{denise\char95{}sprites\char95{}shifter} & 96 & 3 & 269 & 1 & 1 & 1 & 0 \\
\texttt{des} & 129 & 64 & 512 & 1 & 1 & 1 & 1 \\
\texttt{device} & 2 & 1 & 37 & 1 & 1 & 1 & 1 \\
\texttt{dial\char95{}rotator} & 11 & 24 & 31 & 1 & 1 & 1 & 0 \\
\texttt{digital\char95{}clock\char95{}advanced} & 7 & 13 & 193 & 1 & 1 & 1 & 0 \\
\texttt{digital\char95{}pll\char95{}controller} & 8 & 26 & 23 & 1 & 1 & 1 & 1 \\
\texttt{DigitalPort} & 37 & 64 & 64 & 1 & 1 & 1 & 1 \\
\texttt{DiscreteCosineTransform} & 1,024 & 1,024 & 0 & 1 & 0 & 0 & 0 \\
\texttt{disp\char95{}mix} & 621 & 24 & 0 & 1 & 1 & 1 & 1 \\
\texttt{disp\char95{}rom} & 45 & 8 & 8 & 1 & 1 & 1 & 1 \\
\texttt{disp\char95{}top} & 589 & 27 & 1,240 & 1 & 1 & 1 & 0 \\
\texttt{display} & 6 & 5 & 44 & 1 & 1 & 1 & 1 \\
\texttt{div}\enspace {\scriptsize\sffamily\color{black!80} zipcpu/xulalx25soc} & 68 & 39 & 142 & 1 & 1 & 1 & 0 \\
\texttt{div}\enspace {\scriptsize\sffamily\color{black!80} zipcpu/zipstormmx} & 68 & 39 & 142 & 1 & 1 & 1 & 1 \\
\bottomrule\end{tabular*}
\par

\newpage
\par\medskip\noindent \textbf{Table~\thetable\ (continued).} Pre-synthesis RTL statistics and platform coverage.\par\smallskip
\catalogheader
\texttt{div\char95{}18} & 38 & 20 & 178 & 1 & 1 & 1 & 0 \\
\texttt{div\char95{}4\char95{}14} & 38 & 20 & 169 & 1 & 1 & 1 & 0 \\
\texttt{div\char95{}pipelined} & 66 & 64 & 5,313 & 1 & 1 & 1 & 0 \\
\texttt{div\char95{}pipelined2} & 66 & 64 & 2,786 & 1 & 1 & 1 & 0 \\
\texttt{divfunc} & 67 & 65 & 0 & 1 & 1 & 1 & 1 \\
\texttt{divide\char95{}by\char95{}3} & 11 & 9 & 111 & 1 & 1 & 1 & 0 \\
\texttt{divider}\enspace {\scriptsize\sffamily\color{black!80} dawsonjon/chips-2.0} & 69 & 35 & 453 & 1 & 1 & 1 & 0 \\
\texttt{divider}\enspace {\scriptsize\sffamily\color{black!80} dawsonjon/fpu} & 69 & 35 & 453 & 1 & 1 & 1 & 0 \\
\texttt{divider}\enspace {\scriptsize\sffamily\color{black!80} lampro-mellon/caravel\char95{}fpu} & 71 & 39 & 96 & 1 & 1 & 1 & 0 \\
\texttt{divider}\enspace {\scriptsize\sffamily\color{black!80} mattvenn/frequency\char95{}counter} & 17 & 8 & 8 & 1 & 1 & 1 & 0 \\
\raisebox{\dimexpr\ht\strutbox-\height\relax}{\shortstack[l]{\texttt{divider}\\{\scriptsize\sffamily\color{black!80} samyak-shah34/8051-microcontroller-from-scratch}}} & 16 & 17 & 0 & 1 & 1 & 1 & 0 \\
\texttt{divider\char95{}unsigned} & 64 & 64 & 0 & 1 & 1 & 1 & 1 \\
\texttt{divider\char95{}unsigned\char95{}pipelined} & 66 & 64 & 128 & 1 & 1 & 1 & 0 \\
\texttt{divM} & 1 & 1 & 24 & 1 & 1 & 1 & 1 \\
\texttt{divSqrtRecFN\char95{}small} & 22 & 15 & 30 & 1 & 1 & 1 & 0 \\
\texttt{dm} & 42 & 32 & 0 & 1 & 1 & 1 & 1 \\
\texttt{DMA} & 59 & 27 & 86 & 1 & 1 & 1 & 1 \\
\texttt{dma} & 125 & 145 & 1,183 & 1 & 1 & 1 & 0 \\
\texttt{dma\char95{}engine} & 53 & 36 & 18 & 1 & 1 & 1 & 1 \\
\texttt{dma\char95{}if\char95{}axi}\enspace {\scriptsize\sffamily\color{black!80} alexforencich/verilog-pcie} & 285 & 450 & 1,838 & 1 & 0 & 0 & 0 \\
\texttt{dma\char95{}if\char95{}axi}\enspace {\scriptsize\sffamily\color{black!80} xniine/xc7k420t} & 285 & 448 & 1,818 & 1 & 0 & 1 & 0 \\
\texttt{dma\char95{}if\char95{}mux}\enspace {\scriptsize\sffamily\color{black!80} alexforencich/verilog-pcie} & 976 & 815 & 1,494 & 1 & 1 & 1 & 0 \\
\texttt{dma\char95{}if\char95{}mux}\enspace {\scriptsize\sffamily\color{black!80} cuijialang/verilog-pcie} & 976 & 815 & 1,078 & 1 & 1 & 1 & 1 \\
\texttt{dma\char95{}if\char95{}mux}\enspace {\scriptsize\sffamily\color{black!80} xniine/xc7k420t} & 976 & 815 & 1,490 & 1 & 1 & 1 & 1 \\
\texttt{dma\char95{}if\char95{}mux}\enspace {\scriptsize\sffamily\color{black!80} alex.forencich/verilog-pcie} & 902 & 766 & 1,070 & 1 & 1 & 1 & 0 \\
\texttt{dma\char95{}if\char95{}pcie\char95{}us} & 1,146 & 1,017 & 3,207 & 1 & 0 & 1 & 0 \\
\texttt{dmem\char95{}model} & 70 & 32 & 0 & 1 & 0 & 0 & 0 \\
\texttt{double\char95{}divider}\enspace {\scriptsize\sffamily\color{black!80} dawsonjon/chips-2.0} & 133 & 67 & 910 & 1 & 1 & 1 & 0 \\
\texttt{double\char95{}divider}\enspace {\scriptsize\sffamily\color{black!80} dawsonjon/fpu} & 133 & 67 & 910 & 1 & 1 & 1 & 0 \\
\texttt{double\char95{}multiplier}\enspace {\scriptsize\sffamily\color{black!80} dawsonjon/chips-2.0} & 133 & 67 & 575 & 1 & 1 & 1 & 0 \\
\texttt{double\char95{}multiplier}\enspace {\scriptsize\sffamily\color{black!80} dawsonjon/fpu} & 133 & 67 & 573 & 1 & 1 & 1 & 0 \\
\texttt{dozenal\char95{}alu} & 35 & 18 & 0 & 1 & 1 & 1 & 0 \\
\texttt{dp\char95{}ram\char95{}wrap} & 93 & 64 & 64 & 1 & 1 & 1 & 0 \\
\texttt{dpath\char95{}pn9} & 4 & 16 & 16 & 1 & 1 & 1 & 1 \\
\texttt{dpram\char95{}8x16\char95{}preload} & 47 & 17 & 21 & 1 & 1 & 1 & 0 \\
\texttt{Drain\char95{}Controller} & 19 & 33 & 191 & 1 & 1 & 1 & 0 \\
\texttt{draw\char95{}char} & 44 & 36 & 143 & 1 & 1 & 1 & 1 \\
\texttt{draw\char95{}triangle\char95{}fill} & 100 & 35 & 721 & 1 & 1 & 1 & 1 \\
\texttt{driver\char95{}sd} & 72 & 99 & 867 & 1 & 1 & 1 & 0 \\
\texttt{DRUMk\char95{}M\char95{}N\char95{}s} & 32 & 32 & 0 & 1 & 1 & 1 & 1 \\
\texttt{DSP} & 194 & 152 & 196 & 1 & 1 & 1 & 0 \\
\texttt{dsp\char95{}iq\char95{}mult} & 69 & 67 & 256 & 1 & 1 & 1 & 1 \\
\texttt{dsp\char95{}mult} & 37 & 35 & 128 & 1 & 1 & 1 & 1 \\
\texttt{DSP\char95{}top\char95{}ConfigMem} & 52 & 812 & 0 & 0 & 1 & 1 & 0 \\
\texttt{dual\char95{}ram} & 28 & 8 & 8 & 1 & 1 & 1 & 1 \\
\texttt{Dualport\char95{}RAM} & 16 & 4 & 4 & 1 & 1 & 1 & 0 \\
\texttt{Duplex} & 17 & 21 & 105 & 1 & 1 & 1 & 0 \\
\texttt{dut\char95{}top} & 3 & 33 & 58 & 1 & 1 & 1 & 0 \\
\texttt{eb\char95{}two\char95{}slot} & 20 & 18 & 35 & 1 & 1 & 1 & 1 \\
\texttt{edge\char95{}accel\char95{}pipe} & 355 & 788 & 320 & 0 & 0 & 1 & 0 \\
\texttt{edge\char95{}dcache\char95{}dirty\char95{}array} & 19 & 1 & 0 & 1 & 1 & 1 & 0 \\
\texttt{edge\char95{}fpu\char95{}fmac} & 129 & 44 & 561 & 1 & 1 & 1 & 0 \\
\texttt{edge\char95{}scalar\char95{}divrem} & 158 & 85 & 356 & 1 & 1 & 1 & 0 \\
\texttt{elevator\char95{}controller\char95{}top} & 9 & 5 & 129 & 1 & 1 & 1 & 0 \\
\texttt{elevator\char95{}top} & 23 & 7 & 66 & 1 & 1 & 1 & 0 \\
\texttt{elevatorcontroller} & 6 & 6 & 27 & 1 & 1 & 1 & 0 \\
\texttt{encoder\char95{}top\char95{}X99} & 6 & 14 & 0 & 1 & 1 & 1 & 0 \\
\texttt{entropy\char95{}monitor} & 57 & 33 & 295 & 1 & 1 & 1 & 1 \\
\bottomrule\end{tabular*}
\par

\newpage
\par\medskip\noindent \textbf{Table~\thetable\ (continued).} Pre-synthesis RTL statistics and platform coverage.\par\smallskip
\catalogheader
\texttt{envelope\char95{}follower\char95{}axis} & 88 & 76 & 283 & 1 & 1 & 1 & 0 \\
\texttt{eq\char95{}cascade} & 52 & 26 & 77 & 1 & 1 & 1 & 1 \\
\texttt{eth\char95{}mac\char95{}1g}\enspace {\scriptsize\sffamily\color{black!80} cjhonlyone/picorv32\char95{}xilinx} & 229 & 140 & 178 & 1 & 1 & 1 & 1 \\
\texttt{eth\char95{}mac\char95{}1g}\enspace {\scriptsize\sffamily\color{black!80} hdlguy/arty\char95{}mac\char95{}test} & 229 & 140 & 176 & 1 & 1 & 1 & 0 \\
\texttt{eth\char95{}mac\char95{}mii} & 28 & 27 & 196 & 1 & 1 & 1 & 0 \\
\texttt{eth\char95{}packet\char95{}buffer} & 14 & 11 & 151 & 1 & 1 & 1 & 1 \\
\texttt{eth\char95{}rx\char95{}gateway\char95{}core} & 7 & 12 & 189 & 1 & 1 & 1 & 1 \\
\texttt{eth\char95{}rx\char95{}path} & 5 & 11 & 38 & 1 & 1 & 1 & 1 \\
\texttt{ethernet} & 70 & 66 & 734 & 1 & 1 & 1 & 1 \\
\texttt{EXECUTE} & 219 & 129 & 0 & 1 & 1 & 1 & 0 \\
\texttt{extension} & 130 & 32 & 32 & 1 & 1 & 1 & 1 \\
\texttt{f1\char95{}reaction\char95{}timer} & 4 & 16 & 92 & 1 & 1 & 1 & 1 \\
\texttt{f\char95{}mul\char95{}add} & 206 & 84 & 2,363 & 1 & 1 & 1 & 0 \\
\texttt{fake\char95{}icache} & 34 & 32 & 1,344 & 1 & 1 & 1 & 0 \\
\texttt{fake\char95{}phy} & 641 & 640 & 640 & 0 & 0 & 1 & 0 \\
\texttt{fazyrv\char95{}top} & 69 & 106 & 386 & 1 & 1 & 1 & 1 \\
\texttt{FCore} & 2 & 6 & 73 & 1 & 1 & 1 & 1 \\
\texttt{fdiv\char95{}newton} & 70 & 65 & 311 & 1 & 1 & 1 & 1 \\
\texttt{fetch}\enspace {\scriptsize\sffamily\color{black!80} adithyasunil26/riscvy} & 68 & 96 & 64 & 1 & 1 & 1 & 1 \\
\texttt{fetch}\enspace {\scriptsize\sffamily\color{black!80} adithyasunil26/y86-64-processor} & 65 & 147 & 147 & 1 & 1 & 1 & 1 \\
\texttt{fft\char95{}addr\char95{}gen} & 13 & 29 & 0 & 1 & 1 & 1 & 1 \\
\texttt{fft\char95{}butterfly} & 128 & 96 & 0 & 1 & 1 & 1 & 1 \\
\texttt{fft\char95{}top} & 36 & 34 & 427 & 1 & 1 & 1 & 1 \\
\texttt{FIFO}\enspace {\scriptsize\sffamily\color{black!80} code-xee/fpga-rtl-library} & 36 & 34 & 195 & 1 & 1 & 1 & 0 \\
\texttt{FIFO}\enspace {\scriptsize\sffamily\color{black!80} emilstekcor/generatedhdl} & 14 & 10 & 40 & 1 & 1 & 1 & 0 \\
\raisebox{\dimexpr\ht\strutbox-\height\relax}{\shortstack[l]{\texttt{FIFO}\\{\scriptsize\sffamily\color{black!80} tharinduhimantha/minimal-network-switch-verilog-}\\{\scriptsize\sffamily\color{black!80} implementation}}} & 14 & 13 & 18 & 1 & 1 & 1 & 1 \\
\texttt{fifo}\enspace {\scriptsize\sffamily\color{black!80} 10-tux/sync-fifo} & 12 & 10 & 149 & 1 & 1 & 1 & 1 \\
\texttt{fifo}\enspace {\scriptsize\sffamily\color{black!80} aanandi2004/fifo-buffers} & 12 & 12 & 149 & 1 & 1 & 1 & 0 \\
\texttt{fifo}\enspace {\scriptsize\sffamily\color{black!80} adam140701/fifo\char95{}verification-systemverilog} & 12 & 10 & 149 & 1 & 1 & 1 & 0 \\
\texttt{fifo}\enspace {\scriptsize\sffamily\color{black!80} astrollo/sva-rtl-transpiler} & 20 & 24 & 10 & 1 & 1 & 1 & 1 \\
\texttt{fifo}\enspace {\scriptsize\sffamily\color{black!80} benreynwar/cosa} & 12 & 10 & 72 & 1 & 1 & 1 & 0 \\
\texttt{fifo}\enspace {\scriptsize\sffamily\color{black!80} estanislaocrivos/hdl-libraries} & 12 & 10 & 138 & 1 & 1 & 1 & 1 \\
\texttt{fifo}\enspace {\scriptsize\sffamily\color{black!80} hsphoenix/ustc-cod-lab-2022} & 8 & 13 & 52 & 1 & 1 & 1 & 1 \\
\texttt{fifo}\enspace {\scriptsize\sffamily\color{black!80} m-orozco/chip-design-portfolio} & 12 & 10 & 146 & 1 & 1 & 1 & 1 \\
\texttt{fifo}\enspace {\scriptsize\sffamily\color{black!80} ptracton/uart\char95{}echo} & 38 & 34 & 10 & 1 & 1 & 1 & 1 \\
\texttt{fifo}\enspace {\scriptsize\sffamily\color{black!80} rithik-sandron0103/fifo} & 12 & 10 & 18 & 1 & 1 & 1 & 0 \\
\texttt{fifo}\enspace {\scriptsize\sffamily\color{black!80} salim029/verilog-rtl-projects} & 12 & 10 & 82 & 1 & 1 & 1 & 0 \\
\texttt{fifo}\enspace {\scriptsize\sffamily\color{black!80} spandanbs/synchronous-fifo-rtl-verification} & 12 & 10 & 151 & 1 & 1 & 1 & 0 \\
\texttt{fifo}\enspace {\scriptsize\sffamily\color{black!80} squared-studio/common} & 12 & 11 & 138 & 1 & 1 & 1 & 0 \\
\texttt{fifo}\enspace {\scriptsize\sffamily\color{black!80} yosyshq/yosys} & 12 & 17 & 33 & 1 & 1 & 1 & 0 \\
\texttt{fifo\char95{}4l} & 12 & 10 & 14 & 1 & 1 & 1 & 1 \\
\texttt{fifo\char95{}address\char95{}gray} & 6 & 11 & 43 & 1 & 1 & 1 & 1 \\
\texttt{fifo\char95{}by\char95{}sram} & 12 & 32 & 127 & 1 & 1 & 1 & 0 \\
\texttt{fifo\char95{}mem}\enspace {\scriptsize\sffamily\color{black!80} adiverma231/async-fifo-cdc} & 43 & 32 & 32 & 1 & 1 & 1 & 1 \\
\texttt{fifo\char95{}mem}\enspace {\scriptsize\sffamily\color{black!80} mciepluc/cocotb-coverage} & 12 & 13 & 12 & 1 & 1 & 1 & 0 \\
\texttt{fifo\char95{}rx} & 36 & 39 & 557 & 1 & 1 & 1 & 1 \\
\texttt{fifo\char95{}sync}\enspace {\scriptsize\sffamily\color{black!80} mamemame777/axispi\char95{}base} & 12 & 19 & 19 & 1 & 1 & 1 & 1 \\
\texttt{fifo\char95{}sync}\enspace {\scriptsize\sffamily\color{black!80} rushiwade/fifo-verification-using-assertion-} & 12 & 19 & 151 & 1 & 1 & 1 & 0 \\
\texttt{fifo\char95{}top} & 12 & 10 & 21 & 1 & 1 & 1 & 1 \\
\texttt{fifo\char95{}v2} & 69 & 103 & 105 & 1 & 0 & 1 & 0 \\
\texttt{fifomem} & 21 & 8 & 0 & 1 & 1 & 1 & 0 \\
\texttt{figaro} & 44 & 32 & 94 & 1 & 1 & 1 & 0 \\
\texttt{figaro\char95{}core} & 28 & 33 & 94 & 1 & 1 & 1 & 0 \\
\texttt{figaro\char95{}fpga} & 1 & 5 & 138 & 1 & 1 & 1 & 0 \\
\texttt{fill\char95{}unit} & 170 & 855 & 137 & 1 & 1 & 1 & 0 \\
\texttt{filter} & 128 & 16 & 64 & 1 & 1 & 1 & 1 \\
\texttt{Filter\char95{}Controller} & 61 & 281 & 70 & 1 & 1 & 1 & 1 \\
\bottomrule\end{tabular*}
\par

\newpage
\par\medskip\noindent \textbf{Table~\thetable\ (continued).} Pre-synthesis RTL statistics and platform coverage.\par\smallskip
\catalogheader
\texttt{fir\char95{}axi2} & 57 & 41 & 246 & 1 & 1 & 1 & 0 \\
\texttt{FIR\char95{}Filter} & 18 & 32 & 192 & 1 & 1 & 1 & 0 \\
\texttt{fir\char95{}filter}\enspace {\scriptsize\sffamily\color{black!80} di-nesh-design/fir\char95{}filter} & 10 & 24 & 88 & 1 & 1 & 1 & 0 \\
\texttt{fir\char95{}filter}\enspace {\scriptsize\sffamily\color{black!80} tomer-harari/fir-core} & 20 & 18 & 1,140 & 1 & 1 & 1 & 0 \\
\texttt{fixed\char95{}point\char95{}subtractor} & 64 & 32 & 0 & 1 & 1 & 1 & 0 \\
\texttt{FizzBuzz} & 1 & 18 & 34 & 1 & 1 & 1 & 1 \\
\texttt{flash\char95{}spi}\enspace {\scriptsize\sffamily\color{black!80} fossi-foundation/ef\char95{}usb\char95{}cdc} & 44 & 19 & 90 & 1 & 1 & 1 & 1 \\
\texttt{flash\char95{}spi}\enspace {\scriptsize\sffamily\color{black!80} mbalestrini/tt06\char95{}usb\char95{}cdc\char95{}devices} & 44 & 19 & 90 & 1 & 1 & 1 & 0 \\
\texttt{flash\char95{}top} & 49 & 85 & 336 & 1 & 0 & 1 & 0 \\
\texttt{flashcache} & 81 & 102 & 189 & 1 & 0 & 1 & 0 \\
\texttt{flasher} & 3 & 5 & 24 & 1 & 1 & 1 & 1 \\
\texttt{floppy}\enspace {\scriptsize\sffamily\color{black!80} alfikpl/ao486} & 123 & 102 & 717 & 1 & 1 & 1 & 0 \\
\texttt{floppy}\enspace {\scriptsize\sffamily\color{black!80} teiram/pcxt\char95{}demistify} & 78 & 37 & 567 & 1 & 1 & 1 & 0 \\
\texttt{fm\char95{}frequency\char95{}word} & 27 & 32 & 69 & 1 & 1 & 1 & 1 \\
\texttt{fm\char95{}nco8} & 34 & 40 & 40 & 1 & 1 & 1 & 1 \\
\texttt{fmul\char95{}mul} & 64 & 124 & 0 & 1 & 1 & 1 & 1 \\
\texttt{fnd\char95{}controller} & 11 & 12 & 36 & 1 & 1 & 1 & 0 \\
\texttt{football\char95{}scoreboard\char95{}top} & 9 & 44 & 71 & 1 & 1 & 1 & 1 \\
\texttt{fourbitcounter} & 3 & 4 & 37 & 1 & 1 & 1 & 1 \\
\texttt{fp8\char95{}multiplier} & 17 & 16 & 0 & 1 & 1 & 1 & 0 \\
\texttt{fp\char95{}add\char95{}sub} & 68 & 32 & 0 & 1 & 1 & 1 & 1 \\
\texttt{fp\char95{}add\char95{}sub\char95{}top} & 65 & 32 & 0 & 1 & 1 & 1 & 1 \\
\texttt{fp\char95{}add\char95{}sub\char95{}top\char95{}2} & 67 & 32 & 188 & 1 & 1 & 1 & 1 \\
\texttt{fp\char95{}add\char95{}sub\char95{}top\char95{}2stage} & 67 & 32 & 123 & 1 & 1 & 1 & 1 \\
\texttt{fp\char95{}align} & 64 & 58 & 0 & 1 & 1 & 1 & 1 \\
\texttt{fp\char95{}multiplier} & 32 & 32 & 0 & 1 & 1 & 1 & 1 \\
\texttt{fp\char95{}multiplier\char95{}2\char95{}stage\char95{}pipeline} & 66 & 32 & 97 & 1 & 1 & 1 & 0 \\
\texttt{fp\char95{}multiplier\char95{}3\char95{}stage\char95{}pipeline} & 66 & 32 & 133 & 1 & 1 & 1 & 1 \\
\texttt{fp\char95{}multiplier\char95{}nonpipeline} & 64 & 32 & 0 & 1 & 1 & 1 & 1 \\
\texttt{FPGA\char95{}Dog\char95{}Feeder} & 12 & 21 & 404 & 1 & 1 & 1 & 0 \\
\texttt{fpga\char95{}top} & 9 & 5 & 637 & 1 & 1 & 1 & 0 \\
\texttt{fpu\char95{}dp\char95{}add} & 131 & 65 & 528 & 1 & 1 & 1 & 1 \\
\texttt{fpu\char95{}dp\char95{}div} & 131 & 65 & 908 & 1 & 1 & 1 & 1 \\
\texttt{fpu\char95{}dp\char95{}mul} & 131 & 65 & 571 & 1 & 1 & 1 & 1 \\
\texttt{fpu\char95{}dp\char95{}top} & 135 & 65 & 2,007 & 1 & 1 & 1 & 0 \\
\texttt{fpu\char95{}sp\char95{}add} & 67 & 33 & 275 & 1 & 1 & 1 & 1 \\
\texttt{fpu\char95{}sp\char95{}div} & 67 & 33 & 451 & 1 & 1 & 1 & 1 \\
\texttt{fpu\char95{}sp\char95{}f2i} & 35 & 33 & 142 & 1 & 1 & 1 & 1 \\
\texttt{fpu\char95{}sp\char95{}i2f} & 35 & 33 & 176 & 1 & 1 & 1 & 1 \\
\texttt{fpu\char95{}sp\char95{}mul} & 67 & 33 & 289 & 1 & 1 & 1 & 1 \\
\texttt{fpu\char95{}sp\char95{}top} & 71 & 33 & 1,333 & 1 & 1 & 1 & 1 \\
\texttt{fpu\char95{}top}\enspace {\scriptsize\sffamily\color{black!80} dineshannayya/fpu} & 135 & 65 & 3,022 & 1 & 1 & 1 & 1 \\
\texttt{fpu\char95{}top}\enspace {\scriptsize\sffamily\color{black!80} ntue2719-commits/fpu32-ieee754-lite} & 66 & 32 & 0 & 1 & 1 & 1 & 1 \\
\texttt{frac\char95{}mem\char95{}256\char95{}preload} & 70 & 33 & 38 & 1 & 1 & 1 & 0 \\
\texttt{frame\char95{}commit\char95{}lock} & 42 & 37 & 119 & 1 & 1 & 1 & 0 \\
\texttt{frame\char95{}latency} & 7 & 356 & 578 & 1 & 1 & 1 & 0 \\
\texttt{frame\char95{}reasm} & 14 & 216 & 648 & 1 & 1 & 1 & 0 \\
\texttt{frame\char95{}rx} & 12 & 514 & 1,068 & 1 & 1 & 1 & 0 \\
\texttt{freq\char95{}multi\char95{}count} & 12 & 34 & 174 & 1 & 1 & 1 & 1 \\
\texttt{FreqDivider} & 2 & 1 & 33 & 1 & 1 & 1 & 0 \\
\texttt{frequency\char95{}counter} & 16 & 16 & 54 & 1 & 1 & 1 & 0 \\
\texttt{FSM} & 23 & 18 & 35 & 1 & 1 & 1 & 1 \\
\texttt{fsm} & 34 & 34 & 26 & 1 & 1 & 1 & 1 \\
\texttt{fsm\char95{}bolme\char95{}islemi} & 11 & 5 & 20 & 1 & 0 & 1 & 0 \\
\texttt{FSM\char95{}top} & 21 & 18 & 27 & 1 & 1 & 1 & 0 \\
\texttt{FSM\char95{}TOP\char95{}LEVEL} & 7 & 5 & 28 & 1 & 1 & 1 & 1 \\
\texttt{fsqrt\char95{}newton} & 38 & 65 & 272 & 1 & 1 & 1 & 1 \\
\texttt{ft\char95{}fifo\char95{}interface} & 18 & 81 & 480 & 1 & 0 & 1 & 0 \\
\bottomrule\end{tabular*}
\par

\newpage
\par\medskip\noindent \textbf{Table~\thetable\ (continued).} Pre-synthesis RTL statistics and platform coverage.\par\smallskip
\catalogheader
\texttt{ftdi\char95{}bridge} & 94 & 178 & 1,232 & 1 & 1 & 1 & 1 \\
\texttt{furuta\char95{}lqr\char95{}ctrl} & 163 & 17 & 352 & 1 & 1 & 1 & 0 \\
\texttt{fused\char95{}multiply} & 101 & 37 & 0 & 1 & 1 & 1 & 0 \\
\texttt{Game\char95{}controller} & 24 & 6 & 286 & 1 & 1 & 1 & 1 \\
\texttt{GameEngine} & 35 & 13 & 60 & 1 & 1 & 1 & 1 \\
\texttt{gamepad\char95{}pmod\char95{}dual} & 5 & 26 & 56 & 1 & 1 & 1 & 0 \\
\raisebox{\dimexpr\ht\strutbox-\height\relax}{\shortstack[l]{\texttt{gamepad\char95{}pmod\char95{}single}\\{\scriptsize\sffamily\color{black!80} kul-tt2026/ttsky-group05-tamagotthis}}} & 5 & 13 & 32 & 1 & 1 & 1 & 0 \\
\texttt{gamepad\char95{}pmod\char95{}single}\enspace {\scriptsize\sffamily\color{black!80} venusjoel/ja-achtung-full} & 5 & 13 & 37 & 1 & 1 & 1 & 0 \\
\texttt{gamma\char95{}lut} & 36 & 16 & 1 & 1 & 1 & 1 & 0 \\
\texttt{Gateway} & 78 & 42 & 18 & 1 & 1 & 1 & 1 \\
\texttt{gba\char95{}cpu} & 72 & 104 & 1,233 & 1 & 1 & 1 & 1 \\
\texttt{gcd}\enspace {\scriptsize\sffamily\color{black!80} mflowgen/mflowgen} & 36 & 18 & 34 & 1 & 1 & 1 & 0 \\
\texttt{gcd}\enspace {\scriptsize\sffamily\color{black!80} ucb-bar/hammer} & 36 & 18 & 34 & 1 & 1 & 1 & 1 \\
\texttt{gemmm2s\char95{}v2} & 66 & 40 & 115 & 1 & 1 & 1 & 1 \\
\texttt{gemmm2s\char95{}wrapper} & 95 & 78 & 323 & 1 & 1 & 1 & 1 \\
\texttt{gen\char95{}uart\char95{}ay\char95{}31015}\enspace {\scriptsize\sffamily\color{black!80} gyurco/apple2efpga} & 21 & 15 & 81 & 1 & 1 & 1 & 1 \\
\texttt{gen\char95{}uart\char95{}ay\char95{}31015}\enspace {\scriptsize\sffamily\color{black!80} mistle-dev/c64nano} & 21 & 15 & 81 & 1 & 1 & 1 & 0 \\
\texttt{gen\char95{}uart\char95{}mc\char95{}6850}\enspace {\scriptsize\sffamily\color{black!80} gyurco/apple2efpga} & 18 & 11 & 88 & 1 & 1 & 1 & 1 \\
\texttt{gen\char95{}uart\char95{}mc\char95{}6850}\enspace {\scriptsize\sffamily\color{black!80} teiram/coco2-fpga} & 18 & 11 & 88 & 1 & 1 & 1 & 1 \\
\texttt{gen\char95{}uart\char95{}mos\char95{}6551}\enspace {\scriptsize\sffamily\color{black!80} gyurco/mistery} & 19 & 12 & 115 & 1 & 1 & 1 & 1 \\
\texttt{gen\char95{}uart\char95{}mos\char95{}6551}\enspace {\scriptsize\sffamily\color{black!80} mist-devel/ht1080z} & 19 & 12 & 115 & 1 & 1 & 1 & 0 \\
\texttt{gen\char95{}uart\char95{}mos\char95{}6551}\enspace {\scriptsize\sffamily\color{black!80} vossstef/tang\char95{}nano\char95{}20k\char95{}c64} & 19 & 12 & 115 & 1 & 1 & 1 & 0 \\
\texttt{gen\char95{}uart\char95{}tr\char95{}1602}\enspace {\scriptsize\sffamily\color{black!80} teiram/beeb} & 21 & 15 & 81 & 1 & 1 & 1 & 1 \\
\texttt{gen\char95{}uart\char95{}tr\char95{}1602}\enspace {\scriptsize\sffamily\color{black!80} vossstef/tang\char95{}nano\char95{}20k\char95{}c64} & 21 & 15 & 81 & 1 & 1 & 1 & 0 \\
\texttt{Generator} & 395 & 32 & 249 & 1 & 1 & 1 & 0 \\
\texttt{genuctrl} & 2 & 4 & 21 & 1 & 0 & 0 & 1 \\
\texttt{GF\char95{}SRAM\char95{}top\char95{}ConfigMem} & 52 & 516 & 0 & 1 & 1 & 1 & 0 \\
\texttt{gift} & 44 & 32 & 530 & 1 & 1 & 1 & 0 \\
\texttt{gift\char95{}core} & 260 & 129 & 272 & 1 & 1 & 1 & 0 \\
\texttt{glb6551} & 32 & 69 & 94 & 1 & 1 & 1 & 1 \\
\texttt{global\char95{}buffer} & 19 & 8 & 2,056 & 1 & 1 & 1 & 1 \\
\texttt{gmii\char95{}rx\char95{}mac} & 12 & 13 & 64 & 1 & 1 & 1 & 0 \\
\texttt{gold\char95{}adder} & 128 & 64 & 0 & 1 & 1 & 1 & 0 \\
\texttt{gold\char95{}multiplier} & 128 & 128 & 0 & 1 & 1 & 1 & 0 \\
\texttt{gold\char95{}multiply\char95{}adder} & 256 & 128 & 0 & 1 & 1 & 1 & 0 \\
\texttt{gold\char95{}multiply\char95{}adder\char95{}pipelined} & 258 & 128 & 512 & 1 & 1 & 1 & 0 \\
\texttt{gpio\char95{}accelerator\char95{}mux} & 100 & 101 & 0 & 1 & 1 & 1 & 1 \\
\texttt{grain128a} & 6 & 2 & 267 & 1 & 1 & 1 & 1 \\
\texttt{graphic\char95{}interface} & 1 & 29 & 64 & 1 & 1 & 1 & 0 \\
\raisebox{\dimexpr\ht\strutbox-\height\relax}{\shortstack[l]{\texttt{gtx\char95{}debug\char95{}reporter}\\{\scriptsize\sffamily\color{black!80} adilsondias-engineer/32-10gbe-open}}} & 6 & 1 & 239 & 1 & 1 & 1 & 1 \\
\raisebox{\dimexpr\ht\strutbox-\height\relax}{\shortstack[l]{\texttt{gtx\char95{}debug\char95{}reporter}\\{\scriptsize\sffamily\color{black!80} adilsondias-engineer/33-fpga-10gbe-phy-custom}}} & 235 & 1 & 2,468 & 1 & 1 & 1 & 1 \\
\raisebox{\dimexpr\ht\strutbox-\height\relax}{\shortstack[l]{\texttt{gtx\char95{}debug\char95{}reporter}\\{\scriptsize\sffamily\color{black!80} adilsondias-engineer/38-fpga-order-book-10gbe}}} & 496 & 1 & 2,672 & 1 & 1 & 1 & 1 \\
\texttt{hack\char95{}soc} & 46 & 29 & 485 & 1 & 1 & 1 & 1 \\
\texttt{hadamard\char95{}pair\char95{}traversal} & 11 & 11 & 10 & 1 & 1 & 1 & 0 \\
\texttt{hadamard\char95{}pair\char95{}writeback\char95{}step} & 560 & 561 & 0 & 1 & 1 & 1 & 0 \\
\texttt{handshake\char95{}sync} & 37 & 34 & 72 & 1 & 1 & 1 & 1 \\
\texttt{handshake\char95{}top} & 10 & 8 & 24 & 1 & 1 & 0 & 0 \\
\texttt{Hash\char95{}ti} & 571 & 257 & 2,703 & 1 & 1 & 1 & 1 \\
\texttt{hbridge} & 132 & 4 & 135 & 1 & 0 & 1 & 0 \\
\texttt{hdmigethmode} & 4 & 64 & 323 & 1 & 1 & 1 & 0 \\
\texttt{hdmigetvmode} & 5 & 64 & 329 & 1 & 1 & 1 & 0 \\
\texttt{header\char95{}gen} & 26 & 11 & 145 & 1 & 1 & 1 & 0 \\
\texttt{hello\char95{}channel} & 36 & 35 & 80 & 1 & 1 & 1 & 0 \\
\texttt{heterocore\char95{}top} & 23 & 116 & 120 & 1 & 1 & 1 & 1 \\
\texttt{hex} & 20 & 5 & 58 & 1 & 1 & 1 & 1 \\
\bottomrule\end{tabular*}
\par

\newpage
\par\medskip\noindent \textbf{Table~\thetable\ (continued).} Pre-synthesis RTL statistics and platform coverage.\par\smallskip
\catalogheader
\texttt{hex2bcd} & 16 & 16 & 0 & 1 & 1 & 1 & 0 \\
\texttt{hexdisp} & 32 & 56 & 0 & 1 & 1 & 1 & 0 \\
\texttt{Hist\char95{}Eq} & 34 & 8 & 0 & 1 & 1 & 1 & 1 \\
\texttt{Histogram\char95{}Generator} & 533 & 46 & 53 & 1 & 1 & 1 & 1 \\
\texttt{holdbuffer} & 16 & 13 & 24 & 1 & 1 & 1 & 1 \\
\texttt{holoso\char95{}idivs} & 91 & 91 & 4,343 & 1 & 0 & 1 & 0 \\
\texttt{holoso\char95{}imuls} & 91 & 46 & 135 & 1 & 1 & 1 & 1 \\
\texttt{hu\char95{}config\char95{}regs} & 67 & 170 & 169 & 1 & 1 & 1 & 0 \\
\texttt{hub\char95{}core} & 68 & 33 & 72 & 1 & 1 & 1 & 0 \\
\texttt{i2c} & 69 & 38 & 143 & 1 & 1 & 1 & 0 \\
\texttt{I2C\char95{}AXI\char95{}MASTER\char95{}v1\char95{}0} & 59 & 45 & 170 & 1 & 1 & 1 & 0 \\
\texttt{i2c\char95{}control} & 69 & 11 & 120 & 1 & 1 & 1 & 1 \\
\texttt{i2c\char95{}controller} & 19 & 9 & 52 & 1 & 1 & 1 & 1 \\
\texttt{i2c\char95{}master}\enspace {\scriptsize\sffamily\color{black!80} aakash-bhardwaj/i2c-sv-core} & 19 & 11 & 62 & 1 & 1 & 1 & 1 \\
\texttt{i2c\char95{}master}\enspace {\scriptsize\sffamily\color{black!80} joelagnel/i2c-master} & 11 & 12 & 47 & 1 & 0 & 1 & 0 \\
\texttt{i2c\char95{}master}\enspace {\scriptsize\sffamily\color{black!80} machdyne/tinydfu-bootloader} & 22 & 15 & 84 & 1 & 1 & 1 & 1 \\
\texttt{i2c\char95{}master}\enspace {\scriptsize\sffamily\color{black!80} veerjain37/i2c-master-controller-verilog} & 19 & 12 & 39 & 1 & 1 & 1 & 0 \\
\texttt{i2c\char95{}master}\enspace {\scriptsize\sffamily\color{black!80} yibo-hou/fpga-components} & 21 & 15 & 46 & 1 & 1 & 1 & 1 \\
\texttt{i2c\char95{}master\char95{}axil} & 59 & 45 & 256 & 1 & 1 & 1 & 1 \\
\texttt{i2c\char95{}master\char95{}wb} & 39 & 35 & 57 & 1 & 1 & 1 & 1 \\
\texttt{i2c\char95{}master\char95{}wbs\char95{}16} & 28 & 21 & 236 & 1 & 1 & 1 & 1 \\
\texttt{i2c\char95{}master\char95{}wbs\char95{}8} & 18 & 13 & 228 & 1 & 1 & 1 & 1 \\
\texttt{i2c\char95{}slave} & 31 & 25 & 55 & 1 & 1 & 1 & 0 \\
\texttt{i2s\char95{}master\char95{}top} & 35 & 4 & 128 & 1 & 1 & 1 & 1 \\
\texttt{i2s\char95{}receive1} & 3 & 18 & 52 & 0 & 1 & 0 & 1 \\
\texttt{i2s\char95{}recv} & 4 & 35 & 77 & 1 & 1 & 1 & 1 \\
\texttt{i2s\char95{}transmit1} & 18 & 1 & 42 & 1 & 1 & 1 & 1 \\
\texttt{I\char95{}Cache} & 76 & 97 & 328 & 1 & 0 & 1 & 0 \\
\texttt{I\char95{}cache} & 133 & 99 & 7,779 & 1 & 1 & 1 & 0 \\
\texttt{i\char95{}cache} & 68 & 67 & 14,080 & 1 & 1 & 1 & 0 \\
\texttt{ibex\char95{}core} & 158 & 106 & 2,005 & 1 & 1 & 1 & 1 \\
\texttt{ibex\char95{}icache} & 281 & 209 & 587 & 1 & 1 & 1 & 1 \\
\texttt{icache} & 164 & 66 & 2,514 & 1 & 1 & 1 & 1 \\
\texttt{icache\char95{}intc} & 938 & 928 & 48 & 1 & 0 & 1 & 0 \\
\texttt{icmp\char95{}echo} & 173 & 11 & 2,228 & 1 & 1 & 1 & 0 \\
\texttt{icmp\char95{}rx} & 11 & 90 & 296 & 1 & 1 & 1 & 0 \\
\texttt{if\char95{}stage\char95{}top} & 2 & 64 & 92 & 1 & 1 & 1 & 0 \\
\texttt{iir\char95{}biquad\char95{}axis} & 88 & 76 & 394 & 1 & 1 & 1 & 1 \\
\texttt{IIR\char95{}filter} & 172 & 32 & 353 & 1 & 1 & 1 & 1 \\
\texttt{IKAOPM} & 15 & 82 & 4,542 & 1 & 1 & 1 & 0 \\
\texttt{image\char95{}capture\char95{}manager} & 57 & 44 & 94 & 1 & 1 & 1 & 1 \\
\texttt{image\char95{}controller} & 54 & 39 & 62 & 1 & 1 & 1 & 0 \\
\texttt{Image\char95{}Generator} & 515 & 39 & 19 & 1 & 1 & 1 & 1 \\
\texttt{IMG\char95{}JPEG\char95{}COMPRESSION} & 1,024 & 1,024 & 0 & 0 & 0 & 1 & 0 \\
\texttt{imm\char95{}gen} & 32 & 32 & 0 & 1 & 1 & 1 & 1 \\
\texttt{immediate\char95{}generator} & 32 & 32 & 0 & 1 & 1 & 1 & 0 \\
\texttt{impl\char95{}top}\enspace {\scriptsize\sffamily\color{black!80} ben-marshall/uart} & 4 & 9 & 78 & 1 & 1 & 1 & 1 \\
\texttt{impl\char95{}top}\enspace {\scriptsize\sffamily\color{black!80} botnursery/uart-s.bus-decoder-fpga} & 3 & 226 & 483 & 1 & 1 & 1 & 1 \\
\texttt{implement} & 19 & 16 & 33 & 1 & 1 & 1 & 0 \\
\texttt{indegree\char95{}list} & 23 & 10 & 42 & 1 & 0 & 1 & 0 \\
\texttt{instruction\char95{}fetch} & 35 & 64 & 32 & 1 & 1 & 1 & 0 \\
\texttt{int8\char95{}matmul\char95{}engine} & 29 & 98 & 358 & 1 & 1 & 1 & 1 \\
\texttt{int\char95{}div} & 40 & 40 & 0 & 1 & 1 & 1 & 0 \\
\texttt{int\char95{}div\char95{}pipeline} & 66 & 65 & 71 & 1 & 1 & 1 & 0 \\
\texttt{int\char95{}holdoff} & 50 & 2 & 32 & 1 & 1 & 1 & 1 \\
\texttt{int\char95{}multiplier} & 66 & 64 & 160 & 1 & 1 & 1 & 0 \\
\texttt{intelligent\char95{}fifo\char95{}top} & 12 & 35 & 40 & 1 & 1 & 1 & 0 \\
\texttt{intercore\char95{}sregs} & 68 & 36 & 3 & 1 & 0 & 1 & 0 \\
\bottomrule\end{tabular*}
\par

\newpage
\par\medskip\noindent \textbf{Table~\thetable\ (continued).} Pre-synthesis RTL statistics and platform coverage.\par\smallskip
\catalogheader
\texttt{interpon} & 19 & 20 & 172 & 1 & 1 & 1 & 0 \\
\texttt{intf\char95{}v1\char95{}0} & 100 & 80 & 261 & 1 & 1 & 1 & 1 \\
\texttt{IO} & 74 & 72 & 72 & 1 & 1 & 1 & 1 \\
\texttt{io\char95{}tx\char95{}fifo} & 38 & 35 & 70 & 1 & 1 & 1 & 0 \\
\texttt{io\char95{}tx\char95{}fifo\char95{}mark} & 40 & 37 & 78 & 1 & 1 & 1 & 0 \\
\texttt{ipi} & 63 & 37 & 3 & 1 & 1 & 1 & 1 \\
\texttt{irq\char95{}ctrl} & 115 & 42 & 95 & 1 & 1 & 1 & 1 \\
\texttt{j280\char95{}hw\char95{}top} & 10 & 10 & 1,540 & 1 & 1 & 1 & 0 \\
\texttt{j4} & 38 & 66 & 2,575 & 1 & 1 & 1 & 1 \\
\texttt{jFIFO} & 12 & 10 & 14 & 1 & 1 & 1 & 0 \\
\texttt{jg\char95{}rmii\char95{}axis\char95{}decoder\char95{}v1\char95{}0} & 3 & 38 & 46 & 1 & 1 & 1 & 1 \\
\texttt{jpeg\char95{}core} & 41 & 91 & 4,705 & 1 & 0 & 1 & 0 \\
\texttt{jpeg\char95{}dht} & 31 & 15 & 14 & 1 & 1 & 1 & 1 \\
\texttt{jpeg\char95{}idct} & 61 & 72 & 3,566 & 1 & 1 & 1 & 0 \\
\texttt{jpeg\char95{}idct\char95{}ram} & 29 & 69 & 344 & 1 & 1 & 1 & 1 \\
\texttt{jpeg\char95{}idct\char95{}transpose} & 44 & 133 & 144 & 1 & 1 & 1 & 0 \\
\texttt{jpeg\char95{}mcu\char95{}proc} & 87 & 81 & 146 & 1 & 1 & 1 & 1 \\
\texttt{jpeg\char95{}output} & 110 & 91 & 709 & 1 & 1 & 1 & 0 \\
\texttt{jpeg\char95{}output\char95{}cx\char95{}ram} & 44 & 65 & 130 & 1 & 1 & 1 & 0 \\
\texttt{jpeg\char95{}output\char95{}y\char95{}ram} & 43 & 65 & 116 & 1 & 1 & 1 & 0 \\
\texttt{jt03} & 30 & 102 & 2,054 & 1 & 1 & 1 & 0 \\
\texttt{jt03\char95{}acc} & 25 & 16 & 32 & 1 & 1 & 1 & 0 \\
\texttt{jt10\char95{}acc} & 95 & 32 & 64 & 1 & 1 & 1 & 0 \\
\texttt{jt10\char95{}adpcm} & 9 & 16 & 146 & 1 & 1 & 1 & 0 \\
\texttt{jt10\char95{}adpcm\char95{}drvA} & 73 & 64 & 930 & 1 & 1 & 1 & 0 \\
\texttt{jt10\char95{}adpcm\char95{}drvB} & 75 & 58 & 356 & 1 & 1 & 1 & 0 \\
\texttt{jt10\char95{}adpcmb\char95{}interpol} & 21 & 16 & 146 & 1 & 1 & 1 & 0 \\
\texttt{jt12}\enspace {\scriptsize\sffamily\color{black!80} jotego/jt12} & 16 & 42 & 3,115 & 1 & 1 & 1 & 0 \\
\texttt{jt12}\enspace {\scriptsize\sffamily\color{black!80} meathax/s32multi} & 16 & 42 & 3,115 & 1 & 1 & 1 & 0 \\
\texttt{jt12}\enspace {\scriptsize\sffamily\color{black!80} mister-devel/neogeo\char95{}mister} & 16 & 42 & 3,114 & 1 & 1 & 1 & 1 \\
\texttt{jt12\char95{}acc} & 33 & 24 & 73 & 1 & 1 & 1 & 0 \\
\texttt{jt12\char95{}amp\char95{}stereo} & 37 & 32 & 32 & 1 & 1 & 1 & 0 \\
\texttt{jt12\char95{}csr} & 65 & 44 & 528 & 1 & 1 & 1 & 0 \\
\texttt{jt12\char95{}decim} & 20 & 16 & 142 & 1 & 1 & 1 & 0 \\
\texttt{jt12\char95{}div} & 5 & 6 & 27 & 1 & 1 & 1 & 0 \\
\texttt{jt12\char95{}eg} & 57 & 11 & 428 & 1 & 1 & 1 & 0 \\
\texttt{jt12\char95{}eg\char95{}comb} & 119 & 39 & 0 & 1 & 1 & 1 & 0 \\
\texttt{jt12\char95{}fm\char95{}uprate} & 35 & 16 & 740 & 1 & 1 & 1 & 0 \\
\texttt{jt12\char95{}genmix}\enspace {\scriptsize\sffamily\color{black!80} meathax/s32multi} & 47 & 32 & 2,108 & 1 & 1 & 1 & 0 \\
\texttt{jt12\char95{}genmix}\enspace {\scriptsize\sffamily\color{black!80} mister-devel/arcade-1943\char95{}mister} & 47 & 32 & 2,108 & 1 & 1 & 1 & 0 \\
\texttt{jt12\char95{}interpol} & 20 & 16 & 144 & 1 & 1 & 1 & 0 \\
\texttt{jt12\char95{}kon} & 18 & 1 & 39 & 1 & 1 & 1 & 0 \\
\texttt{jt12\char95{}mixer} & 28 & 32 & 4,013 & 1 & 1 & 1 & 0 \\
\texttt{jt12\char95{}op} & 38 & 23 & 399 & 1 & 1 & 1 & 0 \\
\texttt{jt12\char95{}pcm\char95{}interpol} & 14 & 9 & 85 & 1 & 1 & 1 & 0 \\
\texttt{jt12\char95{}pg} & 36 & 15 & 568 & 1 & 1 & 1 & 0 \\
\texttt{jt12\char95{}pg\char95{}comb} & 73 & 58 & 0 & 1 & 1 & 1 & 0 \\
\texttt{jt12\char95{}reg}\enspace {\scriptsize\sffamily\color{black!80} jotego/jt12} & 90 & 89 & 1,294 & 1 & 1 & 1 & 0 \\
\texttt{jt12\char95{}reg}\enspace {\scriptsize\sffamily\color{black!80} meathax/s32multi} & 90 & 89 & 1,294 & 1 & 1 & 1 & 0 \\
\texttt{jt12\char95{}sh6\char95{}rst} & 8 & 30 & 30 & 1 & 1 & 0 & 0 \\
\texttt{jt12\char95{}timers} & 28 & 4 & 26 & 1 & 1 & 1 & 0 \\
\texttt{jt12\char95{}top}\enspace {\scriptsize\sffamily\color{black!80} jotego/jt12} & 62 & 249 & 3,115 & 1 & 1 & 1 & 0 \\
\texttt{jt12\char95{}top}\enspace {\scriptsize\sffamily\color{black!80} meathax/s32multi} & 62 & 249 & 3,115 & 1 & 1 & 1 & 0 \\
\texttt{jt1943\char95{}romrq} & 55 & 28 & 111 & 1 & 1 & 1 & 0 \\
\texttt{jt2413}\enspace {\scriptsize\sffamily\color{black!80} jotego/jtopl} & 14 & 17 & 2,849 & 1 & 1 & 1 & 1 \\
\texttt{jt2413}\enspace {\scriptsize\sffamily\color{black!80} va7deo/armedf} & 14 & 17 & 2,834 & 1 & 1 & 1 & 0 \\
\texttt{jt49}\enspace {\scriptsize\sffamily\color{black!80} jotego/jt49} & 34 & 61 & 325 & 1 & 1 & 1 & 0 \\
\texttt{jt49}\enspace {\scriptsize\sffamily\color{black!80} teiram/jt49} & 34 & 61 & 325 & 1 & 1 & 1 & 1 \\
\bottomrule\end{tabular*}
\par

\newpage
\par\medskip\noindent \textbf{Table~\thetable\ (continued).} Pre-synthesis RTL statistics and platform coverage.\par\smallskip
\catalogheader
\texttt{jt49\char95{}bus}\enspace {\scriptsize\sffamily\color{black!80} jotego/jt49} & 30 & 61 & 340 & 1 & 1 & 1 & 0 \\
\texttt{jt49\char95{}bus}\enspace {\scriptsize\sffamily\color{black!80} mister-devel/arcade-1942\char95{}mister} & 14 & 42 & 146 & 1 & 1 & 1 & 0 \\
\texttt{jt49\char95{}bus}\enspace {\scriptsize\sffamily\color{black!80} mister-devel/arcade-1943\char95{}mister} & 14 & 42 & 146 & 1 & 1 & 1 & 0 \\
\texttt{jt49\char95{}bus}\enspace {\scriptsize\sffamily\color{black!80} mister-devel/myvision\char95{}mister} & 14 & 32 & 314 & 1 & 1 & 1 & 0 \\
\texttt{jt49\char95{}bus}\enspace {\scriptsize\sffamily\color{black!80} rmonic79/neogeo\char95{}mister\char95{}streamer} & 30 & 61 & 340 & 1 & 1 & 1 & 0 \\
\texttt{jt49\char95{}bus}\enspace {\scriptsize\sffamily\color{black!80} teiram/jt49} & 30 & 61 & 340 & 1 & 1 & 1 & 1 \\
\texttt{jt49\char95{}bus}\enspace {\scriptsize\sffamily\color{black!80} zdebel/nabu\char95{}mister} & 30 & 59 & 340 & 1 & 1 & 1 & 1 \\
\texttt{jt49\char95{}dcrm} & 11 & 8 & 122 & 1 & 1 & 1 & 1 \\
\texttt{jt49\char95{}dcrm2} & 11 & 8 & 38 & 1 & 1 & 1 & 0 \\
\texttt{jt49\char95{}div}\enspace {\scriptsize\sffamily\color{black!80} jotego/jt49} & 15 & 1 & 13 & 1 & 1 & 1 & 0 \\
\texttt{jt49\char95{}div}\enspace {\scriptsize\sffamily\color{black!80} teiram/jt49} & 15 & 1 & 13 & 1 & 1 & 1 & 1 \\
\texttt{jt49\char95{}noise}\enspace {\scriptsize\sffamily\color{black!80} jotego/jt49} & 8 & 1 & 25 & 1 & 1 & 1 & 0 \\
\texttt{jt49\char95{}noise}\enspace {\scriptsize\sffamily\color{black!80} teiram/jt49} & 8 & 1 & 25 & 1 & 1 & 1 & 1 \\
\texttt{jt51} & 15 & 76 & 4,032 & 1 & 1 & 1 & 0 \\
\texttt{jt51\char95{}exp2lin} & 13 & 16 & 0 & 1 & 1 & 1 & 0 \\
\texttt{jt51\char95{}interpol} & 67 & 33 & 317 & 1 & 1 & 1 & 0 \\
\texttt{jt51\char95{}lin2exp} & 16 & 13 & 0 & 1 & 1 & 1 & 0 \\
\texttt{jt51\char95{}sh2} & 8 & 5 & 160 & 1 & 1 & 1 & 0 \\
\texttt{jt5205}\enspace {\scriptsize\sffamily\color{black!80} jotego/jt5205} & 9 & 15 & 79 & 1 & 1 & 1 & 1 \\
\texttt{jt5205}\enspace {\scriptsize\sffamily\color{black!80} mister-devel/arcade-tecmo\char95{}mister} & 9 & 14 & 103 & 1 & 1 & 1 & 0 \\
\texttt{jt5205\char95{}adpcm} & 8 & 12 & 62 & 1 & 1 & 1 & 0 \\
\texttt{jt5205\char95{}interpol2x} & 15 & 12 & 24 & 1 & 1 & 1 & 0 \\
\texttt{jt6295} & 22 & 41 & 609 & 1 & 1 & 1 & 1 \\
\texttt{jt6295\char95{}adpcm} & 12 & 12 & 224 & 1 & 1 & 1 & 1 \\
\texttt{jt6295\char95{}serial} & 60 & 36 & 189 & 1 & 1 & 1 & 1 \\
\texttt{jt7759} & 24 & 29 & 196 & 1 & 1 & 1 & 1 \\
\texttt{jt89} & 13 & 12 & 175 & 1 & 1 & 1 & 1 \\
\texttt{jt89\char95{}mixer} & 41 & 11 & 11 & 1 & 1 & 1 & 1 \\
\texttt{jt89\char95{}noise} & 12 & 9 & 38 & 1 & 1 & 1 & 1 \\
\texttt{jt89\char95{}tone} & 17 & 10 & 20 & 1 & 1 & 1 & 1 \\
\texttt{jt900h\char95{}div} & 54 & 34 & 137 & 1 & 1 & 1 & 0 \\
\texttt{jtagreg} & 104 & 97 & 196 & 1 & 1 & 1 & 0 \\
\texttt{jtcps15\char95{}qsnd\char95{}cen} & 38 & 34 & 51 & 1 & 1 & 1 & 0 \\
\texttt{jtcps15\char95{}z80int} & 5 & 1 & 16 & 1 & 1 & 1 & 0 \\
\texttt{jtcps2\char95{}raster} & 25 & 10 & 97 & 1 & 1 & 1 & 0 \\
\texttt{jtframe\char95{}cache\char95{}req} & 47 & 48 & 75 & 1 & 1 & 1 & 0 \\
\texttt{jtopl} & 14 & 26 & 2,005 & 1 & 1 & 1 & 1 \\
\texttt{jtopl2}\enspace {\scriptsize\sffamily\color{black!80} jotego/jtopl} & 14 & 26 & 2,049 & 1 & 1 & 1 & 1 \\
\texttt{jtopl2}\enspace {\scriptsize\sffamily\color{black!80} va7deo/armedf} & 14 & 26 & 2,026 & 1 & 1 & 1 & 0 \\
\texttt{jtopl\char95{}reg} & 36 & 74 & 790 & 1 & 1 & 1 & 1 \\
\texttt{jts16\char95{}trackball} & 132 & 96 & 103 & 1 & 1 & 1 & 1 \\
\texttt{k580vi53} & 20 & 14 & 288 & 1 & 1 & 1 & 1 \\
\raisebox{\dimexpr\ht\strutbox-\height\relax}{\shortstack[l]{\texttt{keccak}\enspace {\scriptsize\sffamily\color{black!80} freecores/sha3}\\{\scriptsize\sffamily\color{black!80} high\char95{}throughput\char95{}core/}}} & 71 & 514 & 2,212 & 1 & 0 & 1 & 0 \\
\raisebox{\dimexpr\ht\strutbox-\height\relax}{\shortstack[l]{\texttt{keccak}\enspace {\scriptsize\sffamily\color{black!80} freecores/sha3}\\{\scriptsize\sffamily\color{black!80} low\char95{}throughput\char95{}core/}}} & 38 & 514 & 2,245 & 1 & 0 & 1 & 0 \\
\texttt{keccak\char95{}sponge} & 1,416 & 1,355 & 6,490 & 1 & 1 & 1 & 0 \\
\texttt{key\char95{}long} & 3 & 3 & 32 & 1 & 1 & 1 & 0 \\
\texttt{key\char95{}sel3} & 175 & 48 & 0 & 1 & 1 & 1 & 1 \\
\texttt{keyboard} & 9 & 49 & 50 & 1 & 1 & 1 & 1 \\
\texttt{KFMMC\char95{}DRIVE\char95{}IDE} & 27 & 59 & 4,721 & 1 & 1 & 1 & 0 \\
\texttt{KFPS2KB} & 5 & 9 & 82 & 1 & 1 & 1 & 0 \\
\texttt{KFPS2KB\char95{}direct} & 7 & 10 & 103 & 1 & 1 & 1 & 0 \\
\texttt{KFSDRAM} & 71 & 56 & 138 & 1 & 1 & 1 & 1 \\
\texttt{kronos\char95{}counter64} & 37 & 65 & 65 & 1 & 1 & 1 & 1 \\
\texttt{l1\char95{}acc\char95{}shadow} & 357 & 44 & 352 & 1 & 1 & 1 & 0 \\
\texttt{la\char95{}asyncfifo} & 71 & 67 & 39 & 1 & 1 & 1 & 1 \\
\texttt{lastround} & 261 & 128 & 0 & 1 & 1 & 1 & 1 \\
\texttt{lcd\char95{}timing} & 26 & 47 & 47 & 1 & 1 & 1 & 1 \\
\bottomrule\end{tabular*}
\par

\newpage
\par\medskip\noindent \textbf{Table~\thetable\ (continued).} Pre-synthesis RTL statistics and platform coverage.\par\smallskip
\catalogheader
\texttt{lean\char95{}silicon\char95{}lsc1\char95{}mincore} & 19 & 24 & 273 & 1 & 1 & 1 & 0 \\
\texttt{led\char95{}blink}\enspace {\scriptsize\sffamily\color{black!80} akshitagupta04/fpga-rtl-projects} & 1 & 1 & 27 & 1 & 1 & 1 & 1 \\
\texttt{led\char95{}blink}\enspace {\scriptsize\sffamily\color{black!80} sbaldzenka/tangnano4k\char95{}examples} & 2 & 1 & 25 & 1 & 1 & 1 & 1 \\
\texttt{led\char95{}but\char95{}ex1} & 3 & 2 & 49 & 1 & 1 & 1 & 1 \\
\texttt{LedBrink} & 1 & 1 & 22 & 1 & 1 & 1 & 1 \\
\texttt{LedController} & 2 & 4 & 28 & 1 & 1 & 1 & 1 \\
\texttt{lfpga\char95{}axil\char95{}bridge} & 91 & 94 & 86 & 1 & 1 & 1 & 0 \\
\texttt{lfpga\char95{}clkdiv\char95{}frac} & 3 & 1 & 17 & 1 & 1 & 1 & 0 \\
\texttt{lfpga\char95{}fix\char95{}mult} & 16 & 8 & 0 & 1 & 1 & 1 & 0 \\
\texttt{lfpga\char95{}mac} & 20 & 32 & 32 & 1 & 1 & 1 & 1 \\
\texttt{lfpga\char95{}relu} & 32 & 8 & 0 & 1 & 1 & 1 & 0 \\
\texttt{lfsr\char95{}core} & 36 & 32 & 32 & 1 & 1 & 1 & 1 \\
\texttt{lfsr\char95{}crc}\enspace {\scriptsize\sffamily\color{black!80} alexforencich/verilog-lfsr} & 11 & 32 & 64 & 1 & 1 & 1 & 0 \\
\texttt{lfsr\char95{}crc}\enspace {\scriptsize\sffamily\color{black!80} alex.forencich/verilog-lfsr} & 11 & 32 & 64 & 1 & 1 & 1 & 0 \\
\texttt{lfsr\char95{}descramble} & 67 & 64 & 122 & 1 & 1 & 1 & 0 \\
\texttt{lfsr\char95{}prbs\char95{}check}\enspace {\scriptsize\sffamily\color{black!80} alexforencich/verilog-lfsr} & 11 & 8 & 39 & 1 & 1 & 1 & 0 \\
\texttt{lfsr\char95{}prbs\char95{}check}\enspace {\scriptsize\sffamily\color{black!80} alex.forencich/verilog-lfsr} & 11 & 8 & 39 & 1 & 1 & 1 & 0 \\
\texttt{lfsr\char95{}prbs\char95{}gen}\enspace {\scriptsize\sffamily\color{black!80} alexforencich/verilog-lfsr} & 3 & 8 & 31 & 1 & 1 & 1 & 0 \\
\texttt{lfsr\char95{}prbs\char95{}gen}\enspace {\scriptsize\sffamily\color{black!80} alex.forencich/verilog-lfsr} & 3 & 8 & 31 & 1 & 1 & 1 & 0 \\
\texttt{LIFObuffer} & 8 & 6 & 25 & 1 & 1 & 1 & 0 \\
\texttt{line\char95{}cache} & 43 & 16 & 16 & 1 & 1 & 1 & 0 \\
\texttt{llvga} & 111 & 17 & 217 & 1 & 1 & 1 & 0 \\
\texttt{lockstep\char95{}comparator} & 357 & 1 & 355 & 1 & 1 & 1 & 0 \\
\texttt{loopback} & 3 & 4 & 48 & 1 & 1 & 1 & 1 \\
\texttt{lotus\char95{}bf16\char95{}mult} & 35 & 16 & 56 & 1 & 1 & 1 & 0 \\
\texttt{lru} & 13 & 2 & 256 & 1 & 1 & 1 & 1 \\
\texttt{lru\char95{}tracker} & 7 & 4 & 15 & 1 & 1 & 1 & 1 \\
\texttt{lspc2\char95{}a2} & 58 & 174 & 595 & 1 & 1 & 1 & 0 \\
\texttt{lsu} & 101 & 101 & 0 & 1 & 1 & 1 & 0 \\
\texttt{lumi\char95{}rx\char95{}ready} & 82 & 835 & 590 & 1 & 1 & 1 & 1 \\
\texttt{lvda} & 119 & 134 & 0 & 0 & 1 & 1 & 1 \\
\texttt{lza} & 32 & 5 & 0 & 1 & 1 & 1 & 0 \\
\texttt{m6502\char95{}alu} & 25 & 11 & 0 & 1 & 1 & 1 & 1 \\
\texttt{m\char95{}axil\char95{}readwrite} & 110 & 145 & 135 & 1 & 1 & 1 & 1 \\
\texttt{mac}\enspace {\scriptsize\sffamily\color{black!80} abdelazeem201/100daysofrtl} & 67 & 33 & 161 & 1 & 1 & 1 & 0 \\
\texttt{mac}\enspace {\scriptsize\sffamily\color{black!80} chamomilist/int8\char95{}matrix\char95{}accelerator} & 20 & 48 & 32 & 1 & 1 & 1 & 0 \\
\texttt{mac}\enspace {\scriptsize\sffamily\color{black!80} raveem13/axi-matrix-accelerator} & 20 & 32 & 32 & 1 & 1 & 1 & 1 \\
\texttt{mac\char95{}accumulator} & 20 & 33 & 65 & 1 & 1 & 1 & 0 \\
\texttt{mac\char95{}array\char95{}top} & 164 & 129 & 902 & 1 & 1 & 1 & 0 \\
\texttt{mac\char95{}datapath} & 37 & 32 & 32 & 1 & 1 & 1 & 1 \\
\texttt{MAC\char95{}UNIT} & 18 & 16 & 16 & 1 & 1 & 1 & 1 \\
\texttt{macc\char95{}16\char95{}16\char95{}32} & 64 & 32 & 0 & 1 & 1 & 1 & 0 \\
\texttt{Main} & 8 & 15 & 111 & 1 & 1 & 1 & 1 \\
\texttt{main} & 2 & 8 & 67 & 1 & 1 & 1 & 1 \\
\raisebox{\dimexpr\ht\strutbox-\height\relax}{\shortstack[l]{\texttt{Main\char95{}Crypt}\enspace {\scriptsize\sffamily\color{black!80} arun-66/cryptographic\char95{}accelerator}\\{\scriptsize\sffamily\color{black!80} Project\char95{}Dump/}}} & 142 & 256 & 779 & 1 & 1 & 1 & 1 \\
\raisebox{\dimexpr\ht\strutbox-\height\relax}{\shortstack[l]{\texttt{Main\char95{}Crypt}\enspace {\scriptsize\sffamily\color{black!80} arun-66/cryptographic\char95{}accelerator}\\{\scriptsize\sffamily\color{black!80} Sources/}}} & 142 & 128 & 1,548 & 1 & 1 & 1 & 1 \\
\texttt{main\char95{}stream\char95{}processing} & 110 & 80 & 621 & 1 & 1 & 1 & 1 \\
\texttt{matrix\char95{}accelerator\char95{}2x2} & 68 & 131 & 390 & 1 & 1 & 1 & 0 \\
\texttt{matrix\char95{}mul\char95{}top} & 131 & 129 & 202 & 1 & 1 & 1 & 1 \\
\texttt{max\char95{}heap} & 20 & 24 & 267 & 1 & 1 & 1 & 1 \\
\texttt{MAX\char95{}POOL} & 98 & 18 & 42 & 1 & 1 & 1 & 0 \\
\texttt{max\char95{}subarray\char95{}system} & 3 & 17 & 72 & 1 & 1 & 1 & 1 \\
\texttt{mc\char95{}controller} & 14 & 19 & 4 & 1 & 1 & 1 & 1 \\
\texttt{mchan\char95{}arbiter} & 69 & 36 & 1 & 1 & 1 & 1 & 1 \\
\texttt{mcpu16} & 17 & 31 & 48 & 1 & 1 & 1 & 1 \\
\texttt{mcpu16mc} & 33 & 45 & 31 & 1 & 1 & 1 & 1 \\
\texttt{md5} & 44 & 32 & 1,291 & 1 & 1 & 1 & 1 \\
\bottomrule\end{tabular*}
\par

\newpage
\par\medskip\noindent \textbf{Table~\thetable\ (continued).} Pre-synthesis RTL statistics and platform coverage.\par\smallskip
\catalogheader
\texttt{md5\char95{}core} & 516 & 129 & 777 & 1 & 1 & 1 & 1 \\
\texttt{mdio\char95{}master} & 41 & 22 & 84 & 1 & 1 & 1 & 0 \\
\texttt{mdu\char95{}top} & 70 & 33 & 326 & 1 & 1 & 1 & 1 \\
\texttt{mem\char95{}control} & 67 & 66 & 0 & 1 & 1 & 1 & 0 \\
\texttt{mem\char95{}data} & 28 & 16 & 16 & 1 & 1 & 1 & 0 \\
\texttt{mem\char95{}dcache\char95{}arb} & 110 & 81 & 4 & 1 & 1 & 1 & 0 \\
\texttt{mem\char95{}wrapper} & 20 & 16 & 56 & 1 & 1 & 1 & 1 \\
\texttt{memory} & 70 & 32 & 32 & 1 & 1 & 1 & 0 \\
\texttt{mems} & 48 & 72 & 125 & 1 & 1 & 1 & 0 \\
\texttt{message\char95{}stream\char95{}combiner} & 134 & 34 & 503 & 1 & 1 & 1 & 0 \\
\texttt{MicrocodeControl} & 12 & 23 & 0 & 1 & 0 & 0 & 1 \\
\texttt{midside\char95{}axis\char95{}wrapper} & 92 & 76 & 169 & 1 & 1 & 1 & 1 \\
\texttt{mii} & 1 & 23 & 60 & 1 & 1 & 1 & 1 \\
\texttt{min\char95{}heap} & 20 & 24 & 267 & 1 & 1 & 1 & 1 \\
\texttt{mini\char95{}4bit\char95{}processor} & 2 & 16 & 12 & 1 & 1 & 1 & 0 \\
\texttt{mini\char95{}cnn} & 200 & 2 & 0 & 1 & 1 & 1 & 1 \\
\texttt{MISTY1} & 198 & 67 & 332 & 1 & 1 & 0 & 0 \\
\texttt{MixColsModule} & 128 & 128 & 0 & 1 & 1 & 1 & 0 \\
\texttt{mkEgressMerge} & 732 & 623 & 3,642 & 1 & 1 & 1 & 0 \\
\texttt{mkIngressCapture} & 730 & 700 & 11,735 & 1 & 1 & 1 & 0 \\
\texttt{mkQF100SPIFlashEmulator} & 5 & 1 & 241 & 1 & 1 & 1 & 1 \\
\texttt{ml\char95{}accelerator} & 45 & 33 & 125 & 1 & 1 & 1 & 0 \\
\texttt{mmc\char95{}card}\enspace {\scriptsize\sffamily\color{black!80} ultraembedded/core\char95{}mmc} & 162 & 187 & 895 & 1 & 0 & 1 & 0 \\
\texttt{mmc\char95{}card}\enspace {\scriptsize\sffamily\color{black!80} ultraembedded/fpgamp} & 162 & 187 & 895 & 1 & 0 & 0 & 0 \\
\texttt{MobileNet\char95{}Controller} & 72 & 314 & 691 & 1 & 1 & 1 & 0 \\
\texttt{module\char95{}getControlFlow} & 360 & 130 & 0 & 1 & 1 & 1 & 1 \\
\texttt{Modules} & 38 & 25 & 25 & 1 & 1 & 1 & 1 \\
\texttt{mojo\char95{}top}\enspace {\scriptsize\sffamily\color{black!80} mcgodfrey/i2c-eeprom} & 8 & 16 & 188 & 1 & 1 & 1 & 1 \\
\texttt{mojo\char95{}top}\enspace {\scriptsize\sffamily\color{black!80} enzoevers/fpga\char95{}zynq} & 8 & 14 & 25 & 1 & 1 & 1 & 0 \\
\texttt{montgomery\char95{}datapath} & 769 & 258 & 0 & 1 & 1 & 1 & 1 \\
\texttt{montgomery\char95{}engine} & 771 & 257 & 1,035 & 1 & 1 & 1 & 1 \\
\texttt{motor\char95{}fault\char95{}detector} & 146 & 6 & 5 & 1 & 1 & 1 & 0 \\
\texttt{motor\char95{}protection\char95{}top} & 75 & 34 & 98 & 1 & 1 & 1 & 0 \\
\texttt{motor\char95{}tests} & 4 & 6 & 56 & 1 & 1 & 1 & 1 \\
\texttt{mpyop} & 69 & 67 & 0 & 1 & 1 & 1 & 1 \\
\texttt{mrtc\char95{}rdtc\char95{}ddr\char95{}feeder\char95{}engine} & 317 & 516 & 33,167 & 1 & 0 & 1 & 0 \\
\texttt{MS\char95{}DMAC\char95{}AHBL} & 107 & 104 & 202 & 1 & 1 & 1 & 0 \\
\texttt{msftDvDebug\char95{}jtag\char95{}tap} & 5 & 10 & 48 & 1 & 1 & 1 & 1 \\
\texttt{Mul\char95{}St} & 11 & 24 & 20 & 1 & 1 & 1 & 1 \\
\texttt{Mul\char95{}St\char95{}Signed} & 11 & 24 & 21 & 1 & 1 & 1 & 1 \\
\texttt{mulAddSubRecodedFloatN\char95{}0} & 103 & 38 & 0 & 1 & 1 & 1 & 0 \\
\texttt{mulAddSubRecodedFloatN\char95{}1} & 199 & 70 & 0 & 1 & 1 & 1 & 0 \\
\texttt{muldiv} & 71 & 34 & 143 & 1 & 1 & 1 & 0 \\
\texttt{mulRecFN} & 18 & 12 & 0 & 1 & 1 & 1 & 0 \\
\texttt{mult10} & 20 & 20 & 0 & 1 & 1 & 1 & 1 \\
\texttt{mult\char95{}gen\char95{}0} & 129 & 128 & 128 & 1 & 1 & 1 & 0 \\
\texttt{mult\char95{}pipe4\char95{}en} & 71 & 65 & 357 & 1 & 1 & 1 & 1 \\
\texttt{multadd} & 26 & 17 & 26 & 1 & 1 & 1 & 1 \\
\texttt{multi\char95{}kernel\char95{}conv} & 72 & 128 & 0 & 1 & 1 & 1 & 1 \\
\texttt{multi\char95{}kernel\char95{}relu} & 128 & 128 & 0 & 1 & 1 & 1 & 1 \\
\texttt{multiboot\char95{}artix7} & 34 & 34 & 39 & 1 & 1 & 1 & 1 \\
\texttt{multiplication\char95{}algo} & 11 & 10 & 18 & 1 & 1 & 1 & 0 \\
\texttt{Multiplier} & 64 & 64 & 0 & 1 & 1 & 1 & 0 \\
\raisebox{\dimexpr\ht\strutbox-\height\relax}{\shortstack[l]{\texttt{multiplier}\\{\scriptsize\sffamily\color{black!80} adithyasunil26/sscs-ose-code-a-chip.github.io}}} & 16 & 16 & 0 & 1 & 1 & 1 & 0 \\
\texttt{multiplier}\enspace {\scriptsize\sffamily\color{black!80} dawsonjon/chips-2.0} & 69 & 35 & 293 & 1 & 1 & 1 & 0 \\
\texttt{multiplier}\enspace {\scriptsize\sffamily\color{black!80} dawsonjon/fpu} & 69 & 35 & 291 & 1 & 1 & 1 & 0 \\
\texttt{multiplier}\enspace {\scriptsize\sffamily\color{black!80} lampro-mellon/caravel\char95{}fpu} & 67 & 37 & 0 & 1 & 1 & 1 & 0 \\
\texttt{multiplier}\enspace {\scriptsize\sffamily\color{black!80} mattvenn/frequency\char95{}counter} & 17 & 8 & 8 & 1 & 1 & 1 & 0 \\
\bottomrule\end{tabular*}
\par

\newpage
\par\medskip\noindent \textbf{Table~\thetable\ (continued).} Pre-synthesis RTL statistics and platform coverage.\par\smallskip
\catalogheader
\raisebox{\dimexpr\ht\strutbox-\height\relax}{\shortstack[l]{\texttt{multiplier}\\{\scriptsize\sffamily\color{black!80} samyak-shah34/8051-microcontroller-from-scratch}}} & 16 & 17 & 0 & 1 & 1 & 1 & 0 \\
\texttt{multiplier\char95{}1} & 66 & 64 & 128 & 1 & 1 & 1 & 0 \\
\texttt{multiplier\char95{}32\char95{}bit} & 64 & 65 & 0 & 1 & 1 & 1 & 0 \\
\texttt{multiplier\char95{}registered} & 20 & 16 & 32 & 1 & 1 & 1 & 1 \\
\raisebox{\dimexpr\ht\strutbox-\height\relax}{\shortstack[l]{\texttt{multiplier\char95{}top}\\{\scriptsize\sffamily\color{black!80} neehu-jasmine/8-bit-multiplier-using-partial-product-}\\{\scriptsize\sffamily\color{black!80} generation-and-cla}}} & 16 & 16 & 0 & 1 & 1 & 1 & 0 \\
\texttt{multiplier\char95{}top}\enspace {\scriptsize\sffamily\color{black!80} penchal9959/verilog-digital-design} & 34 & 129 & 99 & 1 & 1 & 1 & 0 \\
\texttt{Multiplier\char95{}Wrapper} & 66 & 64 & 128 & 1 & 1 & 1 & 0 \\
\texttt{multiply\char95{}v1\char95{}0} & 57 & 41 & 146 & 1 & 1 & 1 & 1 \\
\texttt{Mux8Way16} & 131 & 16 & 0 & 1 & 1 & 1 & 1 \\
\texttt{Mux\char95{}32Bit} & 65 & 32 & 0 & 1 & 1 & 1 & 0 \\
\texttt{MUX\char95{}8\char95{}1} & 259 & 32 & 0 & 1 & 1 & 1 & 0 \\
\texttt{my\char95{}clk\char95{}div} & 1 & 1 & 33 & 1 & 1 & 1 & 0 \\
\texttt{myadd\char95{}myadd} & 55 & 42 & 146 & 1 & 1 & 1 & 1 \\
\texttt{myPasedArray\char95{}v1\char95{}0} & 71 & 41 & 11,584 & 1 & 1 & 1 & 0 \\
\texttt{mz} & 22 & 9 & 11 & 1 & 1 & 1 & 1 \\
\texttt{natalius\char95{}processor} & 42 & 34 & 97 & 1 & 0 & 0 & 0 \\
\texttt{ncotop} & 1 & 8 & 56 & 1 & 1 & 1 & 0 \\
\texttt{neopixels} & 2 & 5 & 144 & 1 & 1 & 1 & 1 \\
\texttt{nes\char95{}controller\char95{}interface} & 7 & 35 & 72 & 1 & 1 & 1 & 0 \\
\texttt{net\char95{}rx} & 46 & 190 & 358 & 1 & 1 & 1 & 0 \\
\texttt{newton24} & 52 & 65 & 254 & 1 & 1 & 1 & 1 \\
\texttt{Next8080} & 12 & 29 & 66 & 1 & 1 & 1 & 0 \\
\texttt{NextZ80} & 13 & 29 & 92 & 1 & 1 & 1 & 0 \\
\texttt{nexys4ddr\char95{}display} & 66 & 16 & 36 & 1 & 1 & 1 & 0 \\
\texttt{nexys\char95{}adder} & 19 & 32 & 46 & 1 & 1 & 1 & 0 \\
\texttt{nf\char95{}seven\char95{}seg\char95{}dynamic} & 35 & 12 & 20 & 1 & 1 & 1 & 1 \\
\texttt{nf\char95{}seven\char95{}seg\char95{}static} & 33 & 64 & 0 & 1 & 1 & 1 & 1 \\
\texttt{non\char95{}restoring\char95{}divider} & 19 & 19 & 61 & 1 & 1 & 1 & 1 \\
\texttt{npu\char95{}periph} & 67 & 32 & 234 & 1 & 1 & 1 & 1 \\
\texttt{npu\char95{}project\char95{}macro} & 41 & 190 & 2,371 & 1 & 1 & 1 & 0 \\
\texttt{npu\char95{}system\char95{}top} & 3 & 4 & 2,371 & 1 & 1 & 1 & 0 \\
\texttt{npu\char95{}top} & 98 & 34 & 1,954 & 1 & 1 & 1 & 0 \\
\texttt{Number\char95{}Decoder} & 15 & 8 & 0 & 1 & 1 & 1 & 1 \\
\texttt{OFDM\char95{}Controller\char95{}v0\char95{}1} & 311 & 573 & 1,169 & 1 & 1 & 1 & 1 \\
\texttt{OLED} & 1 & 3 & 142 & 1 & 1 & 1 & 0 \\
\texttt{oled} & 1 & 10 & 89 & 1 & 1 & 1 & 0 \\
\texttt{Oled\char95{}Display} & 18 & 23 & 88 & 1 & 1 & 1 & 1 \\
\texttt{oledControl} & 10 & 7 & 78 & 1 & 1 & 1 & 1 \\
\texttt{omsp\char95{}dbg\char95{}i2c} & 39 & 25 & 54 & 1 & 1 & 1 & 1 \\
\texttt{one\char95{}master\char95{}slave} & 102 & 32 & 1,173 & 1 & 1 & 1 & 1 \\
\texttt{opb\char95{}psram\char95{}v} & 48 & 32 & 108 & 1 & 1 & 1 & 1 \\
\texttt{openrv64\char95{}core\char95{}perf} & 343 & 102 & 513 & 1 & 1 & 1 & 1 \\
\texttt{openrv64\char95{}icx\char95{}coherent\char95{}protocol} & 2,277 & 1,381 & 1,798 & 1 & 1 & 1 & 0 \\
\texttt{openrv64\char95{}icx\char95{}protocol\char95{}wrapper\char95{}nh} & 550 & 610 & 518 & 1 & 1 & 1 & 1 \\
\texttt{openrv64\char95{}mesh\char95{}router\char95{}tile} & 2,662 & 2,665 & 35 & 0 & 0 & 1 & 1 \\
\texttt{opl2} & 13 & 25 & 3,192 & 1 & 1 & 1 & 0 \\
\texttt{or1200\char95{}dmmu\char95{}top} & 110 & 71 & 13 & 1 & 1 & 1 & 0 \\
\texttt{OrangeCrab\char95{}R02} & 1 & 3 & 28 & 1 & 1 & 1 & 1 \\
\texttt{output\char95{}shifter} & 40 & 32 & 0 & 1 & 1 & 1 & 1 \\
\texttt{ov5460\char95{}cfg} & 35 & 9 & 82 & 1 & 1 & 1 & 0 \\
\texttt{ov7670\char95{}controller} & 2 & 5 & 99 & 1 & 1 & 1 & 1 \\
\texttt{param\char95{}alu} & 19 & 10 & 0 & 1 & 1 & 1 & 1 \\
\texttt{parking\char95{}management\char95{}system} & 6 & 42 & 88 & 1 & 1 & 1 & 1 \\
\texttt{parking\char95{}uart\char95{}top} & 13 & 29 & 2,179 & 1 & 1 & 1 & 1 \\
\texttt{paula\char95{}audio\char95{}volume} & 14 & 14 & 0 & 1 & 1 & 1 & 0 \\
\texttt{pc}\enspace {\scriptsize\sffamily\color{black!80} mkartsiotis/prometheus\char95{}cpu} & 35 & 32 & 32 & 1 & 1 & 1 & 0 \\
\bottomrule\end{tabular*}
\par

\newpage
\par\medskip\noindent \textbf{Table~\thetable\ (continued).} Pre-synthesis RTL statistics and platform coverage.\par\smallskip
\catalogheader
\texttt{pc}\enspace {\scriptsize\sffamily\color{black!80} ecaballerob/mips-cpu} & 34 & 32 & 129 & 1 & 1 & 1 & 1 \\
\texttt{pc\char95{}dma} & 73 & 86 & 518 & 1 & 1 & 1 & 0 \\
\texttt{pc\char95{}unit} & 69 & 64 & 32 & 1 & 1 & 1 & 0 \\
\texttt{pcie\char95{}axi\char95{}master} & 691 & 878 & 2,560 & 1 & 1 & 1 & 0 \\
\texttt{pcie\char95{}ptile\char95{}fc\char95{}counter} & 37 & 16 & 64 & 1 & 1 & 1 & 0 \\
\texttt{pcie\char95{}s10\char95{}if} & 1,354 & 1,153 & 2,960 & 1 & 0 & 0 & 0 \\
\texttt{pcie\char95{}us\char95{}axi\char95{}dma} & 1,004 & 829 & 3,384 & 1 & 1 & 0 & 0 \\
\texttt{pcie\char95{}us\char95{}axi\char95{}master} & 656 & 782 & 3,084 & 1 & 1 & 1 & 0 \\
\texttt{pcie\char95{}us\char95{}if} & 1,819 & 1,645 & 2,883 & 1 & 1 & 1 & 0 \\
\texttt{pcie\char95{}x1} & 2 & 32 & 33 & 1 & 1 & 1 & 1 \\
\texttt{pclika\char95{}pwm} & 74 & 4 & 94 & 1 & 1 & 1 & 0 \\
\texttt{pdm\char95{}top} & 21 & 18 & 3,086 & 1 & 1 & 1 & 1 \\
\texttt{pe}\enspace {\scriptsize\sffamily\color{black!80} chamomilist/int8\char95{}matrix\char95{}accelerator} & 22 & 50 & 50 & 1 & 1 & 1 & 0 \\
\texttt{pe}\enspace {\scriptsize\sffamily\color{black!80} ratshgupta-guptar76/int8-systolic-mac-array} & 20 & 36 & 36 & 1 & 1 & 1 & 0 \\
\texttt{pe\char95{}array} & 147 & 288 & 288 & 1 & 1 & 1 & 0 \\
\texttt{peripheral\char95{}top} & 105 & 98 & 97 & 1 & 1 & 1 & 1 \\
\texttt{pfpu32\char95{}top}\enspace {\scriptsize\sffamily\color{black!80} litex-hub/pythondata-cpu-mor1kx} & 79 & 47 & 965 & 1 & 1 & 1 & 1 \\
\texttt{pfpu32\char95{}top}\enspace {\scriptsize\sffamily\color{black!80} openrisc/mor1kx} & 79 & 47 & 965 & 1 & 1 & 1 & 0 \\
\texttt{pfpu32\char95{}top}\enspace {\scriptsize\sffamily\color{black!80} rkrajnc/minimig-de1} & 79 & 47 & 1,025 & 1 & 1 & 1 & 0 \\
\texttt{PicoBramBridge} & 174 & 104 & 1 & 0 & 0 & 1 & 1 \\
\texttt{picorv32\char95{}axi}\enspace {\scriptsize\sffamily\color{black!80} cjhonlyone/picorv32\char95{}xilinx} & 106 & 278 & 834 & 1 & 1 & 1 & 0 \\
\texttt{picorv32\char95{}axi}\enspace {\scriptsize\sffamily\color{black!80} fanguoc2len/risc-v-computer} & 106 & 278 & 835 & 1 & 1 & 1 & 1 \\
\raisebox{\dimexpr\ht\strutbox-\height\relax}{\shortstack[l]{\texttt{picorv32\char95{}axi}\\{\scriptsize\sffamily\color{black!80} pallavibehurageek-cyber/risc-v-soc-custom-ml-accelerator}}} & 106 & 278 & 834 & 1 & 1 & 1 & 0 \\
\texttt{picorv32\char95{}axi}\enspace {\scriptsize\sffamily\color{black!80} qubeck78/riscvsocq13} & 106 & 278 & 834 & 1 & 1 & 1 & 0 \\
\texttt{picorv32\char95{}axi}\enspace {\scriptsize\sffamily\color{black!80} shaoch2001/picocpu-syncronous} & 106 & 278 & 834 & 1 & 1 & 1 & 0 \\
\texttt{picorv32\char95{}axi}\enspace {\scriptsize\sffamily\color{black!80} skiphansen/pano\char95{}hello\char95{}g1} & 106 & 278 & 834 & 1 & 1 & 1 & 1 \\
\texttt{picorv32\char95{}axi}\enspace {\scriptsize\sffamily\color{black!80} yellowrabbit/apicula} & 106 & 278 & 834 & 1 & 1 & 1 & 1 \\
\texttt{picorv32\char95{}pcpi\char95{}div}\enspace {\scriptsize\sffamily\color{black!80} mbaykenar/apis\char95{}anatolia} & 99 & 35 & 201 & 1 & 1 & 1 & 1 \\
\raisebox{\dimexpr\ht\strutbox-\height\relax}{\shortstack[l]{\texttt{picorv32\char95{}pcpi\char95{}div}\\{\scriptsize\sffamily\color{black!80} pallavibehurageek-cyber/risc-v-soc-custom-ml-accelerator}}} & 99 & 35 & 201 & 1 & 1 & 1 & 0 \\
\texttt{picorv32\char95{}pcpi\char95{}div}\enspace {\scriptsize\sffamily\color{black!80} skiphansen/pano\char95{}hello\char95{}g1} & 99 & 35 & 201 & 1 & 1 & 1 & 1 \\
\texttt{picorv32\char95{}pcpi\char95{}fast\char95{}mul} & 99 & 35 & 135 & 1 & 1 & 1 & 0 \\
\texttt{picorv32\char95{}wb}\enspace {\scriptsize\sffamily\color{black!80} cjhonlyone/picorv32\char95{}xilinx} & 102 & 239 & 936 & 1 & 1 & 1 & 0 \\
\texttt{picorv32\char95{}wb}\enspace {\scriptsize\sffamily\color{black!80} hep-soc/picorv32\char95{}socmake} & 102 & 239 & 937 & 1 & 1 & 1 & 0 \\
\texttt{picorv32\char95{}wb}\enspace {\scriptsize\sffamily\color{black!80} kunalg123/vsdflow} & 102 & 239 & 936 & 1 & 1 & 1 & 1 \\
\raisebox{\dimexpr\ht\strutbox-\height\relax}{\shortstack[l]{\texttt{picorv32\char95{}wb}\\{\scriptsize\sffamily\color{black!80} pallavibehurageek-cyber/risc-v-soc-custom-ml-accelerator}}} & 102 & 239 & 936 & 1 & 1 & 1 & 0 \\
\texttt{picorv32\char95{}wb}\enspace {\scriptsize\sffamily\color{black!80} qubeck78/riscvsocq13} & 102 & 239 & 936 & 1 & 1 & 1 & 0 \\
\texttt{picorv32\char95{}wb}\enspace {\scriptsize\sffamily\color{black!80} shaoch2001/picocpu-syncronous} & 102 & 239 & 936 & 1 & 1 & 1 & 0 \\
\texttt{picosoc\char95{}mem} & 59 & 32 & 32 & 1 & 1 & 1 & 0 \\
\texttt{picosoc\char95{}regs} & 52 & 64 & 0 & 1 & 1 & 1 & 1 \\
\texttt{piece\char95{}draw\char95{}engine} & 14 & 33 & 55 & 1 & 1 & 1 & 1 \\
\raisebox{\dimexpr\ht\strutbox-\height\relax}{\shortstack[l]{\texttt{pingpong\char95{}buffer}\enspace {\scriptsize\sffamily\color{black!80} ammar-wahidi/npu}\\{\scriptsize\sffamily\color{black!80} Backend/}}} & 41 & 34 & 261 & 1 & 1 & 1 & 0 \\
\raisebox{\dimexpr\ht\strutbox-\height\relax}{\shortstack[l]{\texttt{pingpong\char95{}buffer}\enspace {\scriptsize\sffamily\color{black!80} ammar-wahidi/npu}\\{\scriptsize\sffamily\color{black!80} RTL/}}} & 43 & 66 & 6 & 1 & 1 & 1 & 0 \\
\texttt{pipelined\char95{}booth\char95{}multiplier} & 131 & 129 & 4,612 & 1 & 1 & 1 & 0 \\
\texttt{pipelined\char95{}fmul} & 69 & 32 & 212 & 1 & 1 & 1 & 1 \\
\texttt{pipelined\char95{}multiplier} & 35 & 33 & 66 & 1 & 1 & 1 & 0 \\
\texttt{Pipelined\char95{}Processor\char95{}Dec} & 137 & 128 & 389 & 1 & 1 & 1 & 1 \\
\texttt{Pipelined\char95{}Processor\char95{}Enc} & 137 & 129 & 391 & 1 & 1 & 1 & 1 \\
\texttt{pjy\char95{}tinyriscv\char95{}soc\char95{}top} & 265 & 221 & 696 & 1 & 1 & 1 & 1 \\
\texttt{pl\char95{}reg\char95{}ir} & 99 & 96 & 96 & 1 & 1 & 1 & 1 \\
\texttt{pl\char95{}reg\char95{}pc} & 35 & 32 & 32 & 1 & 1 & 1 & 1 \\
\texttt{pl\char95{}stage\char95{}exe} & 135 & 39 & 0 & 1 & 1 & 1 & 1 \\
\texttt{plic} & 94 & 36 & 129 & 1 & 1 & 1 & 1 \\
\texttt{PlicVerilog} & 124 & 43 & 231 & 1 & 1 & 1 & 1 \\
\texttt{pm25\char95{}alert\char95{}core} & 73 & 269 & 269 & 1 & 1 & 1 & 1 \\
\texttt{pm25\char95{}uart\char95{}demo\char95{}top} & 3 & 1 & 441 & 1 & 1 & 1 & 1 \\
\bottomrule\end{tabular*}
\par

\newpage
\par\medskip\noindent \textbf{Table~\thetable\ (continued).} Pre-synthesis RTL statistics and platform coverage.\par\smallskip
\catalogheader
\texttt{pm32} & 67 & 65 & 170 & 1 & 1 & 1 & 1 \\
\texttt{polar\char95{}map} & 559 & 16 & 0 & 1 & 1 & 1 & 1 \\
\texttt{poly1305} & 44 & 32 & 2,701 & 1 & 1 & 1 & 0 \\
\texttt{poly1305\char95{}core} & 394 & 129 & 2,692 & 1 & 1 & 1 & 0 \\
\texttt{poly1305\char95{}final} & 291 & 129 & 583 & 1 & 1 & 1 & 0 \\
\texttt{poly1305\char95{}mulacc} & 483 & 65 & 132 & 1 & 1 & 1 & 0 \\
\texttt{poly1305\char95{}pblock} & 451 & 161 & 1,401 & 1 & 1 & 1 & 0 \\
\texttt{pong\char95{}top} & 13 & 48 & 392 & 1 & 1 & 1 & 0 \\
\texttt{port\char95{}2\char95{}ram} & 44 & 16 & 16 & 1 & 1 & 1 & 0 \\
\texttt{PPU} & 24 & 77 & 391 & 1 & 1 & 1 & 0 \\
\texttt{ppu} & 23 & 44 & 332 & 1 & 1 & 1 & 1 \\
\texttt{prim\char95{}divider\char95{}32bit} & 69 & 67 & 330 & 1 & 1 & 1 & 1 \\
\texttt{prim\char95{}multiplier\char95{}32x32} & 64 & 64 & 0 & 1 & 1 & 1 & 1 \\
\texttt{prim\char95{}multiplier\char95{}32x32\char95{}pipelined} & 70 & 66 & 517 & 1 & 1 & 1 & 1 \\
\texttt{prim\char95{}shifter\char95{}64bit} & 130 & 64 & 0 & 1 & 1 & 1 & 1 \\
\texttt{prince} & 44 & 32 & 646 & 1 & 1 & 1 & 1 \\
\texttt{prince\char95{}core} & 196 & 65 & 452 & 1 & 1 & 1 & 1 \\
\texttt{proc}\enspace {\scriptsize\sffamily\color{black!80} asiflevi/simple-processor-systemverilog} & 12 & 10 & 101 & 1 & 1 & 1 & 1 \\
\texttt{proc}\enspace {\scriptsize\sffamily\color{black!80} vivofiftykfc/fpga-busicdc-2025} & 17 & 9 & 55 & 1 & 1 & 1 & 1 \\
\texttt{proc\char95{}gray} & 20 & 17 & 17 & 1 & 1 & 1 & 0 \\
\raisebox{\dimexpr\ht\strutbox-\height\relax}{\shortstack[l]{\texttt{processor}\enspace {\scriptsize\sffamily\color{black!80} isbogdanov/riscv-core-dv-uvm}\\{\scriptsize\sffamily\color{black!80} original\char95{}code/}}} & 66 & 108 & 1,056 & 1 & 1 & 1 & 1 \\
\raisebox{\dimexpr\ht\strutbox-\height\relax}{\shortstack[l]{\texttt{processor}\enspace {\scriptsize\sffamily\color{black!80} isbogdanov/riscv-core-dv-uvm}\\{\scriptsize\sffamily\color{black!80} rtl/}}} & 66 & 136 & 1,056 & 1 & 1 & 1 & 1 \\
\texttt{prog\char95{}cache} & 60 & 63 & 44 & 1 & 1 & 1 & 0 \\
\texttt{program\char95{}counter} & 38 & 32 & 32 & 1 & 1 & 1 & 1 \\
\texttt{ProgramCounter} & 21 & 16 & 16 & 1 & 1 & 1 & 1 \\
\texttt{project\char95{}v2} & 19 & 24 & 114 & 1 & 1 & 1 & 0 \\
\texttt{PS2Controller} & 38 & 33 & 90 & 1 & 1 & 1 & 0 \\
\texttt{ps2keyboard} & 17 & 30 & 125 & 1 & 1 & 1 & 1 \\
\texttt{pu\char95{}or1k\char95{}branch\char95{}predictor\char95{}gshare} & 42 & 1 & 21 & 1 & 1 & 1 & 1 \\
\texttt{pu\char95{}or1k\char95{}pfpu32\char95{}top} & 79 & 47 & 1,025 & 1 & 1 & 1 & 1 \\
\texttt{pu\char95{}or1k\char95{}pfpu64\char95{}top} & 143 & 79 & 1,281 & 1 & 1 & 1 & 1 \\
\texttt{pulsar\char95{}core} & 66 & 101 & 1,169 & 1 & 1 & 1 & 1 \\
\texttt{pulsar\char95{}sc\char95{}core} & 66 & 101 & 606 & 1 & 1 & 1 & 1 \\
\texttt{Puzzle1} & 18 & 14 & 21 & 1 & 1 & 1 & 0 \\
\texttt{pwm} & 2 & 1 & 15 & 1 & 1 & 1 & 0 \\
\texttt{pwm\char95{}core} & 67 & 1 & 33 & 1 & 1 & 1 & 0 \\
\texttt{PWM\char95{}Timer\char95{}TOP} & 55 & 18 & 109 & 1 & 1 & 1 & 1 \\
\texttt{pwm\char95{}top} & 367 & 240 & 1,452 & 1 & 1 & 1 & 1 \\
\texttt{q1} & 63 & 62 & 123 & 1 & 1 & 1 & 1 \\
\texttt{q12\char95{}complex\char95{}add} & 545 & 281 & 0 & 1 & 1 & 1 & 0 \\
\texttt{q12\char95{}complex\char95{}mul} & 512 & 552 & 0 & 1 & 0 & 0 & 0 \\
\texttt{q15\char95{}source\char95{}mux\char95{}axi} & 159 & 75 & 128 & 1 & 1 & 1 & 1 \\
\texttt{q2} & 3 & 6 & 15 & 1 & 1 & 1 & 1 \\
\texttt{q3} & 12 & 10 & 21 & 1 & 1 & 1 & 1 \\
\texttt{q4} & 20 & 9 & 26 & 1 & 1 & 1 & 1 \\
\texttt{QL\char95{}DSP2\char95{}MULT} & 49 & 38 & 325 & 1 & 1 & 1 & 1 \\
\texttt{qoi\char95{}compress} & 30 & 37 & 376 & 1 & 1 & 1 & 1 \\
\texttt{qoi\char95{}decoder} & 71 & 28 & 605 & 1 & 1 & 1 & 1 \\
\texttt{qoi\char95{}encoder} & 30 & 70 & 655 & 1 & 1 & 1 & 1 \\
\texttt{qpsk} & 129 & 2,048 & 2,048 & 0 & 0 & 1 & 0 \\
\texttt{qpsk\char95{}signal\char95{}128} & 129 & 2,048 & 2,048 & 0 & 0 & 1 & 0 \\
\texttt{qspim\char95{}clkgen} & 9 & 4 & 16 & 1 & 1 & 1 & 1 \\
\texttt{qspim\char95{}ctrl} & 138 & 96 & 251 & 1 & 1 & 1 & 1 \\
\texttt{qspim\char95{}regs} & 118 & 298 & 361 & 1 & 1 & 1 & 1 \\
\texttt{qspim\char95{}rx} & 29 & 35 & 102 & 1 & 1 & 1 & 1 \\
\texttt{QueueModule\char95{}i2c} & 12 & 10 & 9 & 1 & 1 & 1 & 0 \\
\texttt{QueueModule\char95{}uart} & 16 & 14 & 9 & 1 & 1 & 1 & 0 \\
\bottomrule\end{tabular*}
\par

\newpage
\par\medskip\noindent \textbf{Table~\thetable\ (continued).} Pre-synthesis RTL statistics and platform coverage.\par\smallskip
\catalogheader
\texttt{QueueModuleled} & 28 & 26 & 5 & 1 & 1 & 1 & 0 \\
\texttt{radix2} & 70 & 68 & 142 & 1 & 1 & 1 & 0 \\
\texttt{ram\char95{}8x4} & 9 & 4 & 4 & 1 & 1 & 1 & 0 \\
\texttt{RAM\char95{}Design} & 16 & 8 & 8 & 1 & 1 & 1 & 0 \\
\texttt{ram\char95{}dut} & 15 & 8 & 136 & 1 & 1 & 1 & 0 \\
\texttt{ram\char95{}image} & 22 & 8 & 8 & 1 & 0 & 1 & 0 \\
\texttt{RAM\char95{}IO} & 189 & 205 & 44 & 1 & 1 & 1 & 1 \\
\texttt{ram\char95{}one\char95{}port} & 43 & 32 & 32 & 1 & 1 & 1 & 0 \\
\texttt{ram\char95{}tester} & 157 & 175 & 1,027 & 1 & 1 & 1 & 0 \\
\texttt{raminfr} & 18 & 8 & 0 & 1 & 1 & 1 & 0 \\
\texttt{rand\char95{}gen} & 3 & 8 & 139 & 1 & 1 & 1 & 1 \\
\texttt{rat} & 75 & 57 & 673 & 1 & 0 & 1 & 0 \\
\texttt{rc4} & 29 & 11 & 61 & 1 & 1 & 1 & 0 \\
\texttt{RCFilter} & 4 & 1 & 9 & 1 & 1 & 1 & 0 \\
\texttt{reaction\char95{}timer} & 20 & 19 & 62 & 1 & 1 & 1 & 1 \\
\texttt{recodedFloatNCompare} & 130 & 4 & 0 & 1 & 1 & 1 & 0 \\
\texttt{reg\char95{}file}\enspace {\scriptsize\sffamily\color{black!80} mkartsiotis/prometheus\char95{}cpu} & 49 & 64 & 0 & 1 & 1 & 1 & 0 \\
\texttt{reg\char95{}file}\enspace {\scriptsize\sffamily\color{black!80} nikolapapa/riscv-inregistercpu} & 168 & 99 & 1,056 & 1 & 1 & 1 & 1 \\
\texttt{reg\char95{}file}\enspace {\scriptsize\sffamily\color{black!80} peteradel3323/digital\char95{}system} & 23 & 16 & 144 & 1 & 1 & 1 & 1 \\
\texttt{reg\char95{}file}\enspace {\scriptsize\sffamily\color{black!80} shass27/rv32i-soc} & 50 & 64 & 0 & 1 & 1 & 1 & 1 \\
\texttt{reg\char95{}row} & 140 & 162 & 32 & 1 & 1 & 1 & 1 \\
\texttt{regfile}\enspace {\scriptsize\sffamily\color{black!80} charan6556/riscv-32i} & 50 & 64 & 1,024 & 1 & 1 & 1 & 0 \\
\texttt{regfile}\enspace {\scriptsize\sffamily\color{black!80} csail-csg/connectal} & 15 & 8 & 34 & 1 & 1 & 1 & 1 \\
\texttt{regfile}\enspace {\scriptsize\sffamily\color{black!80} kanndil/lighter} & 49 & 64 & 0 & 1 & 1 & 1 & 1 \\
\texttt{register\char95{}bank} & 1,038 & 1,025 & 1,024 & 0 & 0 & 1 & 1 \\
\texttt{Register\char95{}File} & 13 & 8 & 16 & 1 & 1 & 1 & 0 \\
\texttt{register\char95{}file} & 49 & 64 & 0 & 1 & 1 & 1 & 1 \\
\texttt{register\char95{}file\char95{}1r\char95{}1w} & 78 & 64 & 65 & 1 & 1 & 1 & 1 \\
\texttt{register\char95{}file\char95{}1r\char95{}1w\char95{}all} & 86 & 2,112 & 2,112 & 1 & 1 & 1 & 0 \\
\texttt{register\char95{}file\char95{}1w\char95{}64b\char95{}1r\char95{}32b} & 79 & 32 & 67 & 1 & 1 & 1 & 1 \\
\texttt{register\char95{}file\char95{}1w\char95{}64b\char95{}multi\char95{}port\char95{}read\char95{}32b} & 100 & 128 & 268 & 1 & 1 & 1 & 1 \\
\texttt{register\char95{}file\char95{}1w\char95{}multi\char95{}port\char95{}read} & 53 & 64 & 66 & 1 & 1 & 1 & 0 \\
\texttt{register\char95{}file\char95{}2r\char95{}1w\char95{}asymm} & 56 & 128 & 1,061 & 1 & 1 & 1 & 1 \\
\texttt{register\char95{}file\char95{}top} & 575 & 651 & 2,116 & 1 & 1 & 1 & 0 \\
\texttt{registerfile} & 14 & 8 & 32 & 1 & 0 & 1 & 1 \\
\texttt{relu\char95{}unit} & 35 & 39 & 38 & 1 & 1 & 0 & 0 \\
\texttt{RequestBlock1CH\char95{}BRIDGE} & 1,908 & 150 & 4 & 0 & 0 & 1 & 0 \\
\texttt{residue} & 90 & 58 & 53 & 1 & 1 & 1 & 0 \\
\texttt{ResponseTree\char95{}BRIDGE} & 672 & 42 & 0 & 0 & 1 & 1 & 0 \\
\texttt{retro} & 11 & 25 & 296 & 1 & 1 & 1 & 1 \\
\texttt{rf\char95{}stage} & 154 & 105 & 1,060 & 1 & 1 & 1 & 1 \\
\texttt{rfa} & 12 & 25 & 4 & 1 & 1 & 1 & 1 \\
\texttt{rgb\char95{}mixer} & 8 & 3 & 108 & 1 & 1 & 1 & 0 \\
\texttt{rgb\char95{}to\char95{}gray} & 29 & 11 & 10 & 1 & 1 & 1 & 0 \\
\texttt{rggen\char95{}apb\char95{}adapter} & 88 & 109 & 35 & 1 & 1 & 1 & 1 \\
\texttt{rggen\char95{}avalon\char95{}adapter} & 84 & 110 & 36 & 1 & 1 & 1 & 1 \\
\texttt{rggen\char95{}axi4lite\char95{}adapter} & 103 & 118 & 94 & 1 & 1 & 1 & 1 \\
\texttt{rggen\char95{}native\char95{}adapter} & 85 & 110 & 36 & 1 & 1 & 1 & 1 \\
\texttt{RIOT} & 37 & 25 & 82 & 1 & 1 & 1 & 0 \\
\texttt{riscv} & 2 & 42 & 32 & 1 & 1 & 1 & 1 \\
\texttt{riscv\char95{}core}\enspace {\scriptsize\sffamily\color{black!80} ultraembedded/core\char95{}uriscv} & 148 & 119 & 766 & 1 & 1 & 1 & 1 \\
\texttt{riscv\char95{}core}\enspace {\scriptsize\sffamily\color{black!80} ultraembedded/riscv} & 148 & 119 & 2,611 & 1 & 1 & 1 & 1 \\
\texttt{riscv\char95{}crypto\char95{}aes\char95{}sbox} & 9 & 8 & 0 & 1 & 1 & 1 & 0 \\
\texttt{riscv\char95{}crypto\char95{}aes\char95{}sm4\char95{}sbox} & 11 & 8 & 0 & 1 & 1 & 1 & 0 \\
\texttt{roll} & 32 & 32 & 0 & 1 & 1 & 1 & 0 \\
\texttt{rom} & 141 & 66 & 3 & 1 & 1 & 1 & 1 \\
\texttt{rom\char95{}divide} & 9 & 16 & 16 & 1 & 1 & 1 & 0 \\
\texttt{rommul\char95{}bcd}\enspace {\scriptsize\sffamily\color{black!80} jjchico/verilog-course.v} & 8 & 8 & 0 & 1 & 1 & 1 & 1 \\
\texttt{rommul\char95{}bcd}\enspace {\scriptsize\sffamily\color{black!80} wocanilo/curso-verilog.v} & 8 & 8 & 0 & 1 & 1 & 1 & 0 \\
\bottomrule\end{tabular*}
\par

\newpage
\par\medskip\noindent \textbf{Table~\thetable\ (continued).} Pre-synthesis RTL statistics and platform coverage.\par\smallskip
\catalogheader
\texttt{root\char95{}newton24} & 28 & 65 & 230 & 1 & 1 & 1 & 1 \\
\texttt{rotate\char95{}mapper} & 36 & 25 & 99 & 1 & 1 & 1 & 0 \\
\texttt{Rounder} & 32 & 32 & 0 & 1 & 1 & 1 & 1 \\
\texttt{router\char95{}top} & 14 & 29 & 119 & 1 & 1 & 1 & 0 \\
\texttt{rptr\char95{}empty} & 8 & 11 & 12 & 1 & 1 & 1 & 1 \\
\texttt{rr\char95{}arbiter} & 6 & 5 & 2 & 0 & 1 & 1 & 0 \\
\texttt{rs232} & 13 & 9 & 60 & 1 & 1 & 1 & 1 \\
\texttt{rtcclock} & 45 & 82 & 736 & 1 & 1 & 1 & 0 \\
\texttt{rtcgps} & 77 & 37 & 543 & 1 & 1 & 1 & 0 \\
\texttt{rtclight}\enspace {\scriptsize\sffamily\color{black!80} zipcpu/rtcclock} & 44 & 37 & 518 & 1 & 1 & 1 & 0 \\
\texttt{rtclight}\enspace {\scriptsize\sffamily\color{black!80} zipcpu/zipversa} & 44 & 36 & 518 & 1 & 1 & 1 & 0 \\
\texttt{rtfce\char95{}top} & 19 & 24 & 121 & 1 & 1 & 1 & 0 \\
\texttt{rtl\char95{}model} & 85 & 47 & 122 & 1 & 1 & 1 & 0 \\
\texttt{ruru} & 35 & 18 & 513 & 1 & 1 & 1 & 0 \\
\texttt{rv32\char95{}regfile} & 49 & 64 & 0 & 1 & 1 & 1 & 0 \\
\texttt{rv32i\char95{}branch\char95{}predictor} & 109 & 82 & 4,168 & 1 & 1 & 1 & 1 \\
\texttt{rv32i\char95{}btb} & 99 & 33 & 3,648 & 1 & 1 & 1 & 1 \\
\texttt{rv32i\char95{}core} & 76 & 282 & 6,230 & 1 & 1 & 1 & 0 \\
\texttt{rv32i\char95{}gshare} & 77 & 9 & 8 & 1 & 1 & 1 & 1 \\
\texttt{rv32i\char95{}main\char95{}mem} & 66 & 32 & 0 & 1 & 0 & 1 & 0 \\
\texttt{rv32i\char95{}pc} & 68 & 32 & 32 & 1 & 1 & 1 & 1 \\
\texttt{RV32ICore} & 174 & 152 & 422 & 1 & 1 & 1 & 0 \\
\texttt{rv\char95{}custom\char95{}ascon\char95{}if} & 99 & 35 & 1,006 & 1 & 1 & 1 & 1 \\
\texttt{rv\char95{}decode} & 130 & 170 & 1,194 & 1 & 1 & 1 & 1 \\
\texttt{rv\char95{}io\char95{}gpio} & 90 & 67 & 353 & 1 & 1 & 1 & 1 \\
\texttt{rv\char95{}io\char95{}timer} & 94 & 132 & 149 & 1 & 1 & 1 & 1 \\
\texttt{rv\char95{}plic\char95{}gateway} & 130 & 32 & 96 & 1 & 1 & 1 & 1 \\
\texttt{rvcorep} & 3 & 5 & 987 & 1 & 1 & 1 & 0 \\
\texttt{rvfi\char95{}wrapper} & 2 & 383 & 97 & 1 & 1 & 1 & 1 \\
\texttt{rx\char95{}offset\char95{}cal\char95{}fsm} & 104 & 442 & 2,392 & 1 & 1 & 1 & 1 \\
\texttt{rxuart}\enspace {\scriptsize\sffamily\color{black!80} teotro/qc-tee} & 34 & 13 & 118 & 1 & 1 & 1 & 1 \\
\texttt{rxuart}\enspace {\scriptsize\sffamily\color{black!80} wuxx/learn-fpga} & 4 & 9 & 22 & 1 & 1 & 1 & 0 \\
\texttt{s32\char95{}eeprom93c46} & 35 & 18 & 123 & 1 & 1 & 1 & 0 \\
\texttt{s32\char95{}fb\char95{}if} & 149 & 148 & 360 & 1 & 0 & 0 & 0 \\
\texttt{s32\char95{}palette\char95{}plane\char95{}ram} & 30 & 2 & 2 & 1 & 1 & 1 & 0 \\
\texttt{s32\char95{}sprite} & 172 & 99 & 1,141 & 1 & 1 & 1 & 0 \\
\texttt{SA\char95{}NxN} & 260 & 512 & 12,160 & 1 & 0 & 1 & 0 \\
\texttt{SA\char95{}NxN\char95{}top} & 133 & 259 & 4,135 & 1 & 1 & 1 & 0 \\
\texttt{sar\char95{}adc\char95{}fpga\char95{}demo\char95{}top} & 5 & 4 & 53 & 1 & 1 & 1 & 1 \\
\texttt{sata\char95{}phyinit} & 6 & 5 & 57 & 1 & 1 & 1 & 0 \\
\texttt{satalnk\char95{}rxpacket} & 39 & 35 & 221 & 1 & 1 & 1 & 0 \\
\texttt{satalnk\char95{}txpacket} & 37 & 36 & 155 & 1 & 1 & 1 & 0 \\
\texttt{satatrn\char95{}rxregfis} & 39 & 68 & 145 & 1 & 1 & 1 & 0 \\
\texttt{SB\char95{}RAM40\char95{}4KNR} & 60 & 16 & 16 & 1 & 1 & 1 & 0 \\
\texttt{sb\char95{}with\char95{}cfg} & 69 & 67 & 44 & 1 & 1 & 1 & 0 \\
\texttt{sbox\char95{}ne\char95{}S} & 53 & 14 & 41 & 1 & 1 & 1 & 1 \\
\texttt{sc\char95{}config\char95{}top} & 109 & 289 & 256 & 1 & 1 & 1 & 0 \\
\texttt{scandoubler\char95{}sdram}\enspace {\scriptsize\sffamily\color{black!80} mist-devel/mist-modules} & 135 & 73 & 159 & 1 & 1 & 1 & 0 \\
\texttt{scandoubler\char95{}sdram}\enspace {\scriptsize\sffamily\color{black!80} teiram/mist-modules} & 135 & 73 & 160 & 1 & 1 & 1 & 1 \\
\texttt{sch\char95{}entry} & 163 & 56 & 54 & 1 & 1 & 1 & 0 \\
\texttt{sch\char95{}table} & 108 & 63 & 216 & 1 & 1 & 1 & 0 \\
\texttt{scoreboard\char95{}allocator} & 8 & 6 & 16 & 1 & 1 & 1 & 1 \\
\texttt{scrambler\char95{}top} & 53 & 41 & 241 & 1 & 1 & 1 & 0 \\
\texttt{sd\char95{}card} & 58 & 46 & 437 & 1 & 1 & 1 & 1 \\
\texttt{sd\char95{}link} & 62 & 976 & 1,839 & 1 & 1 & 1 & 0 \\
\texttt{sd\char95{}mgr} & 233 & 197 & 311 & 1 & 1 & 1 & 0 \\
\texttt{sd\char95{}rw} & 44 & 27 & 400 & 1 & 1 & 1 & 0 \\
\texttt{sddma\char95{}s2mm} & 173 & 105 & 194 & 1 & 1 & 1 & 1 \\
\bottomrule\end{tabular*}
\par

\newpage
\par\medskip\noindent \textbf{Table~\thetable\ (continued).} Pre-synthesis RTL statistics and platform coverage.\par\smallskip
\catalogheader
\texttt{sdram\char95{}axi} & 152 & 90 & 409 & 1 & 1 & 1 & 0 \\
\texttt{sdspi} & 46 & 70 & 822 & 1 & 1 & 1 & 0 \\
\texttt{secnotas} & 1 & 2 & 106 & 1 & 1 & 1 & 1 \\
\texttt{SEED} & 262 & 259 & 339 & 1 & 1 & 1 & 0 \\
\texttt{sega\char95{}joystick\char95{}6b} & 16 & 24 & 62 & 1 & 1 & 1 & 1 \\
\texttt{Segment} & 35 & 16 & 37 & 1 & 1 & 1 & 1 \\
\texttt{seq\char95{}rgf} & 47 & 180 & 146 & 1 & 1 & 1 & 1 \\
\texttt{ser\char95{}shift} & 37 & 1 & 32 & 1 & 1 & 1 & 0 \\
\texttt{serialGPIO} & 10 & 9 & 77 & 1 & 1 & 1 & 0 \\
\texttt{serializer\char95{}deserializer} & 55 & 23 & 43 & 1 & 1 & 1 & 0 \\
\texttt{SerialReceiver} & 4 & 9 & 26 & 1 & 1 & 1 & 1 \\
\texttt{SerialTX} & 10 & 2 & 28 & 1 & 1 & 1 & 1 \\
\texttt{serv\char95{}rf\char95{}top}\enspace {\scriptsize\sffamily\color{black!80} adithyasunil26/serv} & 69 & 103 & 198 & 1 & 1 & 1 & 0 \\
\texttt{serv\char95{}rf\char95{}top}\enspace {\scriptsize\sffamily\color{black!80} mole99/fabulous\char95{}fabric} & 102 & 171 & 186 & 1 & 1 & 1 & 1 \\
\texttt{serv\char95{}rf\char95{}top}\enspace {\scriptsize\sffamily\color{black!80} olofk/serv} & 102 & 171 & 186 & 1 & 1 & 1 & 1 \\
\raisebox{\dimexpr\ht\strutbox-\height\relax}{\shortstack[l]{\texttt{serv\char95{}rf\char95{}top}\\{\scriptsize\sffamily\color{black!80} yongatek/caravel\char95{}yonga-serv-accelerator}}} & 102 & 171 & 185 & 1 & 1 & 1 & 1 \\
\texttt{serv\char95{}top} & 69 & 103 & 424 & 1 & 1 & 1 & 0 \\
\texttt{servo\char95{}1bit} & 2 & 1 & 28 & 1 & 1 & 1 & 0 \\
\texttt{setun70} & 9 & 9 & 101 & 1 & 1 & 1 & 0 \\
\texttt{setun70\char95{}phys} & 15 & 15 & 100 & 1 & 1 & 1 & 0 \\
\texttt{seven\char95{}seg\char95{}driver} & 18 & 12 & 18 & 1 & 1 & 1 & 0 \\
\texttt{seven\char95{}segment\char95{}seconds} & 27 & 7 & 52 & 1 & 1 & 1 & 1 \\
\texttt{sevensegtimer} & 42 & 15 & 19 & 1 & 1 & 1 & 1 \\
\texttt{sfifo} & 12 & 15 & 17 & 1 & 1 & 1 & 0 \\
\texttt{sfp\char95{}ddmi} & 4 & 19 & 48 & 1 & 1 & 1 & 1 \\
\texttt{sha1} & 44 & 33 & 1,525 & 1 & 1 & 1 & 0 \\
\texttt{sha256}\enspace {\scriptsize\sffamily\color{black!80} dlong205/ro\char95{}puf\char95{}for\char95{}keygen} & 44 & 33 & 1,812 & 1 & 1 & 1 & 0 \\
\texttt{sha256}\enspace {\scriptsize\sffamily\color{black!80} sarkar22/sha256} & 515 & 257 & 1,032 & 1 & 1 & 1 & 0 \\
\raisebox{\dimexpr\ht\strutbox-\height\relax}{\shortstack[l]{\texttt{sha256}\\{\scriptsize\sffamily\color{black!80} svishwanath29/hardware-implementation-of-sha-256-}\\{\scriptsize\sffamily\color{black!80} cryptographic-hash-algorithm}}} & 44 & 33 & 1,806 & 1 & 1 & 1 & 0 \\
\texttt{sha256\char95{}axi4} & 65 & 42 & 1,817 & 1 & 1 & 1 & 1 \\
\texttt{sha256\char95{}stream} & 517 & 258 & 1,034 & 1 & 1 & 1 & 1 \\
\texttt{sha256\char95{}transform} & 776 & 256 & 12,544 & 1 & 1 & 1 & 0 \\
\texttt{sha3\char95{}512} & 259 & 513 & 2,139 & 1 & 1 & 1 & 0 \\
\texttt{sha512} & 44 & 33 & 3,673 & 1 & 1 & 1 & 0 \\
\texttt{shadow\char95{}register\char95{}pair} & 13 & 16 & 16 & 1 & 1 & 1 & 1 \\
\texttt{shake256} & 267 & 1,537 & 3,168 & 1 & 1 & 1 & 0 \\
\texttt{shake256\char95{}sponge} & 1,157 & 1,091 & 6,479 & 1 & 1 & 1 & 0 \\
\texttt{shared\char95{}pool} & 1,043 & 718 & 28 & 0 & 0 & 1 & 0 \\
\texttt{SharedKESTop} & 2,614 & 1,536 & 8,280 & 1 & 1 & 0 & 0 \\
\texttt{ShellTop\char95{}fsm} & 70 & 69 & 68 & 1 & 0 & 0 & 0 \\
\texttt{shift\char95{}add\char95{}multiplier} & 19 & 18 & 50 & 1 & 1 & 1 & 0 \\
\texttt{shift\char95{}reg} & 3 & 151 & 302 & 1 & 1 & 1 & 1 \\
\raisebox{\dimexpr\ht\strutbox-\height\relax}{\shortstack[l]{\texttt{shift\char95{}register}\\{\scriptsize\sffamily\color{black!80} heichips/heichips26-digital-workshop}}} & 3 & 1 & 256 & 1 & 1 & 1 & 1 \\
\texttt{shift\char95{}register}\enspace {\scriptsize\sffamily\color{black!80} mshr-h/vscode-verilog-hdl-support} & 11 & 8 & 128 & 1 & 1 & 1 & 0 \\
\texttt{sie}\enspace {\scriptsize\sffamily\color{black!80} fossi-foundation/ef\char95{}usb\char95{}cdc} & 28 & 35 & 175 & 1 & 1 & 1 & 1 \\
\texttt{sie}\enspace {\scriptsize\sffamily\color{black!80} vyges-ip/usb-cdc} & 155 & 35 & 204 & 1 & 1 & 1 & 0 \\
\texttt{SigmaDeltaPhasedArray128Buf} & 10 & 2 & 128 & 1 & 1 & 1 & 0 \\
\texttt{signal\char95{}generator} & 2 & 34 & 66 & 1 & 1 & 1 & 1 \\
\texttt{SIMDmultiply} & 35 & 16 & 0 & 1 & 1 & 1 & 0 \\
\raisebox{\dimexpr\ht\strutbox-\height\relax}{\shortstack[l]{\texttt{simple}\enspace {\scriptsize\sffamily\color{black!80} xenonymdotcom/gatemate}\\{\scriptsize\sffamily\color{black!80} simple\char95{}001/}}} & 2 & 2 & 23 & 1 & 1 & 1 & 1 \\
\raisebox{\dimexpr\ht\strutbox-\height\relax}{\shortstack[l]{\texttt{simple}\enspace {\scriptsize\sffamily\color{black!80} xenonymdotcom/gatemate}\\{\scriptsize\sffamily\color{black!80} simple\char95{}sv/}}} & 2 & 2 & 23 & 1 & 1 & 1 & 1 \\
\texttt{simple\char95{}cpu} & 35 & 135 & 462 & 1 & 1 & 1 & 0 \\
\texttt{simple\char95{}dual\char95{}port\char95{}ram} & 271 & 256 & 256 & 1 & 1 & 1 & 0 \\
\texttt{simple\char95{}fifo} & 68 & 74 & 76 & 1 & 1 & 1 & 0 \\
\bottomrule\end{tabular*}
\par

\newpage
\par\medskip\noindent \textbf{Table~\thetable\ (continued).} Pre-synthesis RTL statistics and platform coverage.\par\smallskip
\catalogheader
\texttt{simple\char95{}glitcher} & 99 & 2 & 100 & 1 & 1 & 1 & 1 \\
\texttt{simple\char95{}gmii\char95{}top} & 41 & 20 & 102 & 1 & 1 & 1 & 0 \\
\texttt{simple\char95{}risc\char95{}cpu} & 2 & 8 & 29 & 1 & 0 & 0 & 1 \\
\texttt{simpledma} & 26 & 38 & 118 & 1 & 1 & 1 & 1 \\
\texttt{sine\char95{}dds} & 69 & 35 & 326 & 1 & 1 & 1 & 1 \\
\texttt{single\char95{}stage\char95{}pipeline\char95{}reg} & 36 & 34 & 33 & 1 & 1 & 1 & 1 \\
\texttt{sirv\char95{}flash\char95{}qspi\char95{}top} & 140 & 79 & 344 & 1 & 1 & 1 & 0 \\
\texttt{sirv\char95{}gnrl\char95{}ram} & 58 & 32 & 15 & 1 & 1 & 1 & 1 \\
\texttt{sirv\char95{}pwm16\char95{}core} & 252 & 248 & 117 & 1 & 1 & 1 & 1 \\
\texttt{sirv\char95{}pwm8\char95{}core} & 212 & 208 & 77 & 1 & 1 & 1 & 1 \\
\texttt{sirv\char95{}qspi\char95{}1cs\char95{}top} & 73 & 45 & 153 & 1 & 1 & 1 & 0 \\
\texttt{sixtyfourbitscarrylookaheadadder} & 129 & 65 & 0 & 1 & 1 & 1 & 1 \\
\texttt{skid\char95{}buffer} & 12 & 10 & 20 & 1 & 1 & 1 & 1 \\
\texttt{sky130\char95{}sram\char95{}2kbyte\char95{}1rw1r\char95{}32x512\char95{}8} & 59 & 64 & 64 & 1 & 0 & 1 & 0 \\
\texttt{slice\char95{}and\char95{}align} & 40 & 33 & 0 & 1 & 1 & 1 & 0 \\
\texttt{sliding\char95{}window} & 166 & 131 & 94 & 1 & 1 & 1 & 0 \\
\texttt{slink\char95{}attributes} & 103 & 278 & 448 & 1 & 1 & 1 & 0 \\
\texttt{smart\char95{}home\char95{}soc} & 15 & 8 & 48 & 1 & 1 & 1 & 1 \\
\texttt{smart\char95{}street\char95{}light\char95{}controller} & 7 & 4 & 36 & 1 & 1 & 1 & 1 \\
\texttt{smoke\char95{}top} & 1 & 1 & 25 & 1 & 1 & 1 & 0 \\
\raisebox{\dimexpr\ht\strutbox-\height\relax}{\shortstack[l]{\texttt{snake}\\{\scriptsize\sffamily\color{black!80} jz-aulakh/snake-and-apple-game-implementation-on-de-10-}\\{\scriptsize\sffamily\color{black!80} standard-board-using-vga}}} & 7 & 43 & 731 & 1 & 1 & 1 & 1 \\
\texttt{snake}\enspace {\scriptsize\sffamily\color{black!80} rameenfatimaali/verilog-snake-game-on-fpga} & 6 & 43 & 724 & 1 & 1 & 1 & 0 \\
\texttt{snix\char95{}axi\char95{}cdma} & 191 & 244 & 897 & 1 & 1 & 1 & 0 \\
\texttt{snix\char95{}axi\char95{}cdma\char95{}csr} & 83 & 297 & 376 & 0 & 1 & 1 & 0 \\
\texttt{snix\char95{}axi\char95{}dma} & 258 & 311 & 1,437 & 1 & 1 & 1 & 0 \\
\texttt{snix\char95{}axi\char95{}dma\char95{}csr} & 83 & 553 & 632 & 0 & 0 & 1 & 0 \\
\texttt{snix\char95{}axi\char95{}mm2mm} & 195 & 204 & 397 & 1 & 1 & 1 & 0 \\
\texttt{snix\char95{}axi\char95{}mm2s} & 155 & 131 & 335 & 1 & 1 & 1 & 0 \\
\texttt{snix\char95{}axi\char95{}multi\char95{}vdma} & 242 & 388 & 2,077 & 1 & 1 & 1 & 0 \\
\texttt{snix\char95{}axi\char95{}multi\char95{}vdma\char95{}frame\char95{}store} & 105 & 111 & 18 & 1 & 1 & 1 & 0 \\
\texttt{snix\char95{}axi\char95{}s2mm} & 156 & 141 & 358 & 1 & 1 & 1 & 0 \\
\texttt{snix\char95{}axi\char95{}vdma} & 199 & 298 & 1,662 & 1 & 1 & 1 & 0 \\
\texttt{snix\char95{}axi\char95{}vdma\char95{}frame\char95{}store} & 108 & 75 & 10 & 1 & 1 & 1 & 0 \\
\texttt{snix\char95{}axi\char95{}vdma\char95{}mm2s} & 186 & 107 & 379 & 1 & 1 & 1 & 0 \\
\texttt{snix\char95{}axi\char95{}vdma\char95{}s2mm} & 192 & 108 & 509 & 1 & 1 & 1 & 0 \\
\texttt{snix\char95{}axil\char95{}gpio} & 115 & 51 & 286 & 1 & 1 & 1 & 0 \\
\texttt{snix\char95{}axil\char95{}register} & 51 & 553 & 632 & 0 & 0 & 1 & 0 \\
\texttt{snix\char95{}axis\char95{}afifo} & 39 & 35 & 79 & 1 & 1 & 1 & 0 \\
\texttt{snix\char95{}axis\char95{}arbiter} & 47 & 15 & 21 & 1 & 1 & 1 & 0 \\
\texttt{snix\char95{}axis\char95{}downsizer} & 41 & 12 & 42 & 1 & 1 & 1 & 0 \\
\texttt{snix\char95{}axis\char95{}fifo} & 38 & 36 & 85 & 1 & 1 & 1 & 0 \\
\texttt{snix\char95{}axis\char95{}register} & 14 & 12 & 22 & 1 & 1 & 1 & 0 \\
\texttt{snix\char95{}axis\char95{}rr\char95{}converter} & 41 & 57 & 86 & 1 & 1 & 1 & 0 \\
\texttt{snix\char95{}axis\char95{}rr\char95{}downsizer} & 32 & 21 & 45 & 1 & 1 & 1 & 0 \\
\texttt{snix\char95{}axis\char95{}upsizer} & 14 & 39 & 76 & 1 & 1 & 1 & 0 \\
\texttt{snix\char95{}register\char95{}slice} & 36 & 34 & 66 & 1 & 1 & 1 & 0 \\
\texttt{snix\char95{}sync\char95{}fifo} & 36 & 39 & 81 & 1 & 1 & 1 & 0 \\
\texttt{snix\char95{}uart\char95{}axil\char95{}master} & 44 & 106 & 419 & 1 & 1 & 1 & 0 \\
\texttt{snix\char95{}uart\char95{}axil\char95{}slave} & 52 & 42 & 321 & 1 & 1 & 1 & 0 \\
\texttt{snix\char95{}uart\char95{}lite} & 13 & 13 & 201 & 1 & 1 & 1 & 0 \\
\texttt{snix\char95{}video\char95{}alt\char95{}pattern\char95{}gen} & 22 & 24 & 0 & 1 & 1 & 1 & 0 \\
\texttt{snix\char95{}video\char95{}axis\char95{}mixer2} & 60 & 30 & 1 & 1 & 1 & 1 & 0 \\
\texttt{snix\char95{}video\char95{}capture\char95{}cdc} & 32 & 76 & 178 & 1 & 1 & 1 & 0 \\
\texttt{snix\char95{}video\char95{}csc\char95{}422} & 30 & 36 & 61 & 1 & 1 & 1 & 0 \\
\texttt{snix\char95{}video\char95{}csc\char95{}422\char95{}expand} & 38 & 28 & 53 & 1 & 1 & 1 & 0 \\
\texttt{snix\char95{}video\char95{}display\char95{}cdc} & 80 & 28 & 178 & 1 & 1 & 1 & 0 \\
\texttt{snix\char95{}video\char95{}rgb24\char95{}pack} & 30 & 76 & 95 & 1 & 1 & 1 & 0 \\
\bottomrule\end{tabular*}
\par

\newpage
\par\medskip\noindent \textbf{Table~\thetable\ (continued).} Pre-synthesis RTL statistics and platform coverage.\par\smallskip
\catalogheader
\texttt{snix\char95{}video\char95{}rgb24\char95{}unpack} & 78 & 28 & 95 & 1 & 1 & 1 & 0 \\
\texttt{snix\char95{}video\char95{}rgb32\char95{}pack} & 30 & 76 & 75 & 1 & 1 & 1 & 0 \\
\texttt{snix\char95{}video\char95{}rgb32\char95{}unpack} & 78 & 28 & 27 & 1 & 1 & 1 & 0 \\
\texttt{snix\char95{}video\char95{}rgb\char95{}to\char95{}ycbcr} & 30 & 28 & 90 & 1 & 1 & 1 & 0 \\
\texttt{snix\char95{}video\char95{}timing\char95{}gen} & 2 & 25 & 20 & 1 & 1 & 1 & 0 \\
\texttt{snix\char95{}video\char95{}ycbcr\char95{}to\char95{}rgb} & 30 & 28 & 93 & 1 & 1 & 1 & 0 \\
\texttt{sobel\char95{}fixed} & 14 & 12 & 223 & 1 & 1 & 1 & 0 \\
\texttt{soc\char95{}arb} & 1,031 & 589 & 78 & 0 & 0 & 1 & 1 \\
\texttt{soc\char95{}top} & 11 & 9 & 479 & 1 & 1 & 1 & 0 \\
\texttt{soh} & 50 & 32 & 0 & 1 & 1 & 1 & 0 \\
\texttt{SongPlayer} & 7 & 32 & 265 & 1 & 1 & 1 & 0 \\
\texttt{Sparsity\char95{}MAC} & 51 & 33 & 16 & 1 & 1 & 1 & 0 \\
\texttt{spdif} & 35 & 2 & 69 & 1 & 1 & 1 & 1 \\
\texttt{spec\char95{}sync} & 276 & 271 & 565 & 1 & 1 & 1 & 1 \\
\texttt{spectrum} & 37 & 541 & 556 & 1 & 1 & 1 & 1 \\
\texttt{spi\char95{}axis\char95{}bridge} & 16 & 12 & 116 & 1 & 1 & 1 & 1 \\
\texttt{spi\char95{}cfg} & 77 & 91 & 90 & 1 & 1 & 1 & 0 \\
\texttt{spi\char95{}clgen} & 21 & 3 & 19 & 1 & 1 & 1 & 0 \\
\texttt{spi\char95{}clk\char95{}divider} & 11 & 2 & 10 & 1 & 1 & 1 & 0 \\
\texttt{spi\char95{}core} & 45 & 39 & 168 & 1 & 1 & 1 & 0 \\
\texttt{spi\char95{}lite} & 108 & 52 & 251 & 1 & 1 & 1 & 1 \\
\texttt{spi\char95{}master}\enspace {\scriptsize\sffamily\color{black!80} aakash-bhardwaj/spi-sv-core} & 15 & 13 & 39 & 1 & 1 & 1 & 0 \\
\texttt{spi\char95{}master}\enspace {\scriptsize\sffamily\color{black!80} harshitarm21/spi-master-verilog} & 12 & 13 & 38 & 1 & 1 & 1 & 1 \\
\texttt{spi\char95{}master}\enspace {\scriptsize\sffamily\color{black!80} jodalyst/cmod\char95{}a7\char95{}spi\char95{}example} & 31 & 21 & 78 & 1 & 1 & 1 & 1 \\
\texttt{spi\char95{}master}\enspace {\scriptsize\sffamily\color{black!80} yibo-hou/fpga-components} & 12 & 13 & 34 & 1 & 1 & 1 & 1 \\
\texttt{spi\char95{}master\char95{}controller} & 182 & 53 & 158 & 1 & 1 & 1 & 0 \\
\texttt{SPI\char95{}Master\char95{}With\char95{}Single\char95{}CS} & 14 & 15 & 46 & 1 & 1 & 1 & 1 \\
\texttt{spi\char95{}opentarget\char95{}i3c\char95{}top} & 8 & 4 & 465 & 1 & 1 & 1 & 0 \\
\texttt{spi\char95{}slave}\enspace {\scriptsize\sffamily\color{black!80} aakash-bhardwaj/spi-sv-core} & 16 & 11 & 45 & 1 & 1 & 1 & 0 \\
\texttt{spi\char95{}slave}\enspace {\scriptsize\sffamily\color{black!80} four0four/utility-cores} & 13 & 10 & 22 & 1 & 1 & 1 & 1 \\
\texttt{spi\char95{}slave\char95{}tester} & 5 & 9 & 33 & 1 & 1 & 1 & 0 \\
\texttt{spi\char95{}top}\enspace {\scriptsize\sffamily\color{black!80} aakash-bhardwaj/spi-sv-core} & 22 & 20 & 85 & 1 & 1 & 1 & 0 \\
\texttt{spi\char95{}top}\enspace {\scriptsize\sffamily\color{black!80} bhoomika-rtl/spi-master} & 15 & 4 & 27 & 1 & 1 & 1 & 1 \\
\texttt{spi\char95{}top}\enspace {\scriptsize\sffamily\color{black!80} kingfiox/spi-master} & 47 & 45 & 196 & 1 & 1 & 1 & 1 \\
\texttt{spi\char95{}top}\enspace {\scriptsize\sffamily\color{black!80} vaishakscem543/spi-master-slave-controller} & 19 & 24 & 101 & 1 & 1 & 1 & 1 \\
\texttt{SPI\char95{}TopModule} & 19 & 18 & 81 & 1 & 1 & 1 & 1 \\
\texttt{spi\char95{}tx} & 56 & 5 & 59 & 1 & 1 & 1 & 0 \\
\texttt{SPIFlash} & 28 & 36 & 142 & 1 & 1 & 1 & 0 \\
\texttt{spimemio} & 67 & 75 & 168 & 1 & 1 & 1 & 1 \\
\texttt{spiOverJtag\char95{}core} & 12 & 97 & 82 & 1 & 1 & 1 & 0 \\
\texttt{spirom} & 137 & 53 & 500 & 1 & 1 & 1 & 1 \\
\texttt{split} & 35 & 65 & 66 & 1 & 1 & 1 & 1 \\
\texttt{split\char95{}ctrl} & 32 & 25 & 55 & 1 & 1 & 1 & 0 \\
\texttt{split\char95{}display} & 94 & 27 & 27 & 1 & 1 & 1 & 0 \\
\texttt{spm}\enspace {\scriptsize\sffamily\color{black!80} shearafi5-tech/spm-design} & 35 & 1 & 64 & 1 & 1 & 1 & 1 \\
\texttt{spm}\enspace {\scriptsize\sffamily\color{black!80} the-openroad-project/openlane} & 35 & 1 & 64 & 1 & 1 & 1 & 1 \\
\texttt{sqrt} & 39 & 39 & 73 & 1 & 1 & 1 & 0 \\
\texttt{sram\char95{}controller} & 55 & 33 & 33 & 1 & 1 & 1 & 0 \\
\texttt{SRAM\char95{}interface} & 84 & 77 & 51 & 1 & 1 & 1 & 1 \\
\texttt{sram\char95{}model} & 20 & 8 & 0 & 1 & 1 & 1 & 0 \\
\texttt{sram\char95{}sp} & 67 & 56 & 56 & 1 & 0 & 1 & 0 \\
\texttt{src\char95{}arb} & 8 & 4 & 36 & 1 & 1 & 1 & 0 \\
\texttt{src\char95{}life} & 7 & 3 & 17 & 1 & 1 & 1 & 0 \\
\texttt{Stage\char95{}EX} & 237 & 117 & 0 & 1 & 1 & 1 & 0 \\
\texttt{Stage\char95{}ID} & 112 & 162 & 0 & 1 & 1 & 1 & 0 \\
\texttt{Stage\char95{}IF} & 167 & 99 & 39 & 1 & 1 & 1 & 0 \\
\texttt{Stage\char95{}MEM} & 110 & 137 & 47 & 1 & 1 & 1 & 0 \\
\texttt{std\char95{}fp\char95{}sdiv\char95{}pipe} & 67 & 65 & 171 & 1 & 1 & 1 & 0 \\
\bottomrule\end{tabular*}
\par

\newpage
\par\medskip\noindent \textbf{Table~\thetable\ (continued).} Pre-synthesis RTL statistics and platform coverage.\par\smallskip
\catalogheader
\texttt{std\char95{}fp\char95{}smult\char95{}pipe} & 67 & 33 & 130 & 1 & 1 & 1 & 0 \\
\texttt{std\char95{}mult\char95{}pipe} & 67 & 33 & 130 & 1 & 1 & 1 & 0 \\
\texttt{strategy} & 335 & 290 & 714 & 1 & 1 & 1 & 0 \\
\texttt{stream\char95{}join} & 21 & 19 & 8 & 1 & 1 & 1 & 1 \\
\texttt{StreamFifoLowLatency} & 38 & 36 & 34 & 1 & 1 & 1 & 0 \\
\texttt{sv\char95{}chip0\char95{}hierarchy\char95{}no\char95{}mem} & 169 & 197 & 14,086 & 1 & 1 & 1 & 0 \\
\texttt{sv\char95{}chip1\char95{}hierarchy\char95{}no\char95{}mem} & 133 & 145 & 13,299 & 1 & 1 & 1 & 0 \\
\texttt{sv\char95{}chip2\char95{}hierarchy\char95{}no\char95{}mem} & 149 & 182 & 19,054 & 1 & 1 & 1 & 0 \\
\texttt{sv\char95{}filter} & 56 & 18 & 299 & 1 & 1 & 1 & 1 \\
\texttt{svo\char95{}pong} & 35 & 31 & 1,681 & 1 & 1 & 1 & 1 \\
\texttt{sweep\char95{}detect} & 213 & 146 & 292 & 1 & 1 & 1 & 0 \\
\texttt{swing\char95{}up\char95{}ctrl} & 131 & 18 & 369 & 1 & 1 & 1 & 0 \\
\texttt{sync\char95{}fifo}\enspace {\scriptsize\sffamily\color{black!80} alan-pedersen/nb64} & 12 & 15 & 10 & 1 & 1 & 1 & 1 \\
\texttt{sync\char95{}fifo}\enspace {\scriptsize\sffamily\color{black!80} anbu-terminator/sync-fifo-verilog} & 23 & 20 & 168 & 1 & 1 & 1 & 1 \\
\texttt{sync\char95{}fifo}\enspace {\scriptsize\sffamily\color{black!80} aquariuser/dutpilot} & 12 & 13 & 47 & 1 & 1 & 1 & 1 \\
\texttt{sync\char95{}fifo}\enspace {\scriptsize\sffamily\color{black!80} benisonpin/xlink\char95{}zynq\char95{}isp} & 12 & 10 & 18 & 1 & 1 & 1 & 1 \\
\texttt{sync\char95{}fifo}\enspace {\scriptsize\sffamily\color{black!80} bitbybit-sabo/verilog-fifos} & 12 & 10 & 82 & 1 & 1 & 1 & 0 \\
\texttt{sync\char95{}fifo}\enspace {\scriptsize\sffamily\color{black!80} hemanth-n-reddy/ethernet-rx-gateway-asic} & 12 & 15 & 149 & 1 & 1 & 1 & 1 \\
\texttt{sync\char95{}fifo}\enspace {\scriptsize\sffamily\color{black!80} kranthiuppada/synchronous-fifo} & 20 & 18 & 154 & 1 & 1 & 1 & 0 \\
\texttt{sync\char95{}fifo}\enspace {\scriptsize\sffamily\color{black!80} manoj-kumar-45/fifo-design-and-verification} & 12 & 19 & 18 & 1 & 1 & 1 & 1 \\
\texttt{sync\char95{}fifo}\enspace {\scriptsize\sffamily\color{black!80} smit-1301/sync-fifo-rtl-to-gdsii} & 37 & 34 & 296 & 1 & 1 & 1 & 0 \\
\texttt{sync\char95{}fifo}\enspace {\scriptsize\sffamily\color{black!80} uie-v-uie/video\char95{}processing} & 12 & 15 & 18 & 1 & 1 & 1 & 0 \\
\raisebox{\dimexpr\ht\strutbox-\height\relax}{\shortstack[l]{\texttt{sync\char95{}fifo}\\{\scriptsize\sffamily\color{black!80} youssefelzainy/fifo-first-in-first-out-memory-block-using-}\\{\scriptsize\sffamily\color{black!80} verilog}}} & 12 & 10 & 24 & 1 & 1 & 1 & 1 \\
\texttt{Synchronous\char95{}fifo} & 13 & 10 & 16 & 1 & 1 & 1 & 1 \\
\texttt{syst\char95{}array\char95{}top} & 214 & 402 & 6,819 & 1 & 0 & 1 & 0 \\
\texttt{syst\char95{}array\char95{}v2} & 200 & 385 & 6,792 & 1 & 0 & 1 & 0 \\
\texttt{systolic\char95{}accel\char95{}top} & 77 & 42 & 1,128 & 1 & 1 & 1 & 1 \\
\raisebox{\dimexpr\ht\strutbox-\height\relax}{\shortstack[l]{\texttt{systolic\char95{}array}\\{\scriptsize\sffamily\color{black!80} chamomilist/int8\char95{}matrix\char95{}accelerator}}} & 40 & 128 & 200 & 1 & 1 & 1 & 0 \\
\texttt{systolic\char95{}array}\enspace {\scriptsize\sffamily\color{black!80} paladin8/systolic-accel} & 132 & 128 & 1,760 & 1 & 1 & 1 & 0 \\
\raisebox{\dimexpr\ht\strutbox-\height\relax}{\shortstack[l]{\texttt{systolic\char95{}array}\\{\scriptsize\sffamily\color{black!80} shrutikbalwan/axi4-systolic-array-accelerator}}} & 69 & 512 & 864 & 1 & 1 & 1 & 1 \\
\texttt{systolic\char95{}axi\char95{}wrapper} & 220 & 188 & 4,764 & 1 & 1 & 1 & 0 \\
\texttt{Systolic\char95{}Controller} & 102 & 36 & 167 & 1 & 1 & 1 & 0 \\
\texttt{systolic\char95{}core\char95{}engine} & 1,438 & 131 & 4,724 & 1 & 1 & 1 & 0 \\
\texttt{systolic\char95{}mm}\enspace {\scriptsize\sffamily\color{black!80} efedemi/riscv-npu-soc} & 35 & 128 & 160 & 1 & 1 & 1 & 1 \\
\texttt{systolic\char95{}mm}\enspace {\scriptsize\sffamily\color{black!80} efedemi/systolic-matmul} & 67 & 512 & 704 & 1 & 1 & 1 & 1 \\
\texttt{systolic\char95{}tile\char95{}adapter} & 88 & 39 & 1,942 & 1 & 1 & 1 & 1 \\
\texttt{systolicArray} & 451 & 512 & 704 & 1 & 1 & 1 & 1 \\
\texttt{t2h} & 26 & 50 & 92 & 1 & 1 & 1 & 1 \\
\texttt{T80pa} & 230 & 244 & 250 & 1 & 1 & 1 & 1 \\
\texttt{t\char95{}io\char95{}w} & 31 & 30 & 37 & 1 & 1 & 1 & 1 \\
\texttt{Table\char95{}Generator} & 15 & 1,025 & 16 & 1 & 1 & 1 & 1 \\
\texttt{tag\char95{}array\char95{}64x184}\enspace {\scriptsize\sffamily\color{black!80} benreynwar/bazel-orfs} & 208 & 184 & 5 & 0 & 0 & 1 & 0 \\
\texttt{tag\char95{}array\char95{}64x184}\enspace {\scriptsize\sffamily\color{black!80} the-openroad-project/bazel-orfs} & 208 & 184 & 5 & 1 & 1 & 1 & 0 \\
\texttt{tap} & 3 & 16 & 4 & 1 & 0 & 0 & 0 \\
\texttt{tap\char95{}sched} & 172 & 164 & 531 & 1 & 1 & 1 & 0 \\
\texttt{tap\char95{}top} & 9 & 10 & 70 & 1 & 1 & 1 & 0 \\
\texttt{tdm\char95{}top} & 34 & 33 & 64 & 1 & 1 & 1 & 1 \\
\texttt{tdma\char95{}mac} & 107 & 21 & 36 & 1 & 1 & 1 & 1 \\
\texttt{tensorwright\char95{}activation\char95{}buffer} & 13 & 18 & 19 & 1 & 1 & 1 & 1 \\
\texttt{testeI2C} & 11 & 43 & 99 & 1 & 1 & 1 & 1 \\
\texttt{thunderbird\char95{}taillight\char95{}ctrl} & 8 & 8 & 16 & 1 & 1 & 1 & 1 \\
\texttt{tick2trade\char95{}top} & 13 & 16 & 509 & 1 & 1 & 1 & 0 \\
\texttt{TicTacToe} & 15 & 71 & 45 & 1 & 1 & 1 & 0 \\
\texttt{tidelink\char95{}apb\char95{}regs} & 245 & 357 & 268 & 1 & 1 & 1 & 0 \\
\texttt{tidelink\char95{}fifo\char95{}ctrl} & 93 & 141 & 90 & 1 & 1 & 1 & 0 \\
\bottomrule\end{tabular*}
\par

\newpage
\par\medskip\noindent \textbf{Table~\thetable\ (continued).} Pre-synthesis RTL statistics and platform coverage.\par\smallskip
\catalogheader
\texttt{tidelink\char95{}mul\char95{}iter} & 67 & 66 & 166 & 1 & 1 & 1 & 0 \\
\texttt{tiled\char95{}compute\char95{}chain} & 90 & 40 & 2,468 & 1 & 1 & 1 & 1 \\
\texttt{tiled\char95{}dma\char95{}shell} & 309 & 553 & 604 & 1 & 1 & 1 & 1 \\
\texttt{tiled\char95{}gemm\char95{}controller} & 265 & 235 & 2,758 & 1 & 1 & 1 & 1 \\
\texttt{tiled\char95{}ml\char95{}inference\char95{}core} & 336 & 210 & 2,768 & 1 & 1 & 1 & 1 \\
\texttt{Timer} & 37 & 32 & 51 & 1 & 1 & 1 & 1 \\
\texttt{timer} & 26 & 1 & 25 & 1 & 1 & 1 & 1 \\
\texttt{timer\char95{}core} & 45 & 34 & 75 & 1 & 1 & 1 & 0 \\
\texttt{timer\char95{}unit} & 80 & 43 & 305 & 1 & 1 & 1 & 1 \\
\texttt{timeServo} & 108 & 2,716 & 8,429 & 1 & 0 & 1 & 0 \\
\texttt{tiny1\char95{}core} & 35 & 35 & 137 & 1 & 1 & 1 & 0 \\
\texttt{tiny\char95{}pe\char95{}core} & 37 & 16 & 0 & 1 & 1 & 1 & 0 \\
\texttt{tiny\char95{}rv32e\char95{}cpu} & 35 & 67 & 1,168 & 1 & 1 & 1 & 1 \\
\texttt{tiny\char95{}soc} & 3 & 5 & 114 & 1 & 1 & 1 & 0 \\
\texttt{TinyFPGA\char95{}B} & 1 & 3 & 24 & 1 & 1 & 1 & 0 \\
\texttt{tinyfpga\char95{}bootloader} & 6 & 8 & 516 & 1 & 1 & 1 & 0 \\
\texttt{tinynpu\char95{}apb} & 49 & 34 & 342 & 1 & 1 & 1 & 0 \\
\texttt{TMDS\char95{}encoder} & 12 & 10 & 14 & 1 & 1 & 1 & 1 \\
\texttt{tmdsencode} & 18 & 10 & 75 & 1 & 1 & 1 & 0 \\
\texttt{toccata\char95{}volume} & 48 & 32 & 32 & 1 & 1 & 1 & 1 \\
\raisebox{\dimexpr\ht\strutbox-\height\relax}{\shortstack[l]{\texttt{TOP}\enspace {\scriptsize\sffamily\color{black!80} fernando-zarate/fpga-alu}\\{\scriptsize\sffamily\color{black!80} TP1/}}} & 13 & 10 & 22 & 1 & 1 & 1 & 0 \\
\raisebox{\dimexpr\ht\strutbox-\height\relax}{\shortstack[l]{\texttt{TOP}\enspace {\scriptsize\sffamily\color{black!80} fernando-zarate/fpga-alu}\\{\scriptsize\sffamily\color{black!80} TP2/}}} & 3 & 1 & 105 & 1 & 1 & 1 & 0 \\
\texttt{TOP}\enspace {\scriptsize\sffamily\color{black!80} kitune-san/kf8253} & 12 & 3 & 220 & 1 & 1 & 1 & 1 \\
\texttt{Top}\enspace {\scriptsize\sffamily\color{black!80} chuckb/blinky} & 2 & 3 & 32 & 1 & 1 & 1 & 0 \\
\texttt{Top}\enspace {\scriptsize\sffamily\color{black!80} rithik-sandron0103/fifo} & 14 & 10 & 60 & 1 & 1 & 1 & 0 \\
\texttt{Top}\enspace {\scriptsize\sffamily\color{black!80} ssulca/arq-comp} & 13 & 9 & 22 & 1 & 1 & 1 & 1 \\
\texttt{top}\enspace {\scriptsize\sffamily\color{black!80} adapaprajushasree9-adapa/digital\char95{}clock} & 2 & 12 & 56 & 1 & 1 & 1 & 0 \\
\texttt{top}\enspace {\scriptsize\sffamily\color{black!80} airry12/verilog-mcp-server} & 66 & 32 & 32 & 1 & 1 & 1 & 1 \\
\texttt{top}\enspace {\scriptsize\sffamily\color{black!80} alekos1409/project\char95{}terminal} & 4 & 25 & 162 & 1 & 1 & 1 & 1 \\
\texttt{top}\enspace {\scriptsize\sffamily\color{black!80} amaranth-lang/amaranth} & 3 & 1 & 16 & 1 & 1 & 1 & 1 \\
\texttt{top}\enspace {\scriptsize\sffamily\color{black!80} ananyajain0444-maker/fpga-smart-home-automation} & 10 & 4 & 20 & 1 & 1 & 1 & 1 \\
\texttt{top}\enspace {\scriptsize\sffamily\color{black!80} antmicro/arachne-pnr} & 1 & 5 & 29 & 1 & 1 & 1 & 1 \\
\texttt{top}\enspace {\scriptsize\sffamily\color{black!80} bhavishy-lotlikar/fpga-pid-controller-using-verilog} & 22 & 30 & 403 & 1 & 1 & 1 & 1 \\
\raisebox{\dimexpr\ht\strutbox-\height\relax}{\shortstack[l]{\texttt{top}\enspace {\scriptsize\sffamily\color{black!80} chuckb/blinky}\\{\scriptsize\sffamily\color{black!80} iceFUN/}}} & 1 & 12 & 32 & 1 & 1 & 1 & 0 \\
\raisebox{\dimexpr\ht\strutbox-\height\relax}{\shortstack[l]{\texttt{top}\enspace {\scriptsize\sffamily\color{black!80} chuckb/blinky}\\{\scriptsize\sffamily\color{black!80} tang\char95{}nano/}}} & 1 & 8 & 26 & 1 & 1 & 1 & 0 \\
\texttt{top}\enspace {\scriptsize\sffamily\color{black!80} damdoy/ice40\char95{}ultraplus\char95{}examples} & 5 & 3 & 26 & 1 & 1 & 1 & 1 \\
\texttt{top}\enspace {\scriptsize\sffamily\color{black!80} devheadscommunity/fpga\char95{}fsm\char95{}demo} & 1 & 1 & 33 & 1 & 1 & 1 & 1 \\
\texttt{top}\enspace {\scriptsize\sffamily\color{black!80} dineshannayya/uart2spi} & 21 & 10 & 459 & 1 & 1 & 1 & 0 \\
\texttt{top}\enspace {\scriptsize\sffamily\color{black!80} drewngo/nexys-a7-adt7420-temperature-sensor} & 3 & 17 & 54 & 1 & 1 & 1 & 1 \\
\texttt{top}\enspace {\scriptsize\sffamily\color{black!80} e4tham/fpga\char95{}screensaver} & 2 & 14 & 64 & 1 & 1 & 1 & 1 \\
\raisebox{\dimexpr\ht\strutbox-\height\relax}{\shortstack[l]{\texttt{top}\enspace {\scriptsize\sffamily\color{black!80} exarchou/i2s-transceiver-zynq-7000-soc}\\{\scriptsize\sffamily\color{black!80} button\char95{}debounce/}}} & 14 & 16 & 153 & 1 & 1 & 1 & 1 \\
\raisebox{\dimexpr\ht\strutbox-\height\relax}{\shortstack[l]{\texttt{top}\enspace {\scriptsize\sffamily\color{black!80} exarchou/i2s-transceiver-zynq-7000-soc}\\{\scriptsize\sffamily\color{black!80} stopwatch/}}} & 14 & 16 & 106 & 1 & 1 & 1 & 1 \\
\texttt{top}\enspace {\scriptsize\sffamily\color{black!80} gebrangebran/numericalwordle} & 5 & 109 & 324 & 1 & 1 & 1 & 0 \\
\raisebox{\dimexpr\ht\strutbox-\height\relax}{\shortstack[l]{\texttt{top}\enspace {\scriptsize\sffamily\color{black!80} jcreate06-blip/rtl\char95{}labs}\\{\scriptsize\sffamily\color{black!80} FSM\char95{}TRAFFIC\char95{}LIGHT/}}} & 3 & 6 & 72 & 1 & 1 & 1 & 1 \\
\raisebox{\dimexpr\ht\strutbox-\height\relax}{\shortstack[l]{\texttt{top}\enspace {\scriptsize\sffamily\color{black!80} jcreate06-blip/rtl\char95{}labs}\\{\scriptsize\sffamily\color{black!80} HH\char95{}MM\char95{}SS\char95{}Clock/}}} & 5 & 16 & 189 & 1 & 1 & 1 & 1 \\
\texttt{top}\enspace {\scriptsize\sffamily\color{black!80} johnwinans/icestick-examples-icarus} & 1 & 5 & 25 & 1 & 1 & 1 & 1 \\
\texttt{top}\enspace {\scriptsize\sffamily\color{black!80} johnwinans/verilog-examples} & 3 & 1 & 39 & 1 & 1 & 1 & 0 \\
\raisebox{\dimexpr\ht\strutbox-\height\relax}{\shortstack[l]{\texttt{top}\enspace {\scriptsize\sffamily\color{black!80} linkh-ic/tpu-core}\\{\scriptsize\sffamily\color{black!80} rtl/}}} & 191 & 67 & 5,296 & 1 & 1 & 1 & 0 \\
\raisebox{\dimexpr\ht\strutbox-\height\relax}{\shortstack[l]{\texttt{top}\enspace {\scriptsize\sffamily\color{black!80} linkh-ic/tpu-core}\\{\scriptsize\sffamily\color{black!80} syn/}}} & 191 & 67 & 4,966 & 1 & 1 & 1 & 0 \\
\raisebox{\dimexpr\ht\strutbox-\height\relax}{\shortstack[l]{\texttt{top}\\{\scriptsize\sffamily\color{black!80} neuraltamash/8-tap-lms-adaptive-fir-filter-using-verilog-}\\{\scriptsize\sffamily\color{black!80} hdl}}} & 50 & 64 & 256 & 1 & 1 & 1 & 0 \\
\texttt{top}\enspace {\scriptsize\sffamily\color{black!80} olofk/vidbo} & 17 & 16 & 16 & 1 & 1 & 1 & 1 \\
\bottomrule\end{tabular*}
\par

\newpage
\par\medskip\noindent \textbf{Table~\thetable\ (continued).} Pre-synthesis RTL statistics and platform coverage.\par\smallskip
\catalogheader
\texttt{top}\enspace {\scriptsize\sffamily\color{black!80} paladin8/systolic-accel} & 190 & 129 & 2,901 & 1 & 0 & 0 & 0 \\
\texttt{top}\enspace {\scriptsize\sffamily\color{black!80} phanrahan/magma} & 5 & 13 & 64 & 1 & 1 & 1 & 1 \\
\raisebox{\dimexpr\ht\strutbox-\height\relax}{\shortstack[l]{\texttt{top}\\{\scriptsize\sffamily\color{black!80} prabirbishal/network-traffic-generator-performance-}\\{\scriptsize\sffamily\color{black!80} monitoring-system}}} & 3 & 257 & 422 & 1 & 1 & 1 & 1 \\
\texttt{top}\enspace {\scriptsize\sffamily\color{black!80} racerxdl/biggateboy} & 1 & 1 & 37 & 1 & 1 & 1 & 1 \\
\texttt{top}\enspace {\scriptsize\sffamily\color{black!80} s2sofficial/vhdl} & 2 & 34 & 133 & 1 & 1 & 1 & 1 \\
\texttt{top}\enspace {\scriptsize\sffamily\color{black!80} seelarupesh/digital-voting-machine} & 6 & 39 & 70 & 1 & 1 & 1 & 1 \\
\texttt{top}\enspace {\scriptsize\sffamily\color{black!80} sharan22cloud/busbridge-axi-lite-peripheral-ip} & 103 & 40 & 199 & 1 & 1 & 1 & 1 \\
\texttt{top}\enspace {\scriptsize\sffamily\color{black!80} sipeed/tangmega-138k-example} & 2 & 1 & 1,324 & 1 & 1 & 1 & 1 \\
\texttt{top}\enspace {\scriptsize\sffamily\color{black!80} sscs-ose/sscs-ose-code-a-chip.github.io} & 18 & 8 & 677 & 1 & 1 & 1 & 0 \\
\texttt{top}\enspace {\scriptsize\sffamily\color{black!80} tomverbeure/panologic-g2} & 1 & 3 & 36 & 1 & 1 & 1 & 1 \\
\raisebox{\dimexpr\ht\strutbox-\height\relax}{\shortstack[l]{\texttt{top}\\{\scriptsize\sffamily\color{black!80} vaishnavadevi-r/smart-home-automation-controller-on-fpga}}} & 10 & 4 & 54 & 1 & 1 & 1 & 1 \\
\texttt{top}\enspace {\scriptsize\sffamily\color{black!80} juandesant/icezum} & 4 & 9 & 173 & 1 & 1 & 1 & 1 \\
\texttt{top}\enspace {\scriptsize\sffamily\color{black!80} ric96/7seg-4\char95{}verilog} & 1 & 12 & 82 & 1 & 1 & 1 & 1 \\
\texttt{top}\enspace {\scriptsize\sffamily\color{black!80} ric96/neopixel\char95{}icestick\char95{}verilog} & 1 & 2 & 97 & 1 & 1 & 1 & 0 \\
\texttt{top\char95{}} & 11 & 12 & 76 & 1 & 1 & 1 & 0 \\
\texttt{top\char95{}accelerator} & 450 & 352 & 2,064 & 1 & 1 & 1 & 0 \\
\texttt{top\char95{}adder\char95{}pe} & 17 & 16 & 0 & 1 & 1 & 1 & 0 \\
\texttt{top\char95{}adder\char95{}pe\char95{}v2} & 16 & 16 & 0 & 1 & 1 & 1 & 0 \\
\texttt{top\char95{}basys3} & 11 & 5 & 0 & 1 & 1 & 1 & 0 \\
\texttt{top\char95{}echo} & 3 & 4 & 114 & 1 & 1 & 1 & 0 \\
\texttt{top\char95{}enc\char95{}dec} & 515 & 513 & 3,218 & 1 & 1 & 1 & 0 \\
\texttt{top\char95{}fifo} & 12 & 10 & 207 & 1 & 1 & 1 & 1 \\
\texttt{top\char95{}fifo\char95{}fpga} & 12 & 10 & 201 & 1 & 1 & 1 & 1 \\
\texttt{top\char95{}level} & 21 & 44 & 201 & 1 & 1 & 1 & 1 \\
\texttt{TOP\char95{}mod} & 14 & 8 & 1,819 & 1 & 1 & 1 & 1 \\
\raisebox{\dimexpr\ht\strutbox-\height\relax}{\shortstack[l]{\texttt{top\char95{}module}\\{\scriptsize\sffamily\color{black!80} charith-mandli/uart-transmitter-receiver-verilog-fpga}}} & 11 & 11 & 54 & 1 & 1 & 1 & 1 \\
\raisebox{\dimexpr\ht\strutbox-\height\relax}{\shortstack[l]{\texttt{top\char95{}module}\\{\scriptsize\sffamily\color{black!80} shahbaazlokh/UART\char95{}Artix7\char95{}FPGA\char95{}Verilog\char95{}RTL}}} & 3 & 5 & 57 & 1 & 1 & 1 & 0 \\
\texttt{top\char95{}module}\enspace {\scriptsize\sffamily\color{black!80} vid74/fpga-adaptive-traffic-light-controller} & 7 & 6 & 22 & 1 & 1 & 1 & 0 \\
\texttt{TOP\char95{}RX} & 11 & 12 & 38 & 1 & 1 & 1 & 1 \\
\texttt{top\char95{}tick} & 2 & 32 & 87 & 1 & 1 & 1 & 1 \\
\texttt{top\char95{}unit\char95{}pipelined} & 5 & 25 & 1,189 & 1 & 0 & 1 & 0 \\
\texttt{top\char95{}v1\char95{}uart} & 2 & 18 & 66 & 1 & 1 & 1 & 1 \\
\texttt{top\char95{}wrapper} & 36 & 33 & 889 & 1 & 1 & 1 & 0 \\
\texttt{topEntity} & 9 & 6 & 754 & 1 & 1 & 1 & 0 \\
\texttt{topological\char95{}sort} & 36 & 35 & 56 & 1 & 1 & 1 & 0 \\
\texttt{topSystolicArray} & 259 & 513 & 1,158 & 1 & 1 & 1 & 1 \\
\texttt{tp\char95{}mem} & 11 & 9 & 8 & 1 & 1 & 1 & 0 \\
\texttt{tpu\char95{}top} & 131 & 446 & 2,841 & 1 & 1 & 1 & 0 \\
\texttt{traffic\char95{}controller} & 4 & 6 & 8 & 1 & 0 & 0 & 1 \\
\texttt{traffic\char95{}ctrl\char95{}top} & 2 & 12 & 19 & 1 & 1 & 1 & 1 \\
\raisebox{\dimexpr\ht\strutbox-\height\relax}{\shortstack[l]{\texttt{traffic\char95{}light\char95{}controller}\\{\scriptsize\sffamily\color{black!80} matheenshaik269/smart\char95{}4way\char95{}traffic\char95{}light\char95{}controller}}} & 7 & 7 & 9 & 1 & 0 & 1 & 0 \\
\raisebox{\dimexpr\ht\strutbox-\height\relax}{\shortstack[l]{\texttt{traffic\char95{}light\char95{}controller}\\{\scriptsize\sffamily\color{black!80} neel14-max/fpga-traffic-light-controller-with-emergency-}\\{\scriptsize\sffamily\color{black!80} vehicle-priority-override}}} & 4 & 7 & 49 & 1 & 1 & 1 & 0 \\
\raisebox{\dimexpr\ht\strutbox-\height\relax}{\shortstack[l]{\texttt{traffic\char95{}light\char95{}controller}\\{\scriptsize\sffamily\color{black!80} shearafi5-tech/verilog}}} & 3 & 4 & 12 & 1 & 1 & 0 & 1 \\
\raisebox{\dimexpr\ht\strutbox-\height\relax}{\shortstack[l]{\texttt{traffic\char95{}light\char95{}controller}\\{\scriptsize\sffamily\color{black!80} sidhantborkar16/traffic-light-controller-rtl}}} & 6 & 10 & 9 & 1 & 1 & 1 & 1 \\
\raisebox{\dimexpr\ht\strutbox-\height\relax}{\shortstack[l]{\texttt{traffic\char95{}light\char95{}controller}\\{\scriptsize\sffamily\color{black!80} sriyaadimulam/traffic-light-controller-fsm}}} & 2 & 6 & 34 & 1 & 1 & 1 & 1 \\
\texttt{traffic\char95{}top} & 10 & 7 & 21 & 1 & 1 & 1 & 1 \\
\texttt{trencadis\char95{}pulse\char95{}generator} & 10 & 1 & 9 & 0 & 1 & 0 & 1 \\
\texttt{trencadis\char95{}register\char95{}file} & 50 & 64 & 1,024 & 1 & 1 & 1 & 1 \\
\texttt{trig} & 29 & 2 & 68 & 1 & 1 & 1 & 1 \\
\texttt{TRNG} & 1 & 64 & 64 & 1 & 1 & 1 & 1 \\
\bottomrule\end{tabular*}
\par

\newpage
\par\medskip\noindent \textbf{Table~\thetable\ (continued).} Pre-synthesis RTL statistics and platform coverage.\par\smallskip
\catalogheader
\texttt{TRSDL} & 514 & 512 & 3,840 & 1 & 1 & 1 & 0 \\
\texttt{tsa\char95{}axi\char95{}lite\char95{}top\char95{}8x8\char95{}i8} & 107 & 42 & 6,139 & 1 & 1 & 1 & 0 \\
\texttt{tsa\char95{}axi\char95{}lite\char95{}top\char95{}i8} & 107 & 42 & 1,527 & 1 & 1 & 1 & 1 \\
\texttt{tsa\char95{}fpga\char95{}top\char95{}mem\char95{}i8} & 44 & 34 & 1,519 & 1 & 1 & 1 & 1 \\
\texttt{tsa\char95{}systolic\char95{}8x8\char95{}core\char95{}i8} & 1,027 & 2,051 & 2,958 & 1 & 1 & 1 & 0 \\
\texttt{tt\char95{}um\char95{}arnav\char95{}mac8} & 19 & 24 & 63 & 1 & 1 & 1 & 0 \\
\texttt{tt\char95{}um\char95{}benreynwar\char95{}nothingyet} & 19 & 24 & 62 & 1 & 1 & 1 & 0 \\
\texttt{tt\char95{}um\char95{}clash\char95{}mac} & 19 & 24 & 754 & 1 & 1 & 1 & 0 \\
\texttt{tt\char95{}um\char95{}conwaysgameoflife} & 19 & 24 & 531 & 1 & 1 & 1 & 0 \\
\texttt{tt\char95{}um\char95{}essen} & 19 & 24 & 251 & 1 & 1 & 1 & 1 \\
\texttt{tt\char95{}um\char95{}example}\enspace {\scriptsize\sffamily\color{black!80} heichips/heichips26-digital-workshop} & 19 & 24 & 16 & 1 & 1 & 1 & 1 \\
\texttt{tt\char95{}um\char95{}example}\enspace {\scriptsize\sffamily\color{black!80} kul-tt2026/ttsky-group04-neuropong} & 19 & 24 & 76 & 1 & 1 & 1 & 0 \\
\texttt{tt\char95{}um\char95{}gps\char95{}daily\char95{}trigger} & 19 & 24 & 151 & 1 & 1 & 1 & 0 \\
\texttt{tt\char95{}um\char95{}ja\char95{}achtung\char95{}1x1} & 19 & 24 & 240 & 1 & 1 & 1 & 1 \\
\texttt{tt\char95{}um\char95{}ja\char95{}achtung\char95{}1x2} & 19 & 24 & 422 & 1 & 1 & 1 & 0 \\
\texttt{tt\char95{}um\char95{}Jsilicon} & 19 & 24 & 65 & 1 & 1 & 1 & 1 \\
\texttt{tt\char95{}um\char95{}kianv\char95{}bare\char95{}metal} & 19 & 24 & 598 & 1 & 1 & 1 & 0 \\
\raisebox{\dimexpr\ht\strutbox-\height\relax}{\shortstack[l]{\texttt{tt\char95{}um\char95{}kianV\char95{}rv32ima\char95{}uLinux\char95{}SoC}\\{\scriptsize\sffamily\color{black!80} splinedrive/kianv-rv32ima-risc-v-ulinux-soc}}} & 19 & 24 & 1,551 & 1 & 1 & 1 & 1 \\
\raisebox{\dimexpr\ht\strutbox-\height\relax}{\shortstack[l]{\texttt{tt\char95{}um\char95{}kianV\char95{}rv32ima\char95{}uLinux\char95{}SoC}\\{\scriptsize\sffamily\color{black!80} splinedrive/kianv\char95{}rv32ia\char95{}ulinux\char95{}soc}}} & 19 & 24 & 1,383 & 1 & 1 & 1 & 1 \\
\texttt{tt\char95{}um\char95{}koti} & 19 & 24 & 2,140 & 1 & 1 & 1 & 0 \\
\texttt{tt\char95{}um\char95{}lfglabs\char95{}lsc1u} & 19 & 24 & 283 & 1 & 1 & 1 & 0 \\
\texttt{tt\char95{}um\char95{}neural} & 19 & 24 & 513 & 1 & 1 & 1 & 0 \\
\texttt{tt\char95{}um\char95{}pump\char95{}out} & 19 & 24 & 272 & 1 & 1 & 1 & 0 \\
\texttt{tt\char95{}um\char95{}riyanlord2026\char95{}dev\char95{}ternary\char95{}158} & 19 & 24 & 256 & 1 & 1 & 1 & 1 \\
\texttt{tt\char95{}um\char95{}rtfce} & 19 & 24 & 126 & 1 & 1 & 1 & 0 \\
\texttt{tt\char95{}um\char95{}saadzaeem\char95{}tiny\char95{}tensor\char95{}core} & 19 & 24 & 321 & 1 & 1 & 1 & 1 \\
\texttt{tt\char95{}um\char95{}verilog\char95{}meetup\char95{}template\char95{}project\char95{}TODO} & 19 & 24 & 379 & 1 & 1 & 1 & 1 \\
\texttt{turbo\char95{}encoder\char95{}top} & 76 & 10 & 166 & 1 & 1 & 1 & 0 \\
\texttt{tv80\char95{}mcode\char95{}base} & 32 & 68 & 0 & 1 & 1 & 1 & 0 \\
\texttt{tv80\char95{}mcode\char95{}cb} & 15 & 68 & 0 & 1 & 1 & 1 & 0 \\
\texttt{tv80n} & 14 & 32 & 230 & 1 & 1 & 1 & 0 \\
\texttt{tv80s} & 15 & 32 & 230 & 1 & 1 & 1 & 1 \\
\texttt{TwoMHz} & 2 & 41 & 41 & 1 & 1 & 1 & 0 \\
\texttt{tx\char95{}multiplexer} & 3,372 & 292 & 715 & 0 & 0 & 1 & 0 \\
\texttt{txuart} & 44 & 2 & 79 & 1 & 1 & 1 & 1 \\
\texttt{UART} & 3 & 65 & 126 & 1 & 1 & 1 & 0 \\
\texttt{uart}\enspace {\scriptsize\sffamily\color{black!80} cuijialang/prjtrellis} & 12 & 11 & 44 & 1 & 1 & 1 & 1 \\
\texttt{uart}\enspace {\scriptsize\sffamily\color{black!80} drewbabel/uart} & 12 & 12 & 56 & 1 & 1 & 1 & 1 \\
\texttt{uart}\enspace {\scriptsize\sffamily\color{black!80} freecores/osdvu} & 12 & 13 & 64 & 1 & 1 & 1 & 0 \\
\texttt{uart}\enspace {\scriptsize\sffamily\color{black!80} huzaifa07mcs/fpga-uart-transceiver} & 12 & 11 & 63 & 1 & 1 & 1 & 1 \\
\texttt{uart}\enspace {\scriptsize\sffamily\color{black!80} sbaldzenka/uart} & 12 & 11 & 77 & 1 & 1 & 1 & 0 \\
\texttt{uart}\enspace {\scriptsize\sffamily\color{black!80} semahawk/icarium} & 142 & 75 & 281 & 1 & 1 & 1 & 1 \\
\texttt{uart}\enspace {\scriptsize\sffamily\color{black!80} wuxx/learn-fpga} & 11 & 2 & 21 & 1 & 1 & 1 & 0 \\
\texttt{uart}\enspace {\scriptsize\sffamily\color{black!80} alex.forencich/verilog-uart} & 29 & 15 & 79 & 1 & 1 & 1 & 1 \\
\texttt{uart}\enspace {\scriptsize\sffamily\color{black!80} ohwr/project/asyncart} & 12 & 21 & 70 & 1 & 1 & 1 & 1 \\
\texttt{uart2wb} & 102 & 85 & 244 & 1 & 1 & 1 & 1 \\
\texttt{Uart8}\enspace {\scriptsize\sffamily\color{black!80} hell03end/verilog-uart} & 13 & 14 & 72 & 1 & 1 & 1 & 0 \\
\texttt{Uart8}\enspace {\scriptsize\sffamily\color{black!80} hell03end/verilog-uart} & 13 & 14 & 72 & 1 & 1 & 1 & 0 \\
\texttt{uart\char95{}config\char95{}diagnostic\char95{}top} & 2 & 1 & 168 & 1 & 1 & 1 & 0 \\
\texttt{uart\char95{}core}\enspace {\scriptsize\sffamily\color{black!80} newaetech/tracewhisperer} & 35 & 14 & 68 & 1 & 1 & 1 & 1 \\
\texttt{uart\char95{}core}\enspace {\scriptsize\sffamily\color{black!80} rushiwade/uart-} & 12 & 11 & 56 & 1 & 1 & 1 & 1 \\
\texttt{uart\char95{}echo} & 3 & 1 & 95 & 1 & 1 & 1 & 1 \\
\texttt{uart\char95{}fifo} & 13 & 13 & 85 & 1 & 1 & 1 & 1 \\
\texttt{uart\char95{}fifo\char95{}top} & 4 & 1 & 269 & 1 & 1 & 1 & 1 \\
\texttt{uart\char95{}full\char95{}duplex\char95{}32bit} & 38 & 35 & 135 & 1 & 1 & 1 & 1 \\
\texttt{uart\char95{}loopback\char95{}diagnostic\char95{}top} & 2 & 1 & 77 & 1 & 1 & 1 & 0 \\
\texttt{uart\char95{}main} & 12 & 11 & 56 & 1 & 1 & 1 & 0 \\
\bottomrule\end{tabular*}
\par

\newpage
\par\medskip\noindent \textbf{Table~\thetable\ (continued).} Pre-synthesis RTL statistics and platform coverage.\par\smallskip
\catalogheader
\texttt{UART\char95{}Modem} & 22 & 1 & 29 & 1 & 1 & 1 & 1 \\
\texttt{uart\char95{}receiver} & 4 & 10 & 30 & 1 & 1 & 1 & 0 \\
\texttt{uart\char95{}reporter\char95{}diagnostic\char95{}top} & 1 & 1 & 98 & 1 & 1 & 1 & 0 \\
\texttt{uart\char95{}reset\char95{}state\char95{}diagnostic\char95{}top} & 2 & 1 & 90 & 1 & 1 & 1 & 0 \\
\texttt{uart\char95{}rx}\enspace {\scriptsize\sffamily\color{black!80} drewbabel/riscv-pipelined} & 4 & 10 & 30 & 1 & 1 & 1 & 1 \\
\texttt{uart\char95{}rx}\enspace {\scriptsize\sffamily\color{black!80} harshitarm21/uart-verilog} & 3 & 9 & 38 & 1 & 1 & 1 & 0 \\
\texttt{uart\char95{}rx}\enspace {\scriptsize\sffamily\color{black!80} johnwinans/verilog-examples} & 5 & 10 & 30 & 1 & 1 & 1 & 0 \\
\texttt{uart\char95{}rx}\enspace {\scriptsize\sffamily\color{black!80} semismash/verilog-practice} & 3 & 9 & 28 & 1 & 1 & 1 & 0 \\
\texttt{uart\char95{}rx}\enspace {\scriptsize\sffamily\color{black!80} szilard2356/uart-formal-verification} & 4 & 11 & 46 & 1 & 1 & 1 & 0 \\
\texttt{uart\char95{}rx\char95{}rtl} & 3 & 10 & 34 & 1 & 1 & 1 & 0 \\
\texttt{uart\char95{}to\char95{}bytes} & 14 & 12 & 64 & 1 & 1 & 1 & 1 \\
\texttt{UART\char95{}TOP} & 11 & 12 & 63 & 1 & 1 & 1 & 1 \\
\raisebox{\dimexpr\ht\strutbox-\height\relax}{\shortstack[l]{\texttt{uart\char95{}top}\\{\scriptsize\sffamily\color{black!80} abhishekxece/fsm-based-parameterized-uart-transceiver-}\\{\scriptsize\sffamily\color{black!80} verilog-rtl-}}} & 11 & 11 & 69 & 1 & 1 & 1 & 1 \\
\texttt{uart\char95{}top}\enspace {\scriptsize\sffamily\color{black!80} akshaya2428/uart-tranreceiver-verilog} & 12 & 13 & 112 & 1 & 1 & 1 & 1 \\
\raisebox{\dimexpr\ht\strutbox-\height\relax}{\shortstack[l]{\texttt{uart\char95{}top}\\{\scriptsize\sffamily\color{black!80} chaitanyanaga/uart-communication-system-rtl-to-gdsii}}} & 11 & 11 & 36 & 1 & 1 & 1 & 1 \\
\texttt{uart\char95{}top}\enspace {\scriptsize\sffamily\color{black!80} cjhonlyone/picorv32\char95{}xilinx} & 72 & 34 & 231 & 1 & 0 & 1 & 0 \\
\texttt{uart\char95{}top}\enspace {\scriptsize\sffamily\color{black!80} jsphtkn/uvm-uart-verification} & 10 & 11 & 48 & 1 & 1 & 1 & 1 \\
\texttt{uart\char95{}top}\enspace {\scriptsize\sffamily\color{black!80} mpmadhan/vlsi-portfolio} & 12 & 11 & 63 & 1 & 1 & 1 & 1 \\
\texttt{uart\char95{}top}\enspace {\scriptsize\sffamily\color{black!80} najaeda/naja-scope} & 11 & 2 & 18 & 1 & 1 & 0 & 1 \\
\texttt{uart\char95{}top}\enspace {\scriptsize\sffamily\color{black!80} neehu-jasmine/uart-rtl} & 12 & 11 & 70 & 1 & 1 & 1 & 1 \\
\raisebox{\dimexpr\ht\strutbox-\height\relax}{\shortstack[l]{\texttt{uart\char95{}top}\\{\scriptsize\sffamily\color{black!80} neel14-max/uart-transmitter-and-receiver-in-vhdl}}} & 12 & 10 & 106 & 1 & 1 & 1 & 1 \\
\texttt{uart\char95{}top}\enspace {\scriptsize\sffamily\color{black!80} revanth777o/uart-rtl-fpga} & 11 & 11 & 67 & 1 & 1 & 1 & 0 \\
\texttt{uart\char95{}top}\enspace {\scriptsize\sffamily\color{black!80} salim029/verilog-rtl-projects} & 45 & 10 & 103 & 1 & 1 & 1 & 0 \\
\texttt{uart\char95{}top}\enspace {\scriptsize\sffamily\color{black!80} shivam-du/uart-rtl-to-gdsii} & 12 & 11 & 51 & 1 & 1 & 1 & 0 \\
\texttt{uart\char95{}top}\enspace {\scriptsize\sffamily\color{black!80} vohoangnguyennnn/uart-ip-core} & 39 & 35 & 156 & 1 & 1 & 1 & 0 \\
\texttt{uart\char95{}top}\enspace {\scriptsize\sffamily\color{black!80} yibo-hou/fpga-components} & 3 & 1 & 75 & 1 & 1 & 1 & 1 \\
\texttt{uart\char95{}transceiver} & 12 & 33 & 187 & 1 & 1 & 1 & 0 \\
\texttt{uart\char95{}transmitter} & 11 & 2 & 18 & 1 & 1 & 1 & 0 \\
\texttt{Uart\char95{}Tx} & 29 & 3 & 48 & 1 & 1 & 1 & 1 \\
\texttt{uart\char95{}tx}\enspace {\scriptsize\sffamily\color{black!80} drewbabel/riscv-pipelined} & 12 & 2 & 26 & 1 & 1 & 1 & 1 \\
\texttt{uart\char95{}tx}\enspace {\scriptsize\sffamily\color{black!80} griffinross2/neo-gps} & 27 & 3 & 23 & 1 & 1 & 1 & 0 \\
\texttt{uart\char95{}tx}\enspace {\scriptsize\sffamily\color{black!80} jjahnaviareddy/rtl-power-estimator} & 12 & 2 & 15 & 1 & 1 & 1 & 1 \\
\texttt{uart\char95{}tx}\enspace {\scriptsize\sffamily\color{black!80} rijj18/uart-verilog} & 11 & 32 & 32 & 1 & 1 & 1 & 1 \\
\texttt{uart\char95{}tx\char95{}rtl} & 11 & 2 & 24 & 1 & 1 & 1 & 0 \\
\texttt{uart\char95{}tx\char95{}top}\enspace {\scriptsize\sffamily\color{black!80} omkartl/uart-transmitter-verilog} & 2 & 1 & 29 & 1 & 1 & 1 & 1 \\
\texttt{uart\char95{}tx\char95{}top}\enspace {\scriptsize\sffamily\color{black!80} shakeramon/uart-tx} & 99 & 6 & 126 & 1 & 1 & 1 & 1 \\
\texttt{uart\char95{}tx\char95{}wrapper} & 34 & 1 & 33 & 1 & 1 & 1 & 0 \\
\texttt{uart\char95{}wb}\enspace {\scriptsize\sffamily\color{black!80} girish621/safesense-ls1} & 42 & 45 & 157 & 1 & 1 & 1 & 0 \\
\texttt{uart\char95{}wb}\enspace {\scriptsize\sffamily\color{black!80} no2fpga/no2misc} & 23 & 18 & 163 & 1 & 1 & 1 & 1 \\
\texttt{uartus} & 46 & 11 & 101 & 1 & 1 & 1 & 1 \\
\texttt{udma\char95{}apb\char95{}if} & 311 & 80 & 0 & 0 & 1 & 1 & 0 \\
\texttt{udma\char95{}arbiter} & 11 & 9 & 8 & 1 & 1 & 1 & 0 \\
\texttt{udma\char95{}ch\char95{}addrgen} & 48 & 46 & 44 & 1 & 1 & 1 & 0 \\
\texttt{udma\char95{}ctrl} & 50 & 85 & 78 & 1 & 1 & 1 & 0 \\
\texttt{udma\char95{}i2c\char95{}control} & 52 & 20 & 144 & 1 & 1 & 1 & 1 \\
\texttt{udma\char95{}stream\char95{}unit} & 99 & 58 & 172 & 1 & 1 & 1 & 0 \\
\texttt{udma\char95{}uart\char95{}rx} & 25 & 13 & 36 & 1 & 1 & 1 & 1 \\
\texttt{udma\char95{}uart\char95{}tx} & 32 & 3 & 32 & 1 & 1 & 1 & 1 \\
\texttt{udp\char95{}frame\char95{}gen} & 3 & 11 & 37 & 1 & 1 & 1 & 0 \\
\texttt{udp\char95{}frame\char95{}rx} & 12 & 514 & 1,052 & 1 & 1 & 1 & 0 \\
\texttt{udp\char95{}ip\char95{}v1\char95{}0} & 57 & 41 & 178 & 1 & 1 & 1 & 0 \\
\texttt{udp\char95{}rx\char95{}parser} & 15 & 31 & 182 & 1 & 1 & 1 & 0 \\
\texttt{ulpi\char95{}wrapper} & 28 & 23 & 68 & 1 & 1 & 1 & 0 \\
\texttt{ultrasonicPWMgenerator\char95{}v1\char95{}0} & 67 & 41 & 2,940 & 1 & 1 & 1 & 1 \\
\texttt{umi2apb} & 486 & 560 & 292 & 0 & 0 & 1 & 1 \\
\texttt{umi\char95{}data\char95{}aggregator} & 228 & 226 & 323 & 1 & 1 & 1 & 1 \\
\bottomrule\end{tabular*}
\par

\newpage
\par\medskip\noindent \textbf{Table~\thetable\ (continued).} Pre-synthesis RTL statistics and platform coverage.\par\smallskip
\catalogheader
\texttt{umi\char95{}packet\char95{}merge\char95{}greedy} & 228 & 290 & 728 & 1 & 1 & 1 & 1 \\
\texttt{Unsigned\char95{}Array\char95{}Multiplier\char95{}16\char95{}Bit} & 33 & 32 & 0 & 1 & 1 & 1 & 1 \\
\texttt{Unsigned\char95{}Array\char95{}Multiplier\char95{}32\char95{}Bit} & 65 & 64 & 0 & 1 & 1 & 1 & 1 \\
\texttt{unsigned\char95{}multiplier\char95{}12x12\char95{}async} & 24 & 24 & 0 & 1 & 1 & 1 & 1 \\
\texttt{unsigned\char95{}multiplier\char95{}16x16\char95{}async} & 32 & 32 & 0 & 1 & 1 & 1 & 1 \\
\raisebox{\dimexpr\ht\strutbox-\height\relax}{\shortstack[l]{\texttt{update\char95{}state\char95{}for\char95{}neuron}\\{\scriptsize\sffamily\color{black!80} simondavidson/flexman}\\{\scriptsize\sffamily\color{black!80} fmiSnnAcc/}}} & 293 & 99 & 452 & 1 & 1 & 1 & 0 \\
\raisebox{\dimexpr\ht\strutbox-\height\relax}{\shortstack[l]{\texttt{update\char95{}state\char95{}for\char95{}neuron}\\{\scriptsize\sffamily\color{black!80} simondavidson/flexman}\\{\scriptsize\sffamily\color{black!80} fmiSnnAccMC/}}} & 294 & 99 & 453 & 1 & 1 & 0 & 0 \\
\raisebox{\dimexpr\ht\strutbox-\height\relax}{\shortstack[l]{\texttt{update\char95{}state\char95{}for\char95{}neuron}\\{\scriptsize\sffamily\color{black!80} simondavidson/flexman}\\{\scriptsize\sffamily\color{black!80} snnAcc/}}} & 197 & 67 & 131 & 1 & 1 & 1 & 0 \\
\texttt{urv\char95{}divide} & 73 & 33 & 169 & 1 & 1 & 1 & 1 \\
\texttt{usb} & 23 & 21 & 187 & 1 & 1 & 1 & 0 \\
\texttt{usb\char95{}cdc}\enspace {\scriptsize\sffamily\color{black!80} fossi-foundation/ef\char95{}usb\char95{}cdc} & 15 & 26 & 401 & 1 & 1 & 1 & 1 \\
\texttt{usb\char95{}cdc}\enspace {\scriptsize\sffamily\color{black!80} vyges-ip/usb-cdc} & 15 & 26 & 458 & 1 & 1 & 1 & 0 \\
\texttt{usb\char95{}desc\char95{}rom} & 9 & 8 & 0 & 1 & 1 & 1 & 0 \\
\texttt{usb\char95{}dfu} & 30 & 59 & 491 & 1 & 1 & 1 & 0 \\
\texttt{usb\char95{}picorv\char95{}bridge} & 74 & 70 & 76 & 1 & 1 & 1 & 1 \\
\texttt{usb\char95{}reset\char95{}det} & 3 & 1 & 18 & 1 & 1 & 1 & 1 \\
\texttt{usb\char95{}uart\char95{}core} & 14 & 25 & 330 & 1 & 1 & 1 & 1 \\
\texttt{usbf\char95{}device} & 121 & 58 & 3,807 & 1 & 1 & 1 & 1 \\
\texttt{usbf\char95{}device\char95{}core} & 94 & 45 & 188 & 1 & 1 & 1 & 0 \\
\texttt{usbh\char95{}host} & 121 & 58 & 1,366 & 1 & 1 & 1 & 0 \\
\texttt{usbspi\char95{}master} & 36 & 67 & 166 & 1 & 1 & 1 & 0 \\
\texttt{user\char95{}proj\char95{}example}\enspace {\scriptsize\sffamily\color{black!80} duchungle/acor\char95{}dct32} & 8 & 2 & 1,039 & 1 & 1 & 1 & 0 \\
\raisebox{\dimexpr\ht\strutbox-\height\relax}{\shortstack[l]{\texttt{user\char95{}proj\char95{}example}\\{\scriptsize\sffamily\color{black!80} efabless/caravel\char95{}project\char95{}example}}} & 345 & 196 & 33 & 0 & 0 & 1 & 0 \\
\texttt{van\char95{}der\char95{}pol\char95{}simple} & 163 & 98 & 196 & 1 & 1 & 1 & 0 \\
\texttt{varcic} & 20 & 17 & 3,073 & 1 & 1 & 1 & 1 \\
\texttt{vedic8} & 16 & 16 & 0 & 1 & 1 & 1 & 1 \\
\texttt{vehicle\char95{}diagnostic\char95{}top} & 3 & 3 & 90 & 1 & 1 & 1 & 1 \\
\texttt{VerilogFSM} & 4 & 1 & 13 & 1 & 0 & 0 & 0 \\
\texttt{versat\char95{}dp\char95{}asym\char95{}ram} & 33 & 16 & 16 & 1 & 1 & 1 & 0 \\
\texttt{VGA} & 97 & 58 & 213 & 1 & 1 & 1 & 0 \\
\texttt{vga} & 12 & 36 & 121 & 1 & 1 & 1 & 1 \\
\texttt{vga1} & 2 & 10 & 75 & 1 & 1 & 1 & 1 \\
\texttt{vga2} & 4 & 5 & 43 & 1 & 1 & 1 & 1 \\
\texttt{vga2tmds} & 29 & 4 & 77 & 1 & 1 & 1 & 0 \\
\texttt{vga3} & 3 & 5 & 37 & 1 & 1 & 1 & 1 \\
\texttt{vga4} & 2 & 14 & 45 & 1 & 1 & 1 & 1 \\
\texttt{vga\char95{}controller}\enspace {\scriptsize\sffamily\color{black!80} lokkelvin/ee2020} & 3 & 14 & 20 & 1 & 1 & 1 & 1 \\
\raisebox{\dimexpr\ht\strutbox-\height\relax}{\shortstack[l]{\texttt{vga\char95{}controller}\\{\scriptsize\sffamily\color{black!80} zelzhang/fpga-simple-pingpong-game}}} & 2 & 23 & 22 & 1 & 1 & 1 & 0 \\
\texttt{vga\char95{}controller}\enspace {\scriptsize\sffamily\color{black!80} hoffma/vhdl-vga-simulation} & 2 & 23 & 23 & 1 & 1 & 1 & 1 \\
\texttt{vga\char95{}disp} & 2 & 14 & 37 & 1 & 1 & 1 & 1 \\
\texttt{vga\char95{}display} & 2 & 8 & 32 & 1 & 1 & 1 & 1 \\
\texttt{vga\char95{}framebuffer} & 157 & 190 & 274 & 1 & 1 & 0 & 0 \\
\texttt{vga\char95{}parameter\char95{}controller} & 1 & 25 & 25 & 1 & 1 & 1 & 1 \\
\texttt{vga\char95{}scandoubler} & 17 & 11 & 61 & 1 & 1 & 1 & 0 \\
\texttt{vga\char95{}status\char95{}panel} & 99 & 14 & 20 & 1 & 1 & 1 & 1 \\
\texttt{vga\char95{}top} & 9 & 14 & 84 & 1 & 1 & 1 & 1 \\
\texttt{VGAController} & 3 & 23 & 43 & 1 & 1 & 1 & 0 \\
\texttt{video\char95{}ram} & 2 & 5 & 179 & 1 & 1 & 1 & 1 \\
\texttt{video\char95{}timing} & 2 & 29 & 53 & 1 & 1 & 1 & 0 \\
\texttt{video\char95{}timing\char95{}1024x600} & 2 & 29 & 53 & 1 & 1 & 1 & 0 \\
\texttt{video\char95{}timing\char95{}720p} & 2 & 29 & 53 & 1 & 1 & 1 & 0 \\
\texttt{video\char95{}timing\char95{}ctrl} & 3 & 60 & 30 & 1 & 1 & 1 & 1 \\
\texttt{video\char95{}timing\char95{}gen} & 2 & 47 & 21 & 1 & 1 & 1 & 1 \\
\bottomrule\end{tabular*}
\par

\newpage
\par\medskip\noindent \textbf{Table~\thetable\ (continued).} Pre-synthesis RTL statistics and platform coverage.\par\smallskip
\catalogheader
\texttt{video\char95{}to\char95{}axis\char95{}v1\char95{}0} & 16 & 12 & 52 & 1 & 1 & 1 & 1 \\
\texttt{vigna\char95{}m\char95{}ext} & 73 & 33 & 169 & 1 & 1 & 1 & 0 \\
\texttt{vl53l0x\char95{}driver} & 3 & 17 & 156 & 1 & 1 & 1 & 1 \\
\texttt{vram} & 22 & 8 & 11 & 1 & 1 & 1 & 0 \\
\texttt{vtpgz\char95{}axilite\char95{}top} & 67 & 68 & 1,273 & 1 & 1 & 1 & 0 \\
\texttt{wallace\char95{}24x24} & 48 & 88 & 0 & 1 & 1 & 1 & 1 \\
\texttt{wallace\char95{}24x26} & 50 & 92 & 0 & 1 & 1 & 1 & 1 \\
\texttt{wallace\char95{}24x28} & 52 & 96 & 0 & 1 & 1 & 1 & 1 \\
\texttt{wallace\char95{}24x28\char95{}product} & 52 & 52 & 0 & 1 & 1 & 1 & 1 \\
\texttt{wallace\char95{}26x24\char95{}product} & 50 & 50 & 0 & 1 & 1 & 1 & 1 \\
\texttt{wallace\char95{}26x26} & 52 & 96 & 0 & 1 & 1 & 1 & 1 \\
\texttt{wallace\char95{}26x26\char95{}product} & 52 & 52 & 0 & 1 & 1 & 1 & 1 \\
\texttt{washing\char95{}machine\char95{}controller} & 9 & 11 & 83 & 1 & 1 & 1 & 1 \\
\texttt{wave\char95{}buf} & 40 & 24 & 74 & 1 & 0 & 1 & 0 \\
\texttt{wb2axi} & 122 & 191 & 3 & 0 & 1 & 1 & 1 \\
\texttt{wb\char95{}arbiter\char95{}2} & 179 & 141 & 3 & 0 & 1 & 1 & 1 \\
\texttt{wb\char95{}async\char95{}reg} & 110 & 106 & 222 & 1 & 1 & 1 & 0 \\
\texttt{wb\char95{}dma} & 135 & 167 & 235 & 1 & 1 & 1 & 1 \\
\texttt{wb\char95{}master} & 102 & 102 & 103 & 1 & 1 & 1 & 1 \\
\texttt{wb\char95{}ram} & 47 & 32 & 32 & 1 & 1 & 1 & 0 \\
\texttt{wbarbiter} & 147 & 77 & 2 & 1 & 1 & 1 & 1 \\
\texttt{wbcrossclk} & 108 & 106 & 129 & 1 & 1 & 1 & 0 \\
\texttt{wbdmac}\enspace {\scriptsize\sffamily\color{black!80} ZipCPU/zipcpu} & 106 & 100 & 306 & 1 & 0 & 1 & 0 \\
\texttt{wbdmac}\enspace {\scriptsize\sffamily\color{black!80} zipcpu/arrowzip} & 106 & 100 & 306 & 1 & 0 & 1 & 0 \\
\texttt{wbdmac}\enspace {\scriptsize\sffamily\color{black!80} zipcpu/s6soc} & 106 & 102 & 278 & 1 & 0 & 1 & 0 \\
\texttt{wbdv\char95{}aoc25\char95{}fl\char95{}optimizer} & 146 & 152 & 1,784 & 1 & 1 & 1 & 0 \\
\texttt{wbi2cmaster} & 49 & 69 & 320 & 1 & 1 & 1 & 1 \\
\texttt{wbmic} & 43 & 37 & 202 & 1 & 1 & 1 & 0 \\
\texttt{wbpriarbiter} & 146 & 77 & 1 & 1 & 1 & 1 & 1 \\
\texttt{wbscopc} & 71 & 35 & 292 & 1 & 0 & 0 & 0 \\
\texttt{wbsdram} & 79 & 105 & 205 & 1 & 1 & 1 & 0 \\
\texttt{wbsmpladc} & 42 & 37 & 122 & 1 & 1 & 1 & 1 \\
\texttt{wbuart} & 45 & 40 & 345 & 1 & 1 & 1 & 0 \\
\texttt{wfg\char95{}core\char95{}top} & 73 & 45 & 95 & 1 & 1 & 1 & 0 \\
\texttt{wfg\char95{}drive\char95{}spi\char95{}top} & 111 & 37 & 134 & 1 & 1 & 1 & 0 \\
\texttt{wfg\char95{}stim\char95{}mem\char95{}top} & 106 & 77 & 203 & 1 & 1 & 1 & 0 \\
\texttt{wishbone\char95{}configuratorinator\char95{}00} & 73 & 42 & 108 & 1 & 1 & 1 & 1 \\
\texttt{wishbone\char95{}configuratorinator\char95{}10} & 73 & 42 & 108 & 1 & 1 & 1 & 1 \\
\texttt{wishbone\char95{}master\char95{}axis} & 47 & 83 & 153 & 1 & 1 & 1 & 1 \\
\texttt{WishboneMultiMasterSlave} & 289 & 205 & 2 & 1 & 1 & 1 & 0 \\
\texttt{WM8960\char95{}init} & 11 & 2 & 132 & 1 & 1 & 1 & 1 \\
\texttt{wptr\char95{}full} & 8 & 11 & 12 & 0 & 1 & 1 & 1 \\
\texttt{wrapper\char95{}full\char95{}hash\char95{}v1} & 13 & 66 & 292 & 1 & 1 & 1 & 1 \\
\texttt{writeback\char95{}mux} & 99 & 32 & 0 & 1 & 1 & 1 & 1 \\
\texttt{xil\char95{}camif\char95{}v1\char95{}0} & 71 & 53 & 209 & 1 & 1 & 1 & 0 \\
\texttt{xls\char95{}fifo\char95{}wrapper} & 36 & 34 & 33 & 1 & 0 & 1 & 0 \\
\texttt{ycr\char95{}imem\char95{}wb} & 71 & 105 & 39 & 1 & 1 & 1 & 0 \\
\texttt{ycr\char95{}tcm} & 360 & 306 & 80 & 0 & 0 & 1 & 0 \\
\texttt{yonga\char95{}can\char95{}top} & 78 & 98 & 536 & 1 & 1 & 1 & 1 \\
\texttt{zirh\char95{}tmr\char95{}ff64} & 66 & 64 & 64 & 1 & 1 & 1 & 0 \\
\texttt{zkf\char95{}addsub} & 52 & 25 & 206 & 1 & 1 & 1 & 1 \\
\texttt{zkf\char95{}div} & 51 & 26 & 876 & 1 & 1 & 1 & 1 \\
\texttt{zkf\char95{}fma} & 75 & 25 & 409 & 1 & 1 & 1 & 1 \\
\texttt{zkf\char95{}from\char95{}int} & 35 & 25 & 34 & 1 & 1 & 1 & 1 \\
\texttt{zoom\char95{}ctrl} & 20 & 26 & 15 & 1 & 1 & 1 & 0 \\
\texttt{zoom\char95{}mapper} & 46 & 41 & 156 & 1 & 1 & 1 & 0 \\
\texttt{zs\char95{}accel\char95{}scan} & 201 & 229 & 171 & 1 & 1 & 1 & 0 \\
\texttt{zube\char95{}wrapper} & 97 & 34 & 132 & 1 & 1 & 1 & 0 \\
\bottomrule\end{tabular*}
\par
\endgroup

\fi

\end{document}